\RequirePackage{fix-cm}
\documentclass[11pt]{article}

\PassOptionsToPackage{table}{xcolor}
\usepackage[preprint]{acl}
\hypersetup{
  pdfauthor={Chenxu Zhang, Weihan Peng, Pingwei Sun, Jianchao Tan, Han Luo, Xincheng Wei, Jiaxin Guo, Yiyan Peng, Kefeng Zhang, Yuchen Xie, Xunliang Cai},
  pdftitle={MemDelta: Learning Long-Term Parametric Memory for LLM Agents through Selective Delta-Rule Updates}
}

\usepackage{times}
\usepackage[scaled=0.90]{helvet}
\usepackage[T1]{fontenc}
\usepackage[utf8]{inputenc}
\usepackage{microtype}
\usepackage{inconsolata}
\usepackage{fancyhdr}

\usepackage{graphicx}
\usepackage{booktabs,array,tabularx,multirow}
\usepackage{amsmath,amssymb,amsthm}
\usepackage{enumitem}
\usepackage{algorithm,algorithmic}
\usepackage{tikz}
\usetikzlibrary{arrows.meta,positioning,fit,backgrounds,calc}
\usepackage[skins]{tcolorbox}
\usepackage{dblfloatfix}
\usepackage{placeins}

\definecolor{tableaccent}{HTML}{2F5597}
\definecolor{tablegroup}{HTML}{EEF3FA}
\definecolor{tableours}{HTML}{F2F2F2}
\definecolor{tablebest}{HTML}{F5D5D9}
\definecolor{tablesecond}{HTML}{DCE5FA}
\colorlet{tblhead}{tablegroup}
\definecolor{tblstripe}{HTML}{F7F9FC}
\colorlet{tblours}{tableours}
\newcommand{\bestcell}[1]{\cellcolor{tablebest}\textbf{#1}}
\newcommand{\secondcell}[1]{\cellcolor{tablesecond}\underline{#1}}
\newcommand{\primaryhead}[1]{\textbf{#1}}
\definecolor{mdGain}{HTML}{055C29}
\definecolor{mdLoss}{HTML}{9B1C1C}
\makeatletter
\newcommand{\metricsep}{%
  \begingroup\color{black!40}%
  \raisebox{-\dp\@arstrutbox}[0pt][0pt]{%
    \vbox to\dimexpr\ht\@arstrutbox+\dp\@arstrutbox\relax{%
      \offinterlineskip
      \cleaders\vbox{\hrule width0.35pt height1.4pt\kern1.4pt}\vfill}}%
  \endgroup}
\makeatother
\colorlet{ours}{tblours}
\definecolor{figureaccent}{HTML}{1B304D}
\definecolor{authorink}{HTML}{141E26}
\definecolor{rqbg}{HTML}{F2ECFA}
\definecolor{rqframe}{HTML}{6B46A8}
\definecolor{rqtitle}{HTML}{4C2A85}
\definecolor{rqink}{HTML}{1B102E}
\definecolor{findingbg}{HTML}{F4F7FA}
\definecolor{findingframe}{HTML}{C9D4E2}
\definecolor{pendink}{HTML}{6E7781}
\definecolor{gainpos}{RGB}{18,118,82}

\providecommand{\figsinglewidth}{\linewidth}
\providecommand{\figwidewidth}{\linewidth}
\providecommand{\tabsinglewidth}{\columnwidth}
\DeclareRobustCommand{\figref}[1]{\hyperref[#1]{Figure~\ref*{#1}}}
\DeclareRobustCommand{\figrefsub}[2]{\hyperref[#1]{Figure~\ref*{#1}(#2)}}
\DeclareRobustCommand{\tabref}[1]{\hyperref[#1]{Table~\ref*{#1}}}
\DeclareRobustCommand{\secref}[1]{\hyperref[#1]{Section~\ref*{#1}}}
\DeclareRobustCommand{\appref}[1]{\hyperref[#1]{Appendix~\ref*{#1}}}

\newcommand{\rqcallout}[1]{%
  \begin{tcolorbox}[
    enhanced,colback=rqbg,colframe=rqframe,boxrule=0.85pt,arc=3.5pt,
    left=5pt,right=5pt,top=3.5pt,bottom=3.5pt,boxsep=0pt,before skip=4pt,after skip=4pt
  ]%
    \centering%
    {\rmfamily\bfseries\fontsize{8}{9.5}\selectfont\color{rqtitle}RESEARCH QUESTION\par}%
    \vspace{1pt}%
    {\rmfamily\itshape\fontsize{9.2}{10.8}\selectfont\color{rqink}#1\par}%
  \end{tcolorbox}%
}

\newtcbox{\pendbox}{enhanced,on line,arc=1.6pt,colback=tblstripe,colframe=black!22,boxrule=0.45pt,boxsep=0pt,left=2pt,right=2pt,top=0.6pt,bottom=0.6pt,tcbox raise base}

\newcolumntype{Y}{>{\centering\arraybackslash}X}
\newcolumntype{L}[1]{>{\raggedright\arraybackslash}p{#1}}
\newcommand{\best}[1]{\textbf{#1}}

\newcommand{\tablelook}{%
  \fontsize{8.5}{10.0}\selectfont
  \setlength{\tabcolsep}{3.0pt}%
  \setlength{\heavyrulewidth}{0.8pt}%
  \setlength{\lightrulewidth}{0.45pt}%
  \setlength{\arrayrulewidth}{0.45pt}%
  \setlength{\doublerulesep}{1.0pt}%
  \setlength{\aboverulesep}{0pt}%
  \setlength{\belowrulesep}{0pt}%
  \renewcommand{\arraystretch}{1.11}%
  \arrayrulecolor{black!75}%
}

\definecolor{mdRule}{HTML}{ABC0D9}
\colorlet{mdMethod}{tablegroup}
\definecolor{mdAccent}{HTML}{2F5597}
\definecolor{promptteal}{HTML}{157A6E}
\definecolor{promptblue}{HTML}{2F5597}
\definecolor{promptplum}{HTML}{5E4B8B}
\newtcolorbox{promptbox}[2][promptteal]{
  enhanced,
  coltitle=white,
  fonttitle=\rmfamily\bfseries\fontsize{8.5}{10.2}\selectfont,
  fontupper=\rmfamily\fontsize{8.2}{9.8}\selectfont,
  title={#2},
  colback=#1!5!white,
  colframe=#1,
  colbacktitle=#1,
  boxrule=0.8pt,
  arc=1.6mm,
  outer arc=1.6mm,
  boxsep=0.3mm,
  toptitle=1.6mm,
  bottomtitle=1.6mm,
  lefttitle=2.4mm,
  righttitle=2.4mm,
  left=2.2mm,
  right=2.2mm,
  top=1.5mm,
  bottom=1.5mm,
  before skip=5.5pt,
  after skip=5.5pt,
  before upper={\raggedright\setlength{\parskip}{3pt}\setlength{\parindent}{0pt}}
}
\newcommand{\mdTab}{\tablelook\setlength{\aboverulesep}{1.0pt}\setlength{\belowrulesep}{1.0pt}}
\newcommand{\mdRuleLine}{\arrayrulecolor{mdRule}\midrule[0.45pt]\arrayrulecolor{black!75}}
\newcommand{\mdHead}[1]{\textcolor{mdAccent}{\textbf{#1}}}
\newcommand{\mdScore}[2]{\mbox{#1{\normalfont\fontsize{7.2}{8.4}\selectfont\,\(\pm\)#2}}}

\newtheorem{proposition}{Proposition}
\DeclareRobustCommand{\algref}[1]{\hyperref[#1]{Algorithm~\ref*{#1}}}
\DeclareRobustCommand{\propref}[1]{\hyperref[#1]{Proposition~\ref*{#1}}}

\newcommand{\lora}{LoRA}
\newcommand{\method}{MemDelta}
\newcommand{\methoddense}{MemDelta (w/o Gate)}

\definecolor{mdBurgundy}{HTML}{6B2C2C}
\definecolor{mdInkDark}{HTML}{1C1512}
\definecolor{mdAffilInk}{HTML}{2B221E}
\definecolor{mdCardBg}{HTML}{FAF3E2}
\definecolor{mdCardBd}{HTML}{E6D7B7}
\definecolor{mdDivider}{HTML}{E3D3B3}
\definecolor{mdLink}{HTML}{7A2E5C}
\definecolor{mdGoldSoft}{HTML}{E6C88B}
\definecolor{mdMuted}{HTML}{594E48}

\newcommand{\brandicon}[1]{\raisebox{-0.22em}{\includegraphics[height=1.15em]{figures/icons/#1}}}

\newcommand{\memdeltaseal}{%
  \begin{tikzpicture}[baseline=(current bounding box.center)]
    \fill[mdInkDark,rounded corners=2.2pt] (0,0) rectangle (1.36,1.36);
    \draw[mdGoldSoft!55,line width=0.45pt,rounded corners=1.5pt] (0.09,0.09) rectangle (1.27,1.27);
    \node[white,font=\rmfamily\bfseries\fontsize{16.5}{18}\selectfont] at (0.68,0.69) {M\kern-0.05em{\color{mdGoldSoft}$\Delta$}};
  \end{tikzpicture}%
}

\newtcolorbox{herocard}{%
  enhanced,
  colback=mdCardBg,
  colframe=mdCardBd,
  boxrule=0.65pt,
  arc=6pt,
  left=16.5pt,right=16.5pt,top=11pt,bottom=9pt,
  before skip=0pt,after skip=10pt
}

\fancypagestyle{arxivbody}{%
  \fancyhf{}
  \fancyhead[L]{\sffamily\fontsize{7.8}{9}\selectfont\color{mdMuted}\method{}: Learning Long-Term Parametric Memory through Selective Delta-Rule Updates}
  \fancyhead[R]{\sffamily\fontsize{7.8}{9}\selectfont\bfseries\color{mdBurgundy}PREPRINT}
  \fancyfoot[C]{\sffamily\fontsize{8.5}{9.5}\selectfont\color{mdMuted}\thepage}
  \renewcommand{\headrulewidth}{0.4pt}
  \renewcommand{\headrule}{\hbox to\headwidth{\color{mdDivider}\leaders\hrule height \headrulewidth\hfill}}
  
}
\begin{document}

\onecolumn
\raggedbottom
\thispagestyle{empty}
\enlargethispage{16pt}
\vspace*{-20pt}

\begin{herocard}
  {\centering
    {\fontsize{17.5}{21.8}\selectfont\bfseries\color{mdBurgundy}%
      \method{}: Learning Long-Term Parametric Memory\\
      for LLM Agents through Selective Delta-Rule Updates\par}
    \vspace{7.5pt}
    {\fontsize{10.1}{13.2}\selectfont\bfseries\color{mdInkDark}%
      Chenxu Zhang$^{1,2,\dagger}$,\enspace Weihan Peng$^{3}$,\enspace Pingwei Sun$^{1}$,\enspace Jianchao Tan$^{1,\dagger}$,\enspace Han Luo$^{4}$,\\
      Xincheng Wei$^{1}$,\enspace Jiaxin Guo$^{5}$,\enspace Yiyan Peng$^{6}$,\enspace Kefeng Zhang$^{1}$,\enspace Yuchen Xie$^{1}$,\enspace Xunliang Cai$^{1}$\par}
    \vspace{4pt}
    {\fontsize{9.2}{11.8}\selectfont\color{mdAffilInk}%
      $^{1}$Meituan\quad $^{2}$Imperial College London\quad $^{3}$Shanghai Jiao Tong University\\
      $^{4}$University of Washington\quad $^{5}$Fudan University\quad $^{6}$Northwestern University\par}
  }

  \vspace{6pt}
  {\color{mdDivider}\hrule height 0.5pt}
  \vspace{6pt}

  {\fontsize{9.75}{12.35}\selectfont\color{mdInkDark}%
    \renewenvironment{abstract}{\noindent\textbf{\color{mdBurgundy}Abstract.}\hspace{4.5pt}\ignorespaces}{\par}%
    \begin{abstract}
Long-running LLM agents require memory that evolves across sessions without eroding earlier knowledge.
Parametric memory compresses interactions into a fixed-size state decoded into a reusable low-rank adapter, avoiding growing prompts and per-query retrieval.
Yet coordinate-wise recurrent updates couple retention with overwriting, so new or noisy sessions interfere with competing preferences.
We introduce \textbf{\method{}}, a recurrent parametric memory framework built on selective delta-rule consolidation that decouples \emph{what to revise} from \emph{how strongly to write}.
At each session, \method{} first applies non-expansive projection subtraction along learned directions while leaving orthogonal memory intact.
It then merges refined session content into a candidate state and scales each slot update through a decoupled selective write gate.
Evaluations across four long-term memory benchmarks and three backbones confirm consistent gains in a fixed 352\,KiB state: with Qwen3-8B on PERMA, PersonaMem-v2, and PrefEval, \method{} reaches 70.63\% macro accuracy, exceeding the strongest parametric and textual baselines by 6.24 and 18.34\,pp.
Equal-parameter ablations and interference analyses confirm directional subtraction as the primary driver while gating boosts shift robustness, writing $4.5\times$ faster than text summaries while reusing a fixed 36\,MiB adapter across queries.
\end{abstract}
}

  \vspace{6pt}
  {\color{mdDivider}\hrule height 0.5pt}
  \vspace{6pt}

  \noindent\begin{minipage}[c]{0.82\linewidth}
    \renewcommand{\arraystretch}{1.16}%
    {\fontsize{9.0}{11.2}\selectfont
      \begin{tabular}{@{}c@{\hspace{6pt}}l@{\hspace{9pt}}l@{}}
        \brandicon{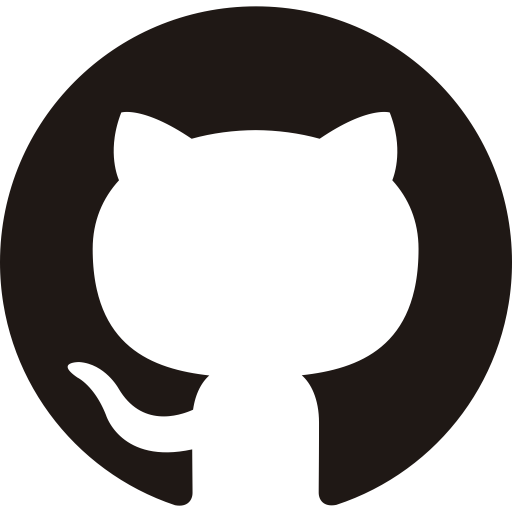}      & \textbf{\color{mdInkDark}GitHub:} & \href{https://github.com/Tasselszcx/MemDelta}{\textcolor{mdLink}{\texttt{https://github.com/Tasselszcx/MemDelta}}} \\
        \brandicon{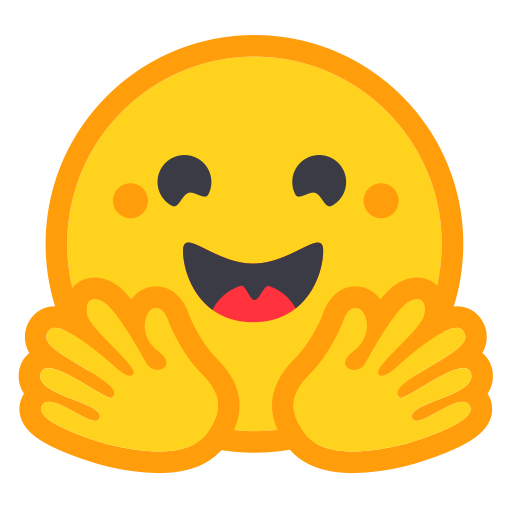} & \textbf{\color{mdInkDark}Models:} & \href{https://huggingface.co/Tassels-zcx/MemDelta}{\textcolor{mdLink}{\texttt{https://huggingface.co/Tassels-zcx/MemDelta}}} \\
        \brandicon{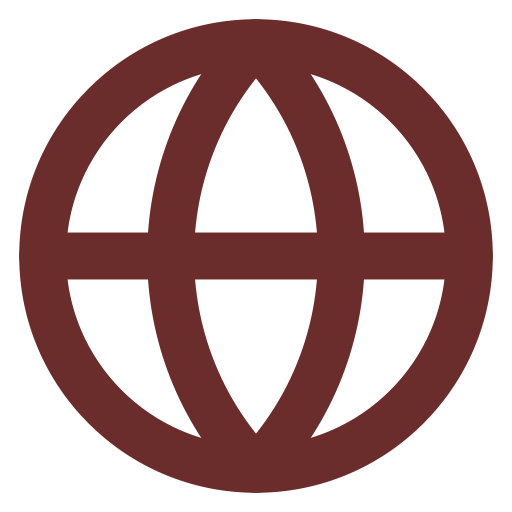}        & \textbf{\color{mdInkDark}Blog:}   & \href{https://tasselszcx.github.io/MemDelta/}{\textcolor{mdLink}{\texttt{https://tasselszcx.github.io/MemDelta/}}} \\
        \brandicon{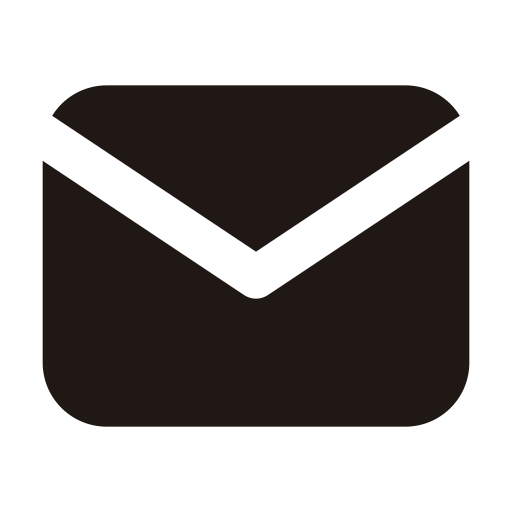}       & \textbf{\color{mdInkDark}Email:}  & \href{mailto:cz3625@ic.ac.uk}{\textcolor{mdLink}{\texttt{cz3625@ic.ac.uk}}},\ \href{mailto:tanjianchao02@meituan.com}{\textcolor{mdLink}{\texttt{tanjianchao02@meituan.com}}}
      \end{tabular}%
    }%
  \end{minipage}\hfill
  \begin{minipage}[c]{0.16\linewidth}
    \raggedleft\memdeltaseal
  \end{minipage}
\end{herocard}

\noindent\begin{minipage}{\textwidth}
  \centering
  \includegraphics[width=\linewidth]{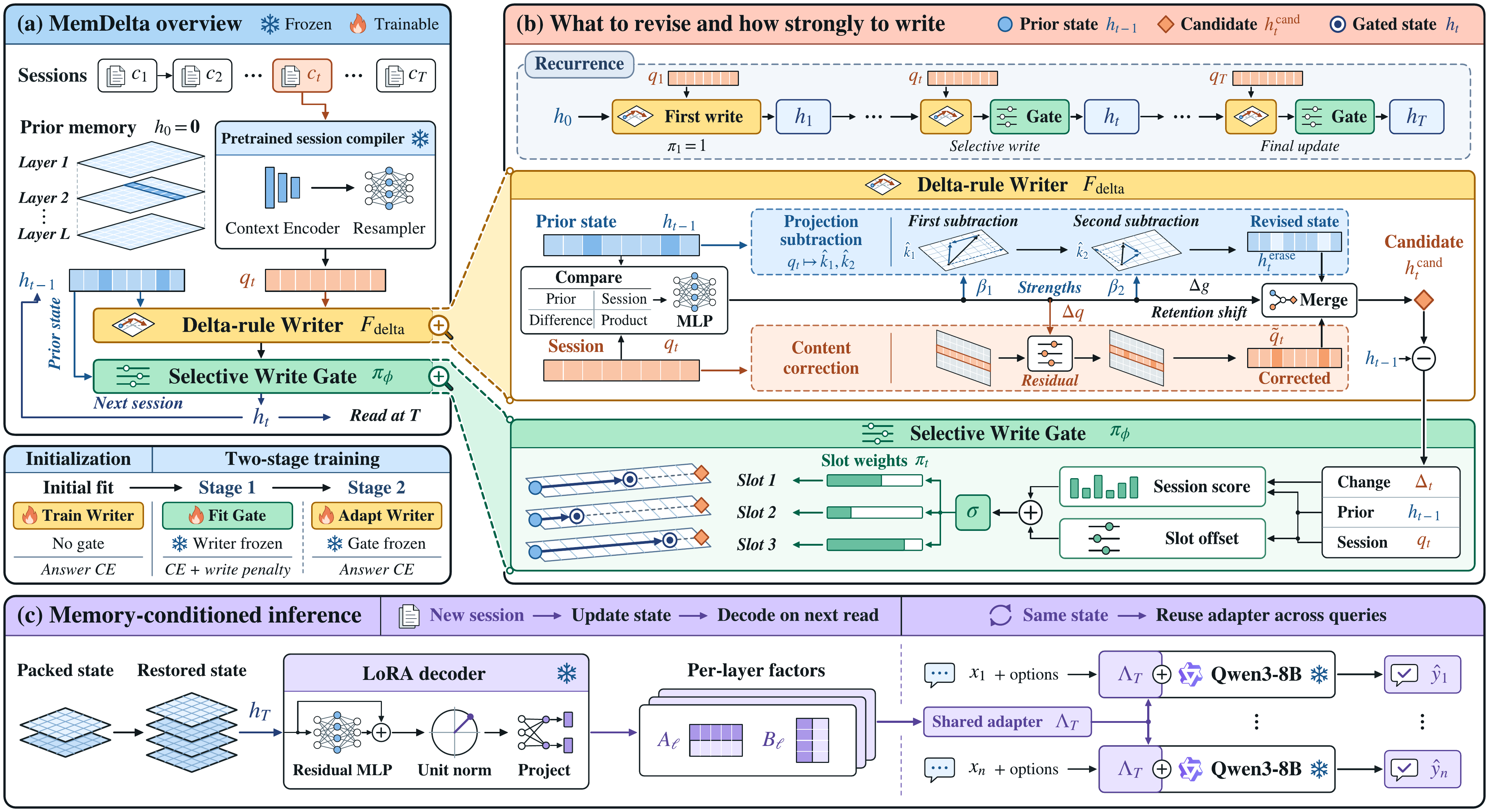}\par
  \captionsetup{justification=raggedright,singlelinecheck=false,font=10pt,labelfont={bf,color=mdInkDark},skip=5pt}
  \captionof{figure}{\textbf{Overview of \method{}.}}\label{fig:overview}
  \definecolor{mdTrain}{HTML}{305F86}
  \definecolor{mdWrite}{HTML}{9C4525}
  \definecolor{mdRead}{HTML}{604C87}
  \newcommand{\mdPanelNote}[4]{%
    \begin{minipage}[t]{0.317\linewidth}
      \raggedright\color{mdInkDark}\fontsize{9.25}{11.15}\selectfont
      {\color{#1!60}\hrule height 0.9pt}\vspace{3pt}
      {\fontsize{10}{11.5}\selectfont\bfseries\color{#1}(#2) #3\par}
      \vspace{1pt}#4\par
    \end{minipage}}
  \par\nointerlineskip\vspace{5pt}
  \noindent
  \mdPanelNote{mdTrain}{a}{Training the writer}{%
    A frozen compiler encodes each session. We fit the writer, freeze it to train the gate, then adapt the writer with the gate fixed.}\hfill
  \mdPanelNote{mdWrite}{b}{Updating memory}{%
    The delta-rule writer revises the old state along two learned directions and merges new content. The gate scales each slot's update.}\hfill
  \mdPanelNote{mdRead}{c}{Reusing the adapter}{%
    A frozen decoder turns the final state into a \lora{} adapter. The reader reuses it across queries without re-encoding the history.}
\end{minipage}

\par\vfill
{\color{mdDivider}\hrule height 0.5pt}\vspace{3pt}
\noindent{\fontsize{8.7}{10.5}\selectfont\color{mdAffilInk}$^{\dagger}$Corresponding authors (\texttt{cz3625@ic.ac.uk}, \texttt{tanjianchao02@meituan.com}).\par}

\def\arxivoverviewplaced{1}
\twocolumn
\flushbottom

\section{Introduction}
\label{sec:intro}

A travel assistant learns that a user prefers morning flights, aisle seats, quiet rooms, and vegetarian meals. After a schedule change, the user asks to fly in the evening.
The next flight booking tests whether the assistant adopts the new departure time while retaining the seat preference; a dinner reservation weeks later tests whether that update disturbed an unrelated fact.
At write time, the assistant has seen neither request.

\ifdefined\arxivoverviewplaced\else
\begin{figure*}[!t]
\centering
\includegraphics[width=\textwidth]{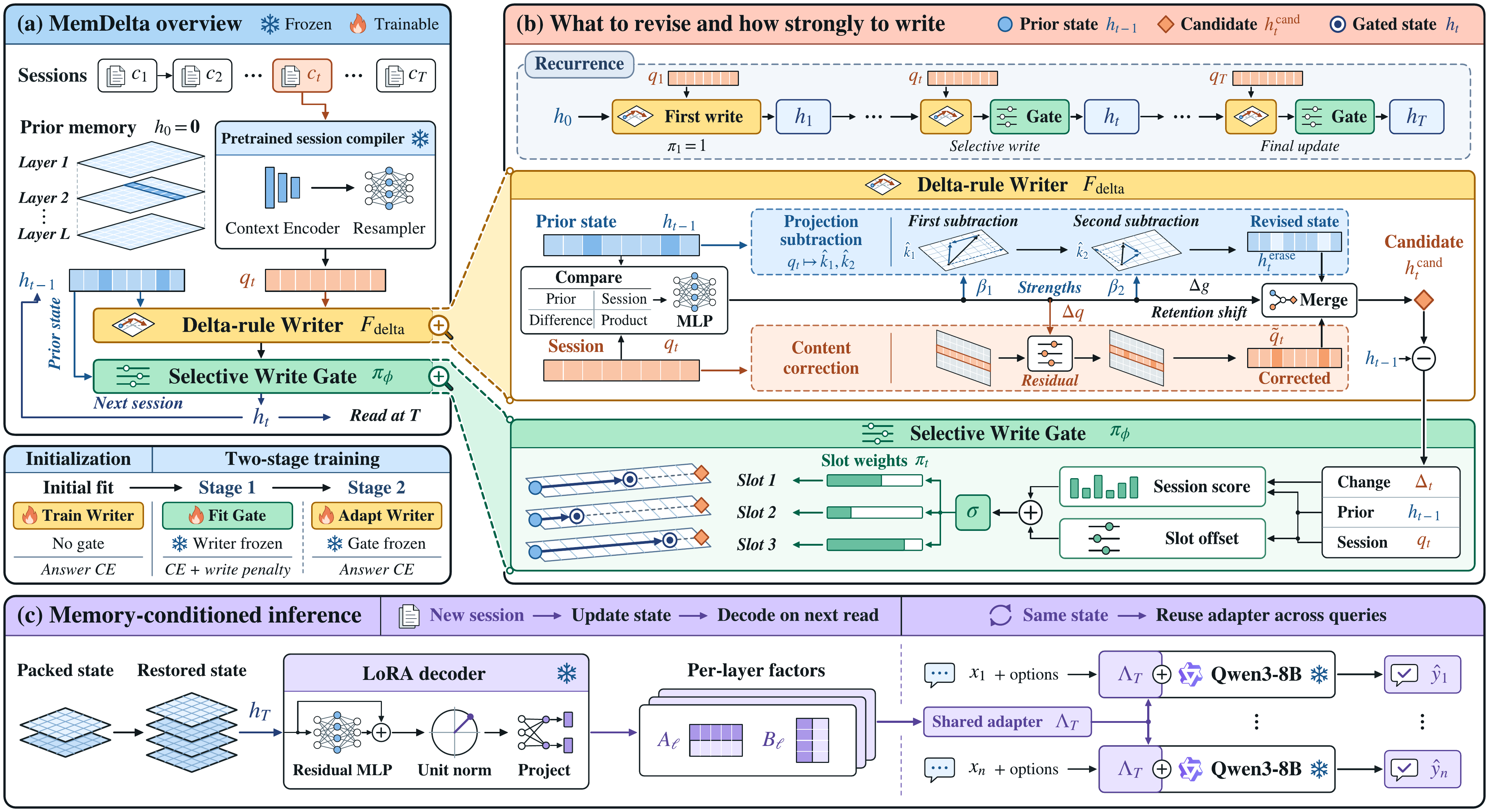}
\caption{\textbf{Overview of \method{}.}
\textbf{(a)} A frozen compiler encodes each session; after fitting the ungated writer, we freeze it to learn the gate and then freeze the gate to adapt the writer.
\textbf{(b)} The delta-rule writer forms a candidate (\emph{what to revise}) and the selective gate scales each slot's change (\emph{how strongly to write}).
\textbf{(c)} A frozen decoder maps the final state to one \lora{} adapter reused across queries.}
\label{fig:overview}
\end{figure*}
\fi

This example captures a core challenge for long-term language agents, documented empirically on real multi-domain and preference-withdrawal histories in \appref{app:case-study}: histories grow with every turn, yet any request typically needs only a few past sentences.
Retrieval stores external records and selects passages per query \citep{park2023generative,chhikara2025mem0}.
Full-context prompting exposes the entire history, raising compute cost and obscuring key details \citep{liu2024lost}, while key--value (KV) compression trims attended positions \citep{xiao2024streamingllm,li2024snapkv,kim2025kvzip}.
Parametric memory instead amortizes repeated queries by compiling context into a low-rank adapter for a frozen reader \citep{hu2022lora,charakorn2026doc}, and recurrent formulations extend this across sessions via a fixed-size state decoded once per history \citep{zhao2026rpmem}.

Under a fixed-size state, however, coordinate-wise interpolation suffers from two coupled limitations.
First, because every updated coordinate lies between its old and incoming values, the writer cannot attenuate a conflicting preference direction without perturbing competing facts across shared coordinates.
Second, applying this merge uniformly forces a brittle retention--plasticity tradeoff: admitting less protects existing preferences but leaves stale facts intact, whereas admitting more lets noisy or off-topic turns erode earlier memory.

\rqcallout{How can a fixed-size memory integrate new sessions while preserving competing preferences?}

We propose \textbf{\method{}}, decoupling each memory update into two decisions under a frozen compiler, decoder, and reader trained solely from downstream answers (\figref{fig:overview}).

\textbf{What to revise.}
Inspired by fast-weight delta rules \citep{schlag2021linear,yang2024deltanet,yang2025gateddelta}, our delta-rule writer predicts two directions per slot from the incoming session and compares it against the prior state to set each subtraction fraction.
This modifies only the span of those directions while leaving the orthogonal complement intact, before correcting and merging the incoming content into a candidate state.

\textbf{How strongly to write.}
A selective write gate assigns one scalar weight per slot controlling how much of the candidate update is accepted.
We first train the ungated writer for QA, freeze it to learn the gate under a write-strength penalty, and then adapt the writer to the gated trajectory.
This staged design isolates directional revision from write sparsity during analysis, while inference stays a single forward pass per session updating the 352\,KiB state to decode a 36\,MiB adapter.

Our main contributions are summarized below:
\begin{itemize}[leftmargin=1.2em,topsep=2.5pt,itemsep=2pt,parsep=0pt]
\item \textbf{Problem characterization.} We identify cross-session interference in fixed-size recurrent parametric memory, showing why coordinate-wise interpolation couples preference revision with overwriting competing facts across multi-domain histories and distractors (\secref{sec:method-bg}, \secref{sec:analysis}, \appref{app:case-study}).
\item \textbf{Framework.} We propose \method{}, decoupling \emph{what to revise} (non-expansive two-direction projection subtraction preserving orthogonal memory, \propref{prop:nonexpansive}) from \emph{how strongly to write} (two-stage selective write gating; \secref{sec:method-ops}, \secref{sec:method-sparse}).
\item \textbf{Empirical validation.} Experiments across four long-term memory benchmarks (spanning up to 274K average tokens) and three backbones, together with equal-parameter ablations, interference analyses, and end-to-end serving measurements, validate directional revision, shift robustness, and fast constant-size updates (Sections~\ref{sec:main-results}--\ref{sec:lifecycle}).
\end{itemize}

\section{Method}
\label{sec:method}

\method{} decouples each cross-session memory update into two stages (\figrefsub{fig:overview}{b}): a delta-rule writer forms candidate state $h_t^{\text{cand}}$ (\emph{what to revise}) from $h_{t-1}$ and incoming encoding $q_t$, and a selective gate scales each slot's update (\emph{how strongly to write}).

\subsection{Problem Setup and Background}
\label{sec:method-bg}

We consider an agent observing an ordered stream of dialogue sessions $c_{1:T}=(c_1,\dots,c_T)$ before answering a query $x$.
A frozen compiler $C_\xi$ maps each session $c_t$ into a fixed-shape tensor $q_t \in \mathbb{R}^{L \times R \times d}$ via a ModernBERT-base encoder \citep{warner2024modernbert} and a Perceiver resampler producing $R$ width-$d$ slots for each of $L$ reader layers \citep{jaegle2021perceiver,zhao2026rpmem}.
For Qwen3-8B ($L{=}36$, $R{=}8$, $d{=}512$), the FP32 state takes 576\,KiB and packs losslessly to 352\,KiB across 22 unique encoder blocks (\appref{app:state-packing}).
At query time, a frozen decoder $D_\omega$ maps $h_T$ to a 36\,MiB \lora{} adapter $\Lambda_T$ (\appref{app:compiler}), and the frozen reader $f_\theta$ scores candidate answers $y$ via $p_{\theta\oplus\Lambda_T}(y \mid x)$; queries reuse $\Lambda_T$, while new sessions resume from $h_T$ (\figrefsub{fig:overview}{c}).

\paragraph{Limitation of coordinate-wise interpolation.}
In RPMem \citep{zhao2026rpmem}, a single retention gate integrates sessions coordinate-wise across every slot:
\begin{equation}
\label{eq:rpmem-update}
\begin{aligned}
 z_t &= \sigma\!\left([h_{t-1};\,q_t]\,W_g + b_g\right),\\
 h_t &= z_t\odot h_{t-1} + (1-z_t)\odot q_t,
\end{aligned}
\end{equation}
where $[\cdot\,;\cdot]$ denotes concatenation, $\sigma$ is the sigmoid, $\odot$ is elementwise multiplication, and $W_g\in\mathbb{R}^{2d\times d}$, $b_g\in\mathbb{R}^d$ are shared across all $L\times R$ slots starting from $h_0=0$.
Because $z_t \in (0,1)^d$, every coordinate of $h_t$ is confined to the interval between $h_{t-1}$ and $q_t$.
For instance, given $h=(2,1)$ and $q=(3,2)$, coordinate-wise interpolation cannot lower the first coordinate below $2$, whereas subtracting half of $h$'s projection along $(1,-1)$ reaches $(1.75,1.25)$ while preserving its projection along $(1,1)$---motivating a directional revision before merging.

\subsection{Delta-Rule Writer}
\label{sec:method-ops}

\paragraph{Directional projection subtraction.}
Following fast-weight delta rules \citep{schlag2021linear,yang2024deltanet}, we revise $h_{t-1}$ along learned directions before merging.
Per slot, a comparison network maps the normalized prior state, normalized encoding, their difference, and elementwise product to a 64-d feature $u_t$ (\appref{app:param-details}).
For $t \ge 2$, a parallel branch maps $q_t$ alone to two unit-bounded directions $\hat{k}_{t,1}, \hat{k}_{t,2} \in \mathbb{R}^d$ ($\|\hat{k}_{t,i}\|_2 \le 1$), while $u_t$ predicts subtraction strengths $\beta_{t,1}, \beta_{t,2} \in (0,1)$ applied sequentially:
\begin{equation}
\label{eq:delta-erase}
\begin{aligned}
 h_t^{(1)} &= h_{t-1} - \beta_{t,1} \langle h_{t-1}, \hat{k}_{t,1}\rangle \hat{k}_{t,1}, \\
 h_t^{\text{erase}} &= h_t^{(1)} - \beta_{t,2} \langle h_t^{(1)}, \hat{k}_{t,2}\rangle \hat{k}_{t,2},
\end{aligned}
\end{equation}
with $h_1^{\text{erase}}=0$; since $\hat{k}_{t,1}$ and $\hat{k}_{t,2}$ need not be orthogonal, the second step acts on $h_t^{(1)}$.
Deriving $\hat{k}_{t,i}$ from $q_t$ alone anchors target directions while $u_t$-conditioned $\beta_{t,i}$ erases only on conflict; two steps revise coupled aspects without norm growth.

\paragraph{Residual content merge.}
Two zero-initialized residual heads on $u_t$ then refine the incoming content, $\tilde{q}_t = q_t + \Delta q_t$ (bounded by the slot RMS of $q_t$), and shift the retention logits by $\Delta g_t \in [-2,2]^d$.
The writer with parameters $\psi$ outputs the candidate state:
\begin{equation}
\label{eq:delta-write}
\begin{aligned}
 \tilde{z}_t &= \sigma\!\left([h_t^{\text{erase}};\, \tilde{q}_t]\,W_g + b_g + \Delta g_t\right), \\
 h_t^{\text{cand}} &= \tilde{z}_t \odot h_t^{\text{erase}} + (1 - \tilde{z}_t) \odot \tilde{q}_t.
\end{aligned}
\end{equation}
Subtraction strengths start near 0.029 ($\beta_{t,i}{=}\sigma(-3.5)$), adding 297.2K parameters over RPMem (822.0K active total); our ungated variant (\emph{w/o Gate}) sets $h_t = h_t^{\text{cand}}$.

\paragraph{Geometric properties.}
Removing bounded projections along $\hat{k}_{t,i}$ gives two guarantees (\appref{app:prop-proof}):
\begin{proposition}[Subspace locality and non-expansion]
\label{prop:nonexpansive}
For any slot at session $t \ge 2$, let $S_t = \operatorname{span}(\hat{k}_{t,1}, \hat{k}_{t,2})$. The sequential subtraction in Eq.~\eqref{eq:delta-erase} satisfies:
\textup{(i)} \textbf{orthogonal invariance}, $\langle h_t^{\text{erase}}, v \rangle = \langle h_{t-1}, v \rangle$ for every $v \perp S_t$; and
\textup{(ii)} \textbf{non-expansion}, $\|h_t^{\text{erase}}\|_2 \le \|h_{t-1}\|_2$, with equality if and only if $h_{t-1} \perp S_t$.
\end{proposition}
Before Eq.~\eqref{eq:delta-write} merges incoming content, components orthogonal to $S_t$ stay undisturbed while conflicting directions in $S_t$ are selectively attenuated.

\subsection{Selective Write Gate}
\label{sec:method-sparse}

\paragraph{Slot-level selective gating.}
While the writer mixes coordinates individually, a lightweight outer gate $\pi_\phi(h_{t-1}, q_t, \Delta_t)$ (67.9K parameters) scales the full slot change $\Delta_t = h_t^{\text{cand}} - h_{t-1}$ by pooling session alignment and scale statistics with per-slot features (\appref{app:param-details}) into a scalar weight $\pi_t \in (0,1)$:
\begin{equation}
\label{eq:skip-gate}
 h_t = h_{t-1} + \pi_t \odot \Delta_t,
\end{equation}
with $\pi_1=1$. Whereas $\beta_{t,i}$ attenuates specific subspaces inside the writer, $\pi_t$ scales the post-merge update.

\paragraph{Two-stage training and inference.}
From a trained ungated writer $\psi$, we optimize $(\psi,\phi)$ in two stages (\algref{alg:two-stage}) under answer cross-entropy $\mathcal{L}_{\text{CE}} = -\log p_{\theta\oplus\Lambda_T}(y \mid x)$:
\begin{equation}
\label{eq:two-stage-obj}
\begin{aligned}
 \text{Stage~1:}\;& \min_{\phi}\, \mathcal{L}_{\text{CE}}(\psi,\phi) + \lambda_\pi\bar{\pi}_{2:T}, \\
 \text{Stage~2:}\;& \min_{\psi}\, \mathcal{L}_{\text{CE}}(\psi,\phi^\star),
\end{aligned}
\end{equation}
where $\bar{\pi}_{2:T}$ averages write weights over $t \ge 2$ with $\lambda_\pi=0.06$ (detaching $h_{t-1}$ only in the penalty).
Stage~1 fits the gate $\phi$ with $\psi$ fixed; Stage~2 adapts the writer $\psi$ with $\phi^\star$ fixed.
This prevents the sparsity penalty from collapsing $\pi_t$ before revision is learned or inflating update norms, letting Stage~2 sharpen edits under a fixed schedule.

\begin{algorithm}[t]
\caption{Two-stage training of \method{}}
\label{alg:two-stage}
\begin{algorithmic}[1]
\REQUIRE Frozen $C_\xi,D_\omega,f_\theta$, writer $\psi$, labeled histories, $\lambda_\pi$.
\STATE Initialize $\pi_\phi$ so $\pi_t=0.5$ for $t>1$.
\FOR{$s\in\{1,2\}$ (train $\phi$ if $s{=}1$, else $\psi$)}
  \FOR{each training example $(q_{1:T},x,y)$}
    \STATE Set $h_0=0$; unroll $h_{1:T}$ via Eqs.~\eqref{eq:delta-erase}--\eqref{eq:skip-gate}.
    \STATE Decode $\Lambda_T=D_\omega(h_T)$ and update active module via Eq.~\eqref{eq:two-stage-obj}.
  \ENDFOR
\ENDFOR
\STATE \textbf{return} $(\psi^\star,\phi^\star)$
\end{algorithmic}
\end{algorithm}

At deployment (\algref{alg:online}), all modules are frozen: \method{} updates a user's state in one $O(LRd^2)$ forward pass independent of horizon $T$, avoiding the test-time optimization required by prior adaptive memory methods \citep{sun2024ttt,behrouz2025titans,chen2026latent}, and supporting task-specific and shared writers (\appref{app:hyperparams}).

\section{Experiments}
\label{sec:experiments}

\begin{table*}[!t]
\centering\begingroup\tablelook
\fontsize{7.7}{9.1}\selectfont
\definecolor{tRule}{HTML}{B8C4D4}
\definecolor{tSumCol}{HTML}{F6F8FB}
\definecolor{tSumHd}{HTML}{EBF0F7}
\newcommand{\tRule}{\arrayrulecolor{tRule}\midrule[0.45pt]\arrayrulecolor{black!75}}
\newcommand{\tBest}[1]{\bestcell{#1}}
\newcommand{\tNext}[1]{\secondcell{#1}}
\newcommand{\tSubH}[1]{{\fontsize{6.95}{8.2}\selectfont\textbf{#1}}}
\newcommand{\tSumH}[1]{\cellcolor{tSumHd}{\fontsize{6.95}{8.2}\selectfont\textcolor{figureaccent}{\textbf{#1}}}}
\newcommand{\tType}[2]{\multirow{#1}{*}{\textbf{\textcolor{black!75}{#2}}}}
\setlength{\tabcolsep}{1.0pt}
\renewcommand{\arraystretch}{1.04}
\begin{tabularx}{\textwidth}{>{\hspace{1.8pt}}l<{\hspace{2.2pt}}|>{\hspace{2.2pt}}l<{\hspace{2.2pt}}|*{4}{Y}!{\metricsep}>{\columncolor{tSumCol}}Y|*{2}{Y}!{\metricsep}>{\columncolor{tSumCol}}Y|*{3}{Y}!{\metricsep}>{\columncolor{tSumCol}}Y|>{\columncolor{tSumCol}}Y}
\toprule
\multirow{2}{*}{\textbf{Type}} & \multirow{2}{*}{\textbf{Method}}
& \multicolumn{5}{c|}{\textbf{PERMA}}
& \multicolumn{3}{c|}{\textbf{PersonaMem-v2}}
& \multicolumn{4}{c|}{\textbf{PrefEval}}
& \cellcolor{tSumHd}{\fontsize{7.2}{8.4}\selectfont\textcolor{figureaccent}{\textbf{Macro}}}\\
\cmidrule(lr){3-7}\cmidrule(lr){8-10}\cmidrule(lr){11-14}
& & \tSubH{SD-C} & \tSubH{SD-N} & \tSubH{MD-C} & \tSubH{MD-N} & \tSumH{Core}
& \tSubH{Self} & \tSubH{Current} & \tSumH{Overall}
& \tSubH{10} & \tSubH{70} & \tSubH{300} & \tSumH{Avg.} & \cellcolor{tSumHd}{\fontsize{7.2}{8.4}\selectfont\textcolor{figureaccent}{\textbf{Avg.}}}\\
\midrule
\tType{2}{Ref.}
 & No Context & 66.73 & 66.73 & 54.60 & 54.60 & 60.66 & 25.28 & 25.42 & 25.74 & 36.67 & 39.82 & 39.07 & 38.52 & 41.64\\
 & Gold State & 72.70 & 72.23 & 66.06 & 65.47 & 69.12 & 64.05 & 69.16 & 57.90 & 80.18 & 80.74 & 80.00 & 80.31 & 69.11\\
\tRule
\tType{5}{Text}
 & Rolling Summary & 39.57 & 40.27 & 23.34 & 27.41 & 32.65 & 25.46 & 25.32 & 26.58 & 44.26 & 45.19 & 45.19 & 44.88 & 34.70\\
 & LightMem & 56.63 & 56.20 & 40.72 & 40.20 & 48.44 & 31.42 & 34.51 & 30.46 & \tBest{81.30} & \tBest{79.07} & \tNext{73.52} & \tBest{77.96} & 52.29\\
 & Mem0 & 57.57 & 58.57 & 41.03 & 42.10 & 49.82 & 30.26 & 31.90 & 30.02 & 73.15 & 65.19 & 61.67 & 66.67 & 48.84\\
 & RAG (BGE-M3) & 63.00 & 62.53 & 49.16 & 47.46 & 55.54 & 31.13 & 31.70 & 30.32 & 59.26 & 54.63 & 50.74 & 54.88 & 46.91\\
 & Full Context & 76.47 & 73.03 & 70.72 & 69.95 & 72.54 & 32.72 & 33.97 & 31.10 & 60.00 & 45.00 & 40.56 & 48.52 & 50.72\\
\tRule
\tType{4}{KV}
 & StreamingLLM (256) & 53.23 & 53.17 & 38.96 & 39.98 & 46.34 & 24.41 & 24.51 & 25.02 & 38.89 & 40.74 & 40.93 & 40.19 & 37.18\\
 & SnapKV-Offline (256) & 55.03 & 55.57 & 39.20 & 43.51 & 48.33 & 26.62 & 27.35 & 26.76 & 38.33 & 40.56 & 39.44 & 39.44 & 38.18\\
 & StreamingLLM (1,024) & 50.73 & 51.93 & 35.91 & 37.73 & 44.07 & 25.82 & 26.16 & 26.18 & 38.33 & 40.93 & 40.74 & 40.00 & 36.75\\
 & SnapKV-Offline (1,024) & 58.60 & 59.37 & 43.31 & 44.85 & 51.53 & 30.10 & 30.86 & 29.30 & 39.26 & 39.07 & 40.00 & 39.44 & 40.09\\
\tRule
\tType{3}{Param.}
 & SFT & 78.00 & 71.47 & 49.30 & 42.61 & 60.35 & 33.65 & 35.47 & 31.64 & 57.22 & 40.00 & 38.15 & 45.12 & 45.70\\
 & Metis-9B & 80.87 & 80.47 & 80.17 & \tNext{79.29} & 80.20 & 30.24 & 31.32 & 29.64 & 43.89 & 39.07 & 39.82 & 40.93 & 50.26\\
 & RPMem (local) & \tNext{89.62} & \tNext{90.00} & \tNext{80.43} & 79.12 & \tNext{84.79} & \tNext{39.00} & \tNext{42.19} & \tNext{37.71} & 66.73 & 71.73 & \tNext{73.52} & 70.66 & \tNext{64.39}\\
\midrule
\rowcolor{tableours}\textbf{Ours}
 & \textbf{\method{}}
 & \tBest{94.76} & \tBest{94.16} & \tBest{87.10} & \tBest{86.49} & \tBest{90.63}
 & \tBest{46.49} & \tBest{51.07} & \tBest{44.15}
 & \tNext{75.68} & \tNext{77.28} & \tBest{78.39} & \tNext{77.12} & \tBest{70.63}\\
\rowcolor{tablegroup}\multicolumn{2}{>{\hspace{1.8pt}}l<{\hspace{2.2pt}}|}{\textbf{\textcolor{figureaccent}{$\Delta$ vs.\ RPMem (pp)}}}
 & +5.14 & +4.16 & +6.67 & +7.37 & \textbf{+5.84}
 & +7.49 & +8.88 & \textbf{+6.44}
 & +8.95 & +5.55 & +4.87 & \textbf{+6.46} & \textbf{+6.24}\\
\bottomrule
\end{tabularx}
\endgroup
\caption{\textbf{Cross-session memory accuracy (\%) across PERMA, PersonaMem-v2, and PrefEval.} SD/MD: single/multi-domain; C/N: clean/noisy; PrefEval tests 10/70/300 distractor turns; Macro Avg.\ averages Core, Overall, and Avg.\ equally. \textbf{Bold} (rose) and \underline{underline} (blue) mark 1st/2nd non-reference methods; KV numbers show retained positions. Reference, text, SFT, and Metis-9B results are taken from \citet{zhao2026rpmem}; KV controls, local RPMem, and \method{} are evaluated locally (3-seed mean for RPMem and \method{}; \appref{app:main-seeds}).}
\label{tab:main-native}
\end{table*}

\subsection{Experimental Setup}

\paragraph{Benchmarks and metrics.}
PERMA \citep{liu2026perma} tests memory formation, revision, and interference across sessions (10 users, 2,188 Qs; clean/noisy single-domain SD and multi-domain MD splits plus Core mean).
PersonaMem-v2 \citep{jiang2025personamem} derives independent queries from implicit profiles (200 personas, 5,000 Qs; Overall, Self, Current).
PrefEval \citep{zhao2025prefeval} tests recall after 10, 70, and 300 distractor turns (1,620 Qs).
Macro Avg.\ weights all three equally (gains in pp; \appref{app:main-seeds}).

\paragraph{Baselines.}
Parametric baselines include local RPMem \citep{zhao2026rpmem}, Metis-9B \citep{zhang2026metis}, and SFT.
Offline KV controls include SnapKV-Offline \citep{li2024snapkv} and StreamingLLM \citep{xiao2024streamingllm} (256/1,024 positions).
Textual methods include LightMem \citep{fang2026lightmem}, Mem0 \citep{chhikara2025mem0}, Rolling Summary, RAG \citep{lewis2020rag} (BGE-M3), and Full Context, alongside No Context and Gold State references (\tabref{tab:main-native}; \appref{app:kv-complete}).

\paragraph{Protocol.}
Main runs use Qwen3-8B (non-thinking); transfer covers Qwen3-4B, Ministral-3-8B, and MINTEval (274K avg.\ tokens; \secref{sec:lifecycle}).
PERMA uses 10-fold leave-one-user-out splits; PersonaMem-v2 and PrefEval use official splits.
We train the compiler and decoder once on 664,128 sessions (\appref{app:compiler}) and freeze them across local RPMem, \method{}, and ablations over three seeds (42, 73, 101; \appref{app:statistics}).

\subsection{Main Results}
\label{sec:main-results}

\paragraph{Aggregate cross-session recall.}
Across all three independently constructed cross-session benchmarks (8,808 queries), \method{} obtains the strongest non-oracle aggregate performance at 70.63\% macro accuracy, decoding one reused adapter per history before any query with no answers written back (\tabref{tab:main-native}).
It surpasses the strongest textual baseline by 18.34\,pp, the strongest offline KV baseline by 30.54\,pp, and three-seed local RPMem (64.39\%) by 6.24\,pp under the same frozen compiler, decoder, and reader.
\method{} ranks first among non-oracle methods across all four PERMA Core splits (90.63\%, +5.84\,pp vs.\ local RPMem; 91.31\% across all seven variants, \tabref{tab:perma-cross-backbone}), all PersonaMem-v2 metrics (44.15\% Overall, +6.44\,pp), and 300-turn PrefEval (78.39\%; 77.12\% Avg., +6.46\,pp).
All nine benchmark--seed pairs favor \method{} (70.58\%--70.72\% macro; \tabref{tab:main-seeds}, \tabref{tab:main-submetrics}), demonstrating consistent gains across distinct evaluation constructions.

\paragraph{Multi-domain and current-preference recall.}
Breaking down these gains shows the largest margins when competing preferences share the 352\,KiB state.
On noisy PERMA histories, the lead over local RPMem widens from 4.16\,pp on a single domain to 7.37\,pp across multiple domains (86.49\% vs.\ 79.12\%; analyzed within users in \secref{sec:analysis}).
On PersonaMem-v2, \method{} raises overall recall by 6.44\,pp and current-preference accuracy by 8.88\,pp (51.07\% vs.\ 42.19\%), confirming stronger tracking of active user facts.

\begin{figure}[!t]
\centering
\includegraphics[width=\figwidewidth]{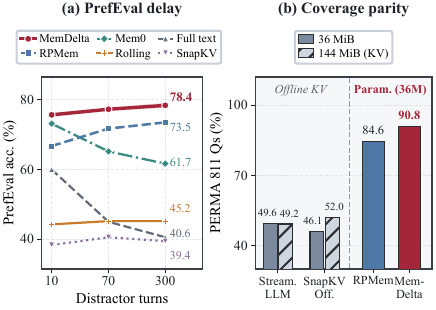}
\caption{\textbf{Long-delay recall and coverage parity.}
\textbf{(a)} PrefEval accuracy across turns (\method{}: 3-seed $\pm 1$ SD; SnapKV: 256 pos.).
\textbf{(b)} 811 untruncated PERMA questions (solid: 36\,MiB; hatched: 144\,MiB KV).}
\label{fig:main-equal}
\end{figure}

\paragraph{Long-delay preference recall.}
PrefEval further reveals how methods respond as intervening history grows across the same 180 preference sources (540 questions per delay).
From 10 to 300 turns, full-context accuracy falls from 60.00\% to 40.56\%, Mem0 from 73.15\% to 61.67\%, and LightMem from 81.30\% to 73.52\% (while LightMem scores 48.44\% on PERMA and 30.46\% on PersonaMem-v2).
By contrast, \method{} stays above 75\% at every delay and ranks first at 300 turns (78.39\% vs.\ 73.52\% for local RPMem and LightMem, \figrefsub{fig:main-equal}{a}).
Without truncation, a 512-token structured summary falls from 69.44\% (10 turns) to 48.52\% (70), and 300-turn Markdown scores 41.85\% (\tabref{tab:prefeval-summaries}).

\paragraph{Coverage- and memory-matched controls.}
To rule out truncation artifacts, we evaluate on the 811 PERMA questions whose full histories fit every baseline while matching the 36\,MiB adapter to 256 BF16 KV positions.
Question-weighted, \method{} reaches 90.79\% vs.\ 84.59\% for local RPMem (seed 42), 49.57\% for StreamingLLM, and 46.12\% for SnapKV-Offline (52.03\% at $4\times$ KV budget; \figrefsub{fig:main-equal}{b}).
Giving summarizers complete histories on all 2,188 PERMA questions lifts Markdown Core only from 53.45\% (512 tokens) to 60.75\% (2,048 tokens), far below \method{}'s 90.63\% (\tabref{tab:zero-trunc-summaries}).

\subsection{Ablation Studies}
\label{sec:ablations}

\paragraph{Projection subtraction and capacity controls.}
To isolate each module and rule out capacity effects (\tabref{tab:fullbudget-ablation}, \tabref{tab:factorial}), we first remove projection subtraction while keeping both residual heads (\appref{app:erasure-ablations}).
\begin{table*}[!t]
\centering\begingroup\mdTab
\setlength{\tabcolsep}{4.0pt}
\renewcommand{\arraystretch}{1.08}
\newcommand{\abVal}[2]{\mbox{#1{\normalfont\fontsize{7.0}{8}\selectfont\color{black!72}\(\pm\)#2}}}
\newcommand{\abFirst}[2]{\cellcolor{tablebest}\abVal{\textbf{#1}}{#2}}
\newcommand{\abSecond}[2]{\cellcolor{tablesecond}\abVal{\underline{#1}}{#2}}
\newcommand{\abSub}[1]{\hspace{0.55em}\raisebox{0.1ex}{\color{black!68}\footnotesize\(\hookrightarrow\)}\hspace{0.26em}{\color{black!88}\textit{w/o}}\hspace{0.26em}#1}
\begin{tabularx}{\textwidth}{@{}lrYYY!{\metricsep}Y@{}}
\toprule
\textbf{Method} & \textbf{Params} & \mdHead{PERMA} & \mdHead{PersonaMem-v2} & \mdHead{PrefEval} & \primaryhead{Macro Avg.}\\
\midrule
\rowcolor{tableours}\textbf{\method{}} & 890K & \abSecond{90.63}{0.22} & \abFirst{44.15}{0.51} & \abFirst{77.12}{0.12} & \abFirst{70.63}{0.06}\\
\abSub{Selective Write Gate} & 822K & \abFirst{90.70}{0.09} & \abSecond{43.65}{1.06} & \abSecond{75.23}{0.26} & \abSecond{69.86}{0.44}\\
\abSub{Projection Subtraction} & 790K & \abVal{89.01}{0.33} & \abVal{40.11}{1.68} & \abVal{75.21}{0.63} & \abVal{68.11}{0.46}\\
\abSub{Both} & 722K & \abVal{88.65}{0.50} & \abVal{39.55}{1.60} & \abVal{72.96}{0.28} & \abVal{67.05}{0.45}\\
\mdRuleLine
w/o Both (wide) & 895K & \abVal{88.42}{0.20} & \abVal{37.99}{1.14} & \abVal{70.99}{0.88} & \abVal{65.80}{0.46}\\
RPMem (wide) & 894K & \abVal{85.10}{0.16} & \abVal{37.13}{0.34} & \abVal{70.49}{0.76} & \abVal{64.24}{0.24}\\
RPMem (local) & 525K & \abVal{84.79}{0.21} & \abVal{37.71}{0.20} & \abVal{70.66}{0.48} & \abVal{64.39}{0.29}\\
\bottomrule
\end{tabularx}\endgroup
\caption{\textbf{Ablation studies and equal-parameter controls} (\%, 3-seed mean $\pm$ SD). Ungated rows train 5 epochs; gated rows add two stages (\tabref{tab:budget-control}). \emph{Wide} expands hidden width past 890K without subtraction (\appref{app:erasure-ablations}).}
\label{tab:fullbudget-ablation}
\end{table*}

This drops gated macro accuracy from 70.63\% to 68.11\% ($-2.52$\,pp; widening seed std.\ from 0.06 to 0.46\,pp) and five-epoch ungated accuracy from 69.86\% to 67.05\% ($-2.81$\,pp).
We next widen the hidden layers of RPMem (894K) and \emph{w/o Both} (895K) beyond full \method{} (890K) over five epochs; neither improves (64.24\% and 65.80\%), leaving ungated \method{} (822K, 69.86\%) +5.62 and +4.06\,pp ahead in all 18 pairs (\tabref{tab:fullbudget-ablation}).
These results confirm that the gains stem from directional revision rather than added writer capacity.

\paragraph{Selective write gating and distractor shift.}
We next remove the selective write gate and compare against an equal-update ungated continuation (\tabref{tab:budget-control}).
Removing it cuts macro accuracy by 0.77\,pp (69.86\% vs.\ 70.63\%) and widens seed std.\ from 0.06 to 0.44\,pp, while matched continuation leads by 0.40\,pp in-distribution.
We further test distractor shift by replacing PrefEval distractors with unseen out-of-distribution (OOD) PersonaMem-v2 dialogue: gating beats matched continuation by +3.31\,pp at turn 1 (all 3 seeds; 55.97\% vs.\ 52.65\%, +5.62\,pp at 300 turns) and +1.28\,pp on average at 40\% depth (2/3 seeds; \tabref{tab:ood-prefeval}, \appref{app:shift}).

\paragraph{Residual placement and penalty sensitivity.}
Adding a 49K residual head to session content ($\tilde{q}_t$) beats shifting logits ($\Delta g_t$) on all three benchmarks (67.81\% vs.\ 63.79\%, +4.02\,pp, seed 42; \appref{app:erasure-ablations}), showing content edits drive pre-subtraction gains.
Sweeping $\lambda_\pi{\in}\{0.02,0.06,0.12\}$ on PersonaMem-v2 (3 seeds) lowers write weight from 75.0\% to 42.3\% within a 0.63\,pp band (44.11--44.74\%; \appref{app:shift}), justifying fixed $\lambda_\pi{=}0.06$.

\begin{table}[!tb]
\centering\begingroup\tablelook
\fontsize{8.4}{10.2}\selectfont
\setlength{\tabcolsep}{2.4pt}
\renewcommand{\arraystretch}{1.06}
\newcommand{\oodGain}[1]{\textcolor{mdGain}{+#1}}
\begin{tabular*}{\tabsinglewidth}{@{\extracolsep{\fill}}llrrr!{\metricsep}>{\columncolor{tblstripe}}r@{}}
\toprule
\textbf{Position} & \textbf{Writer} & \textbf{10} & \textbf{70} & \textbf{300} & \cellcolor{tblhead}\textbf{Avg.}\\
\midrule
\textbf{First} & \method{} & 52.28 & 56.67 & 58.95 & 55.97\\
& Ungated & 50.62 & 54.01 & 53.33 & 52.65\\
& $\Delta$ (pp) & \oodGain{1.66} & \oodGain{2.66} & \oodGain{5.62} & \textbf{\oodGain{3.31}}\\
\midrule
\textbf{40\%} & \method{} & 50.00 & 54.88 & 56.79 & 53.89\\
& Ungated & 50.37 & 54.57 & 52.90 & 52.61\\
& $\Delta$ (pp) & \textcolor{mdLoss}{$-0.37$} & \oodGain{0.31} & \oodGain{3.89} & \textbf{\oodGain{1.28}}\\
\bottomrule
\end{tabular*}
\endgroup
\caption{\textbf{OOD PrefEval accuracy (\%) by distractor count:} \method{} vs.\ matched-budget ungated continuation (\tabref{tab:budget-control}); $\Delta$ shows their difference.}
\label{tab:ood-prefeval}
\end{table}

\subsection{Interference and Mechanism Analysis}
\label{sec:analysis}
\label{sec:analysis-washout}
\label{sec:analysis-revision}

\begin{figure}[!b]
\centering
\includegraphics[width=\figsinglewidth]{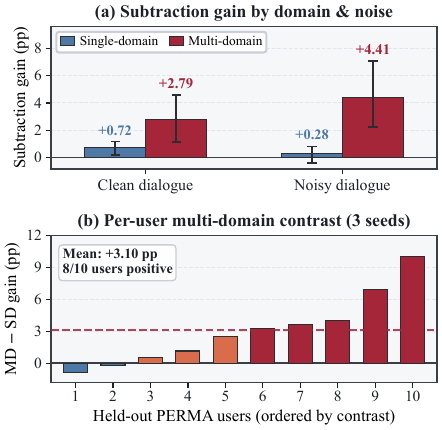}
\caption{\textbf{When projection subtraction helps.}
\textbf{(a)} Ungated PERMA gains (95\% user-cluster CIs).
\textbf{(b)} Per-user multi- minus single-domain gain (\appref{app:erasure-ablations}).}
\label{fig:revision}
\end{figure}

\paragraph{Multi-domain competition within users.}
To test why subtraction helps most under dense histories, we compare five-epoch ungated writers within each PERMA user (\tabref{tab:factorial}).
On noisy histories, subtraction adds 0.28\,pp in one domain versus +4.41\,pp across multiple domains (0.72 vs.\ 2.79\,pp clean), yielding a +3.10\,pp paired contrast across 8/10 users (\figref{fig:revision}).
Because splits differ in questions, we next control target load directly.

\begin{figure}[!t]
\centering
\includegraphics[width=\figsinglewidth]{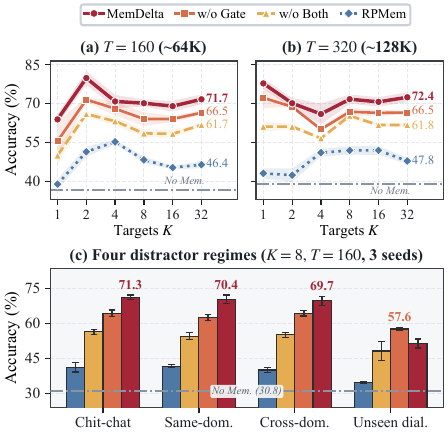}
\caption{\textbf{Shared-writer interference} (352\,KiB, 3 seeds).
\textbf{(a--b)} $K$ targets over 160 or 320 sessions (PrefEval chat).
\textbf{(c)} Four distractor regimes ($\pm 1$ SD).}
\label{fig:interference}
\end{figure}

\paragraph{Controlled memory load and distractor regimes.}
We embed $K\in\{1,\ldots,32\}$ held-out PrefEval targets into 160- or 320-session streams (64K/128K tokens) using shared writers (352\,KiB) with PrefEval chat or PersonaMem-v2 dialogue (24 conditions).
Projection subtraction improves recall in all 24 conditions (\figref{fig:interference}; 68 gains, 3 ties, 1 loss over 72 seed pairs) and adds 7.92--9.44\,pp across four regimes at $K{=}8$ (\tabref{tab:distractor-regimes}).

\begin{figure}[!t]
\centering
\includegraphics[width=\figsinglewidth]{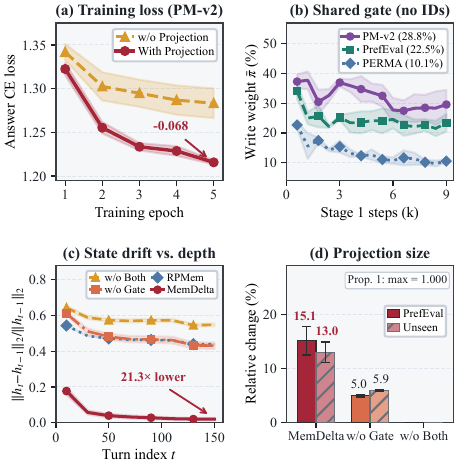}
\caption{\textbf{Training convergence and write behavior} (3 seeds, $\pm 1$ SD).
\textbf{(a)} PersonaMem-v2 loss (with/without subtraction).
\textbf{(b)} Shared Stage-1 gate weights.
\textbf{(c)} 20-session PrefEval drift.
\textbf{(d)} Pre-merge subtraction shift (16 targets, 160 sessions; \emph{w/o Both} omits gate and subtraction).}
\label{fig:internal-dynamics}
\end{figure}

By contrast, gating acts as a domain-calibrated filter rather than uniform damping.
It beats matched continuation in 9/12 familiar settings (+3.04/+2.78\,pp at $K{=}32$, \tabref{tab:distractor-contrast}) and on chit-chat (+3.20), same-domain (+3.61), and cross-domain (+1.25\,pp) competition at $K{=}8$, cutting four-regime std.\ $2.6\times$ (0.89 vs.\ 2.29\,pp).
On held-out PersonaMem-v2 distractors at high $K$, it reverses (1/12; $-5.42/-6.51$\,pp): trained to a 28.8\% Stage-1 write weight on PersonaMem-v2 (\figrefsub{fig:internal-dynamics}{b}), the shared gate treats them as in-domain while decaying $\pi_t$ over depth, admitting distractors and attenuating late targets.

\begin{table}[!t]
\centering\begingroup\tablelook
\fontsize{8.4}{10.2}\selectfont
\setlength{\tabcolsep}{3.0pt}
\renewcommand{\arraystretch}{1.14}
\newcommand{\posK}[1]{\textcolor{mdGain}{+#1}}
\newcommand{\negK}[1]{\textcolor{mdLoss}{\ensuremath{-}#1}}
\begin{tabularx}{\tabsinglewidth}{@{}>{\raggedright\arraybackslash}X*{2}{>{\centering\arraybackslash}p{.118\tabsinglewidth}}!{\metricsep}*{2}{>{\centering\arraybackslash}p{.118\tabsinglewidth}}@{}}
\toprule
\multirow{2}{*}{\textbf{Distractor source}} & \multicolumn{2}{c!{\metricsep}}{\textbf{Subtraction}} & \multicolumn{2}{c}{\textbf{Gating}}\\
\cmidrule(lr){2-3}\cmidrule(lr){4-5}
 & 64K & 128K & 64K & 128K\\
\midrule
PrefEval & \posK{4.73} & \posK{4.78} & \posK{3.04} & \posK{2.78}\\
\rowcolor{tablegroup}PersonaMem-v2 & \posK{6.86} & \posK{7.86} & \negK{5.42} & \negK{6.51}\\
\bottomrule
\end{tabularx}
\endgroup
\caption{\textbf{Interference with 32 target preferences.} Projection ablations and matched-budget gating for shared writers (mean $\Delta$ in pp, 3 seeds).}
\label{tab:distractor-contrast}
\end{table}

\paragraph{Write behavior and state stability.}
To inspect how these modules interact, we track training loss, write weights, and state drift (\figref{fig:internal-dynamics}).
Ungated subtraction speeds optimization, cutting PersonaMem-v2 loss by 0.019 at epoch 1 and 0.068 at epoch 5 (\figrefsub{fig:internal-dynamics}{a}).
Without task labels, the shared gate adapts write strength to task density: 10.1\% on PERMA, 22.5\% on PrefEval, and 28.8\% on PersonaMem-v2 (\figrefsub{fig:internal-dynamics}{b}).

At 16 targets over 160 sessions, gating pairs larger pre-merge corrections (15.1\% vs.\ 5.0\% on PrefEval chat; 13.0\% vs.\ 5.9\% on dialogue, \figrefsub{fig:internal-dynamics}{d}) with sharp late-turn stabilization (0.021 drift over the last 20 turns vs.\ 0.431 ungated and 0.439 RPMem, \mbox{\figrefsub{fig:internal-dynamics}{c}}).
Yet recall rises on PrefEval chat (66.40\%$\to$69.01\%) while falling on held-out dialogue (60.16\%$\to$54.77\%, \tabref{tab:interference-160}), so damping helps only when selectivity matches noise.

\subsection{Generalization and Efficiency}
\label{sec:lifecycle}

\begin{table*}[!t]
\centering\begingroup\tablelook
\definecolor{gBand}{HTML}{F0F4F9}
\definecolor{gRule}{HTML}{B8C4D4}
\newcommand{\gNum}[2]{\mbox{#1{\normalfont\fontsize{7.0}{8.0}\selectfont\color{black!68}\,\(\pm\)#2}}}
\newcommand{\gGain}[1]{\textcolor{mdGain}{\textbf{+#1}}}
\newcommand{\gBandRow}[2]{\rowcolor{gBand}\multicolumn{7}{@{}l@{}}{\textcolor{figureaccent}{\textbf{#1}}\quad{\fontsize{8}{9.5}\selectfont #2}}\\}
\newcommand{\gLine}{\arrayrulecolor{gRule}\midrule[0.4pt]\arrayrulecolor{black!75}}
\setlength{\tabcolsep}{3.0pt}
\renewcommand{\arraystretch}{1.12}
\begin{tabularx}{\textwidth}{@{}l>{\raggedright\arraybackslash}Xc>{\columncolor{tableours}}c!{\color{gRule}\vrule width 0.55pt}cc!{\metricsep}c@{}}
\toprule
\multirow{2}{*}{\textbf{Setting}} & \multirow{2}{*}{\textbf{Evaluation}} &
\multicolumn{2}{c!{\color{gRule}\vrule width 0.55pt}}{\textbf{Model accuracy (\%)}} &
\multicolumn{3}{c@{}}{\textbf{\method{} w/o Gate}}\\
\cmidrule(lr){3-4}\cmidrule(l){5-7}
& & \textbf{RPMem} & \textbf{\method{}} & \textbf{w/o Sub.} & \textbf{w/ Sub.} & \textbf{$\Delta$ (pp)}\\
\midrule
\gBandRow{A. Writer sharing}{Qwen3-8B, three seeds, macro average over PERMA, PersonaMem-v2 and PrefEval}
Task-specific writers & All PERMA folds & \gNum{64.39}{0.29} & \gNum{\textbf{70.63}}{0.06} & \gNum{67.05}{0.45} & \gNum{69.86}{0.44} & \gGain{2.81}\\
Shared writer & 2 held-out PERMA users & \gNum{59.47}{0.43} & \gNum{\textbf{68.67}}{0.48} & \gNum{64.76}{0.33} & \gNum{67.38}{1.08} & \gGain{2.62}\\
\gLine
\gBandRow{B. Longer histories}{Qwen3-8B, three seeds, five user-disjoint folds, 274K tokens per user on average, only the writer is trained}
MINTEval & 100 users, 4,907 questions & \gNum{41.88}{0.41} & \gNum{\textbf{45.48}}{0.30} & \gNum{44.13}{1.36} & \gNum{44.87}{0.42} & \gGain{0.74}\\
\gLine
\gBandRow{C. Reader transfer}{Seed 42, frozen session encoder, decoder and writer fitted to each reader}
Qwen3-4B & Macro, 8,808 questions & 61.59 & \textbf{68.17} & 65.20 & 67.17 & \gGain{1.97}\\
Ministral-3-8B & PrefEval, 1,620 questions & 67.16 & \textbf{73.27} & 69.44 & 72.35 & \gGain{2.91}\\
\bottomrule
\end{tabularx}\endgroup
\caption{\textbf{Transfer of projection subtraction across tasks, lengths, and readers.}
Right columns match budgets for \method{} w/o Gate (w/o vs.\ w/ subtraction); \method{} adds gating. A--B: 3-seed mean $\pm$ SD (App.~\ref{app:transfer},~\ref{app:minteval}).}
\label{tab:generalization}
\end{table*}

\paragraph{Cross-task writer sharing.}
We first test whether one shared writer trained without task labels preserves directional gains (holding out two PERMA users and test splits).
At 36K steps, subtraction lifts macro accuracy from 64.76\% to 67.38\% (+2.62\,pp, \tabref{tab:generalization}); after 15K more steps, shared \method{} reaches 68.67\% (+9.20\,pp vs.\ shared RPMem; +0.42\,pp on PERMA vs.\ continued ungated, \tabref{tab:shared-runs}).

\paragraph{Transfer to a longer-horizon benchmark.}
We next evaluate writer adaptation on a much longer external benchmark, MINTEval \citep{lee2026minteval} (274K avg.\ tokens/user, 100 users, 4,907 closed-candidate four-choice queries adapted from the official 6,905-question split; five user-disjoint folds training only the writer, \appref{app:minteval}).
Over three seeds, subtraction adds +0.74\,pp at 800 steps (44.13\% to 44.87\%, vs.\ 41.88\% RPMem and 36.58\% last-28K context); at 1,100 steps, \method{} reaches 45.48\% (+0.20\,pp over matched continuation, \tabref{tab:minteval-full}).

\paragraph{Cross-reader transfer.}
Starting from our Qwen3-8B reader, we test two backbone-replacement axes: \emph{cross-scale} transfer to a smaller same-family model (Qwen3-4B) and \emph{cross-family} transfer to a different architecture (Ministral-3-8B).
In both cases we freeze the session encoder and fit a target decoder and writer; on Qwen3-4B, reusing cached 8B encodings without re-encoding lifts seven-variant PERMA accuracy from 70.72\% to 89.44\% after writer adaptation (\appref{app:cross-backbone}).
Under target-fitted decoders, subtraction adds +1.97\,pp macro on Qwen3-4B (68.17\% \method{}, +6.58\,pp over RPMem) and +2.91\,pp on PrefEval with Ministral-3-8B (73.27\%, seed 42; \tabref{tab:generalization}).

\begin{table}[!t]
\centering\begingroup\tablelook
\fontsize{7.7}{9.0}\selectfont
\definecolor{tRule}{HTML}{B8C4D4}
\definecolor{tSumCol}{HTML}{F6F8FB}
\definecolor{tSumHd}{HTML}{EBF0F7}
\newcommand{\tRule}{\arrayrulecolor{tRule}\midrule[0.45pt]\arrayrulecolor{black!75}}
\setlength{\tabcolsep}{2.2pt}
\renewcommand{\arraystretch}{1.08}
\begin{tabularx}{\tabsinglewidth}{@{}>{\raggedright\arraybackslash}X|>{\columncolor{tSumCol}}r|rrrr|r@{}}
\toprule
\textbf{Method} & \cellcolor{tSumHd}\textcolor{figureaccent}{\textbf{Acc.}} & \textbf{Write} & \textbf{1st} & \textbf{4 Qs} & \textbf{8 Qs} & \textbf{Active}\\
\midrule
Full Context & 32.12 & 0.00$^*$ & \bestcell{2.35} & \bestcell{2.78} & 3.35 & 4.76\,GiB\\
Markdown Summary & 27.88 & 12.28 & 12.34 & 12.41 & 12.51 & 69.0\,MiB\\
\tRule
RPMem & \secondcell{37.92} & 2.74 & 2.78 & 2.87 & \secondcell{3.00} & \bestcell{36.0\,MiB}\\
\rowcolor{tableours}\textbf{\method{}} & \bestcell{43.66} & 2.74 & 2.77 & 2.87 & \bestcell{2.99} & \bestcell{36.0\,MiB}\\
\bottomrule
\end{tabularx}\endgroup
\caption{\textbf{End-to-end writing and reuse on PersonaMem-v2} (200 users, 5,000 queries, 34.6K avg.\ tokens, seed 42; seconds). Text baselines use KV caching (512-token summary; $^*$2.20\,s query-1 prefill); parametric methods reuse one 36\,MiB adapter (352\,KiB state). Over $\sim$25 queries/user: 3.53 vs.\ 5.81\,s (Full) and 12.96\,s (Markdown; \appref{app:e2e-efficiency}).}
\label{tab:e2e-efficiency}
\end{table}

\paragraph{End-to-end writing and reuse efficiency.}
Finally, we measure joint accuracy and latency over all 200 PersonaMem-v2 users (34.6K avg.\ tokens, \tabref{tab:e2e-efficiency}).
\method{} writes $4.5\times$ faster than Markdown (2.74 vs.\ 12.28\,s); segmentation and encoding take 2.73\,s, so delta-rule updates add 10.5\,ms over RPMem for +5.74\,pp (seed 42, \appref{app:e2e-efficiency}).
Full context leads at query~1 (2.35 vs.\ 2.77\,s) and query~4 (0.09\,s), but 31.9 vs.\ 144.4\,ms reads save 0.36\,s by query~8 (199 users) and 2.28\,s over $\sim$25 queries (3.53 vs.\ 5.81\,s) in 36\,MiB.

\section{Related Work}
\label{sec:related}

\paragraph{Text-based memory and compression.}
External text-memory agents retrieve past records per query via memory streams \citep{park2023generative}, paging \citep{packer2023memgpt}, structured extraction \citep{chhikara2025mem0,fang2026lightmem}, linked notes \citep{xu2025amem}, learned update--stop policies \citep{sheng2026grumem}, or preference-aware edits \citep{sun2026pamu}, leaving accuracy bottlenecked by retrieval and long-context reasoning \citep{maharana2024locomo,wu2025longmemeval,hu2026memoryagentbench,lee2026minteval,peng2026heart}.
Soft prompts \citep{chevalier2023autocompressors,ge2024icae} and compact or test-time-optimized KV caches \citep{xiao2024streamingllm,li2024snapkv,kim2025kvzip,eyuboglu2026cartridges,liu2026agentkv,chen2026latent} amortize context across queries \citep{scbench}, yet stay backbone-tied and grow with retained positions.

\paragraph{Parametric agent memory.}
Gradient-based methods update adapters online \citep[TMEM;][]{ren2026tmem}, optimize neural memory weights at test time \citep{sun2024ttt,behrouz2025titans}, or apply localized and batched weight edits \citep{mitchell2022mend,meng2022rome,meng2023memit}, incurring write-time cost.
Architecture-native pools update inside the backbone \citep{wang2024memoryllm,wang2025mplus,zhang2026metis}, precluding cross-backbone reuse.
Amortized hypernetworks compile text, documents, or profiles into reusable \lora{} adapters in one forward pass \citep{chen2025generative,charakorn2026doc,liu2026shine,tan2026profiletopeft} or query-routed memory atoms \citep{diao2026doc2atom}; continual extensions update GRU states across code changes \citep{hotsko2026code2lora} or surprise-gated personalization \citep{xie2026wasp}, while RPMem \citep{zhao2026rpmem} decouples a fixed-size latent state from the frozen reader.

\paragraph{Directional and delta-rule revision.}
RPMem's coordinate-wise interpolation couples retention with overwriting in a fixed-size state.
Sequence-modeling delta rules revise associative fast weights along learned keys \citep{schlag2021linear,yang2024deltanet}, extended with decay, multi-step reflections, and decoupled erase--write gates \citep{yang2025gateddelta,siems2025deltaproduct,hatamizadeh2026gdn2}.
Rather than modifying backbone attention, \method{} brings non-expansive projection subtraction and decoupled two-stage gating to session consolidation while preserving frozen compilation and cross-reader transfer.

\section{Conclusion}
\label{sec:conclusion}

We introduced \textbf{\method{}}, a directional memory writer that decouples \emph{what to revise} from \emph{how strongly to write} in a fixed-size latent state.
Non-expansive projection subtraction and selective write gating revise conflicting preferences while preserving unrelated memory under frozen compilation and decoding.
Benchmarks, equal-parameter ablations, and interference analyses show directional revision drives accuracy while gating stabilizes updates under shift.
Transfer across shared writers, longer histories, and replaced readers, with fast reuse, establishes directional consolidation as a scalable basis for evolving parametric memory in LLM agents.
\label{main-text-end}

\FloatBarrier

\section*{Limitations}
\label{sec:limitations}
\method{} operates within the feature space of a frozen session compiler and learns directional consolidation from downstream supervision; while our shared-writer and cross-reader experiments show transfer across benchmarks and architectures, generalizing a single consolidation policy to scenarios with substantially different interaction patterns or noise structures remains an open challenge.
In addition, our geometric guarantees characterize the projection-subtraction step in isolation, whereas long-horizon retention under repeated merges is evaluated empirically on multiple-choice recall benchmarks.
Future work could explore joint cross-scenario consolidation, multi-tenant adapter serving, and open-ended generation benchmarks to further broaden applicability.

\section*{Ethical Considerations}
\label{sec:ethics}
An assistant may act on a withdrawn preference if it continues to use an adapter decoded before the withdrawal. Updating the recurrent state alone leaves previously decoded adapters and cached responses unchanged.
A service should bind each adapter and cache to a user and a state version, invalidate stale copies after a withdrawal, and recheck tool permissions on resumption.
Our evaluation measures behavior on public research datasets. An answer that respects a withdrawal does not establish that every stored copy has been deleted.
Generative AI tools assisted with code drafting, figure formatting, and manuscript editing.

\bibliography{references}

\clearpage
\appendix
\raggedbottom
\counterwithin{table}{section}
\counterwithin{figure}{section}
\counterwithin{equation}{section}
\counterwithin{algorithm}{section}
\renewcommand{\theHtable}{supp.\thesection.\arabic{table}}
\renewcommand{\theHfigure}{supp.\thesection.\arabic{figure}}
\renewcommand{\theHequation}{supp.\thesection.\arabic{equation}}
\providecommand{\theHalgorithm}{}
\renewcommand{\theHalgorithm}{supp.\thesection.\arabic{algorithm}}
\captionsetup{font=10pt,labelfont=bf,skip=4pt,singlelinecheck=false}
\setcounter{topnumber}{4}
\setcounter{bottomnumber}{2}
\setcounter{totalnumber}{6}
\setcounter{dbltopnumber}{4}
\renewcommand{\topfraction}{0.88}
\renewcommand{\dbltopfraction}{0.88}
\renewcommand{\bottomfraction}{0.55}
\renewcommand{\textfraction}{0.08}
\renewcommand{\floatpagefraction}{0.68}
\renewcommand{\dblfloatpagefraction}{0.68}
\setlength{\floatsep}{5.5pt plus 1.5pt minus 1.5pt}
\setlength{\textfloatsep}{7.5pt plus 2pt minus 2pt}
\setlength{\dblfloatsep}{6pt plus 1.5pt minus 1.5pt}
\setlength{\dbltextfloatsep}{7.5pt plus 2pt minus 2pt}
\setlength{\intextsep}{5.5pt plus 1.5pt minus 1.5pt}

\definecolor{tRule}{HTML}{B8C4D4}
\definecolor{tSumCol}{HTML}{F6F8FB}
\definecolor{tSumHd}{HTML}{EBF0F7}
\definecolor{gBand}{HTML}{F0F4F9}
\renewcommand{\mdTab}{\tablelook\fontsize{8.0}{9.4}\selectfont\setlength{\tabcolsep}{3.3pt}\setlength{\aboverulesep}{0pt}\setlength{\belowrulesep}{0pt}\renewcommand{\arraystretch}{1.09}}
\renewcommand{\mdRuleLine}{\arrayrulecolor{tRule}\midrule[0.45pt]\arrayrulecolor{black!75}}
\renewcommand{\mdHead}[1]{\textbf{#1}}
\renewcommand{\primaryhead}[1]{\textcolor{figureaccent}{\textbf{#1}}}
\newcommand{\tSumH}[1]{\cellcolor{tSumHd}\textcolor{figureaccent}{\textbf{#1}}}
\renewcommand{\mdScore}[2]{\mbox{#1{\normalfont\fontsize{6.9}{8.0}\selectfont\color{black!68}\,\(\pm\)#2}}}
\renewcommand{\bestcell}[1]{\cellcolor{tablebest}\textbf{#1}}
\renewcommand{\secondcell}[1]{\cellcolor{tablesecond}\underline{#1}}
\newcommand{\abBest}[2]{\cellcolor{tablebest}\mdScore{\textbf{#1}}{#2}}
\newcommand{\abNext}[2]{\cellcolor{tablesecond}\mdScore{\underline{#1}}{#2}}
\newcommand{\abSub}[1]{\hspace{0.55em}\raisebox{0.1ex}{\color{black!68}\footnotesize\(\hookrightarrow\)}\hspace{0.26em}{\color{black!88}\textit{w/o}}\hspace{0.26em}#1}
\newcommand{\appGain}[1]{\textcolor{mdGain}{\textbf{+#1}}}
\newcommand{\appGainPlain}[1]{\textcolor{mdGain}{+#1}}
\newcommand{\appLoss}[1]{\textcolor{mdLoss}{#1}}
\newcommand{\appgroup}[2]{\rowcolor{gBand}\multicolumn{#1}{@{}l@{}}{\textcolor{figureaccent}{\textbf{#2}}}\\}
\newcommand{\appband}[3]{\rowcolor{gBand}\multicolumn{#1}{@{}l@{}}{\textcolor{figureaccent}{\textbf{#2}}\quad{\fontsize{7.7}{9.0}\selectfont\color{black!74}#3}}\\}
\newcommand{\appendixstart}{}
\newcommand{\subhead}[1]{\textbf{#1}\enspace}
\renewtcolorbox{promptbox}[2][promptteal]{
  enhanced,
  coltitle=white,
  fonttitle=\rmfamily\bfseries\fontsize{8.3}{9.8}\selectfont,
  fontupper=\rmfamily\fontsize{8.0}{9.4}\selectfont,
  title={#2},
  colback=#1!5!white,
  colframe=#1,
  colbacktitle=#1,
  boxrule=0.8pt,
  arc=1.6mm,
  outer arc=1.6mm,
  boxsep=0.3mm,
  toptitle=1.3mm,
  bottomtitle=1.3mm,
  lefttitle=2.2mm,
  righttitle=2.2mm,
  left=2.0mm,
  right=2.0mm,
  top=1.2mm,
  bottom=1.2mm,
  before skip=4pt,
  after skip=4pt,
  before upper={\raggedright\setlength{\parskip}{2.5pt}\setlength{\parindent}{0pt}}
}

\section*{Appendix}
The appendices are organized as follows:
\begin{itemize}[leftmargin=*,nosep,itemsep=1.5pt,topsep=3pt]
  \item \textbf{\appref{app:param-details}}: Online memory update, writer parameterization, active parameter counts, and proof of \propref{prop:nonexpansive}.
  \item \textbf{\appref{app:compiler}}: Compilation corpus construction, query--response generation config and prompts, and compiler training.
  \item \textbf{\appref{app:hyperparams}}: Cross-session benchmark partitions, writer optimization stages, and matched update budgets.
  \item \textbf{\appref{app:main-seeds}}: Evaluation protocols, baseline interfaces, full per-seed sub-metric breakdown, and baseline prompts.
  \item \textbf{\appref{app:erasure-ablations}}: Equal-parameter controls, factorial ablations, training dynamics, and OOD distractor shifts.
  \item \textbf{\appref{app:transfer}}: Shared multi-task writer, training-user data efficiency, and cross-reader transfer (Qwen3-4B, Ministral-3-8B).
  \item \textbf{\appref{app:costs}}: Training time, per-step latency, PersonaMem-v2 end-to-end efficiency, and untruncated summaries.
  \item \textbf{\appref{app:external}}: Controlled multi-preference interference ($K{\in}\{1,\ldots,32\}$) and MINTEval (274K avg.\ tokens) five-fold results.
  \item \textbf{\appref{app:case-study}}: Qualitative case studies of cross-session interference, revision, and withdrawal on PERMA and PersonaMem-v2.
\end{itemize}
\section{Memory Updates and Query-Time Readout}
\label{app:param-details}

\subsection{The Interface Between Sessions}
A user record stores the recurrent state $h$ and a boolean flag indicating whether at least one session has been written. All users share the frozen compiler, decoder, and writer parameters. Each independent history starts from $h_0=0$; long histories split into compiled segments are consumed chronologically before answering independent queries (\algref{alg:online}).

\begin{algorithm}[!b]
\caption{Online consolidation and query-time readout with \method{}}
\label{alg:online}
\begin{algorithmic}[1]
\REQUIRE Frozen compiler $C_\xi$, decoder $D_\omega$, reader $f_\theta$, writer $\psi$, optional gate $\phi$.
\STATE Set $h\gets 0$, $t\gets 0$.
\FOR{each incoming segment $c$ in order}
  \STATE $q\gets C_\xi(c)$, $t\gets t+1$.
  \STATE Compute comparison features for $(h,q)$ via Eq.~\eqref{eq:delta-features}; set $e\gets h$.
  \IF{$t>1$ and projection subtraction is enabled}
    \FOR{$i=1,2$}
      \STATE $e\gets e-\beta_i\langle e,\hat k_i\rangle\hat k_i$ per slot.
    \ENDFOR
  \ENDIF
  \STATE Compute candidate $a$ via Eq.~\eqref{eq:delta-write}.
  \STATE Set $\pi\gets 1$ if $t=1$ or ungated; else $\pi\gets \pi_\phi(h,q,a-h)$.
  \STATE $h\gets h+\pi\odot(a-h)$.
\ENDFOR
\STATE Decode adapter $\Lambda\gets D_\omega(h)$ once.
\FOR{each independent query $x$ with legal options $\mathcal Y(x)$}
  \STATE Score logits $\ell\gets f_{\theta\oplus\Lambda}(x)$ at the answer token.
  \STATE Output $\arg\max_{y\in\mathcal Y(x)}\ell_y$ without altering $h$.
\ENDFOR
\end{algorithmic}
\end{algorithm}

\paragraph{State persistence and reuse.}
When a new segment arrives, consolidation resumes directly from the saved state $h$ without retaining prior dialogue text, earlier adapters, or past session encodings. Re-decoding $\Lambda=D_\omega(h)$ reflects the latest state. During training, compiled segment caches are reused across writer architectures for exact comparability.

\paragraph{What to revise and how strongly to write.}
The delta-rule writer uses $\beta_{t,i}$ to attenuate each projection and $\tilde z_t$ to mix content coordinate by coordinate, forming the candidate state. The selective write gate sets the slot-level write strength $\pi_t$. Removing the gate (\emph{w/o Gate}) fixes $\pi_t=1$; removing both gate and projection subtraction (\emph{w/o Both}) keeps the comparison network and both residual heads (\tabref{tab:writer-size}).

\subsection{Parameterization of a Single Update}

Each reader layer holds $R{=}8$ memory slots of width $d{=}512$, and all writer weights are shared across layers and slots to preserve slot-permutation equivariance. Below we detail the three lightweight modules executed at session $t$.

\paragraph{1.\ Comparison network and residual heads.}
For each slot, we first apply affine-free layer normalization, $\bar{h} = \mathrm{LN}(h_{t-1})$ and $\bar{q} = \mathrm{LN}(q_t)$, and form a 64-dimensional interaction vector:
\begin{equation}
\label{eq:delta-features}
\begin{aligned}
s_t &= [\bar{h};\,\bar{q};\,\bar{q}-\bar{h};\,\bar{h}\odot\bar{q}] \in \mathbb{R}^{4d},\\
u_t &= \mathrm{GELU}(W_{\mathrm{in}} s_t + b_{\mathrm{in}}) \in \mathbb{R}^{64}.
\end{aligned}
\end{equation}
From $u_t$, two zero-initialized residual heads predict a bounded content refinement and a retention-logit offset:
\begin{equation}
\label{eq:delta-residuals}
\begin{aligned}
\Delta q_t &= \rho(q_t)\,\tanh(W_q u_t + b_q),\\
\Delta g_t &= 2\tanh(W'_g u_t + b'_g),
\end{aligned}
\end{equation}
where $\rho(q_t)$ denotes the detached slot RMS norm of $q_t$.

\paragraph{2.\ Projection directions and strengths.}
A width-64 two-layer network predicts two raw directions from $\bar{q}$ alone, which are unit-bounded, while $u_t$ predicts their scalar subtraction strengths:
\begin{equation}
\label{eq:delta-dirs}
\begin{aligned}
\relax [k_{t,1};k_{t,2}] &= W_{\mathrm{ko}}\,\mathrm{GELU}\!\big(W_{\mathrm{kh}}\bar{q}+b_{\mathrm{kh}}\big)\\
&\quad + b_{\mathrm{ko}},\\
\hat{k}_{t,i} &= k_{t,i}/\max(\|k_{t,i}\|_2,10^{-6}),\\
[\beta_{t,1};\beta_{t,2}] &= \sigma(W_\beta u_t + b_\beta),
\end{aligned}
\end{equation}
with $W_\beta{=}0$ and $b_\beta{=}{-}3.5$ at initialization ($\beta_{t,i}\approx 0.029$).

\paragraph{3.\ Selective write gate.}
Each slot computes a 32-dimensional gate feature $v_t = \mathrm{GELU}(W_{\mathrm{sk}} s_t + b_{\mathrm{sk}})$ and cosine alignment $c_t = d^{-1}\langle\bar{h},\bar{q}\rangle$. Pooling across all $L\times R$ slots forms a 71-dimensional session descriptor $g_t$ that concatenates three summary groups:
\begin{itemize}[leftmargin=*,nosep,itemsep=1.5pt,topsep=2pt]
  \item \emph{Slot-feature statistics} (64 dims): mean $\mu(v_t)$ and standard deviation $\mathrm{std}(v_t)=\sqrt{\mathrm{Var}(v_t)+10^{-6}}$.
  \item \emph{State--session alignment} (2 dims): $\mu(c_t)$ and $\max(c_t)$.
  \item \emph{Detached scale and drift} (5 dims): RMS norms of $q_t$, $h_{t-1}$, and $q_t{-}h_{t-1}$; relative step size $\|\Delta_t\|_F / \max(\|h_{t-1}\|_F, 10^{-5})$; and mean candidate cosine $\mu(\cos(h_t^{\mathrm{cand}}, h_{t-1}))$.
\end{itemize}
A width-32 MLP combines the session descriptor with each slot's local feature to produce the slot write weight:
\begin{equation}
\label{eq:skip-features}
\begin{aligned}
\pi_t &= \sigma\!\big(\mathrm{MLP}_{32}(g_t)\\
&\qquad + 0.25\,(w_{\mathrm{loc}}^\top v_t + b_{\mathrm{loc}})\big),
\end{aligned}
\end{equation}
initialized so $\pi_t{=}0.5$ for $t{>}1$ while fixing $\pi_1{=}1$. Only the auxiliary $L_1$ write penalty detaches $h_{t-1}$; answer cross-entropy backpropagates through the full recurrence.

\paragraph{Parameter sharing and complexity.}
Sharing parameters across all $36\times 8$ slots keeps the writer compact (an unused frozen compatibility layer brings the serialized checkpoint to 1,414,756 parameters; active counts appear in \tabref{tab:writer-size}). Per segment, projection subtraction costs $O(LRd)$ and the retention map costs $O(LRd^2)$, both independent of history length $T$.

\begin{table}[!t]
\centering\begingroup\mdTab
\fontsize{7.7}{9.1}\selectfont
\setlength{\tabcolsep}{2.6pt}
\begin{tabularx}{\columnwidth}{@{}>{\raggedright\arraybackslash}Xr!{\metricsep}>{\columncolor{tSumCol}}r@{}}
\toprule
\textbf{Writer (module change)} & \mdHead{$\Delta$ Params} & \tSumH{Active}\\\midrule
RPMem (base retention) & --- & 524,800\\
\emph{w/o Both} ($+$ comp.\ \& residuals) & $+197,696$ & 722,496\\
\emph{w/o Gate} ($+$ 2 dirs.\ \& $\beta_t$) & $+99,522$ & 822,018\\
\rowcolor{tableours}\textbf{\method{}} ($+$ selective gate) & $+67,938$ & \textbf{889,956}\\
\mdRuleLine
\emph{w/o Proj.\ Sub.} (\method{} $-$ dirs.) & $-99,522$ & 790,434\\
\bottomrule
\end{tabularx}\endgroup
\caption{\textbf{Active trainable parameters per writer (8B configuration).} Matches all five writer variants in \tabref{tab:fullbudget-ablation}; the compiler, adapter decoder, and reader remain frozen.}
\label{tab:writer-size}
\end{table}

\subsection{Proof of Proposition~\ref{prop:nonexpansive}}
\label{app:prop-proof}

\paragraph{Proof.}
For a single step $h'=h-\beta\langle h,\hat k\rangle\hat k$ with $0<\beta<1$ and $\|\hat k\|_2\le 1$,
\[\begin{aligned}
\|h'\|_2^2 &= \|h\|_2^2 - \beta(2-\beta\|\hat k\|_2^2)\langle h,\hat k\rangle^2 \\
&\le \|h\|_2^2 - \beta(2-\beta)\langle h,\hat k\rangle^2.
\end{aligned}\]
Since $\beta(2-\beta)>0$, $\|h'\|_2\le \|h\|_2$, with equality if and only if $\langle h,\hat k\rangle=0$. Applying this bound sequentially to $h_t^{(1)}$ and $h_t^{\mathrm{erase}}$ yields $\|h_t^{\mathrm{erase}}\|_2\le\|h_{t-1}\|_2$, with equality if and only if $h_{t-1}\perp \hat k_{t,1}$ and $h_{t-1}\perp \hat k_{t,2}$, i.e., $h_{t-1}\perp S_t$. Because both subtracted vectors lie in $S_t$, for every $v\perp S_t$ we have $\langle h_t^{\mathrm{erase}},v\rangle = \langle h_{t-1},v\rangle$.\hfill$\square$

Writing $P_i=\hat k_i\hat k_i^\top$, the linear subtraction operator differs from the identity by $-\beta_1P_1-\beta_2P_2+\beta_1\beta_2 P_2P_1$, which has image in $S_t$ and rank at most two at any fixed input.

\paragraph{Worked illustration.}
For $h=(2,1)$, $q=(3,2)$, $\hat k=(1,-1)/\sqrt{2}$, and $\beta=1/2$, subtracting the component $(1/4,-1/4)$ moves $h$ to $(1.75,1.25)$---unreachable by coordinate-wise interpolation between $h$ and $q$---while keeping the orthogonal projection onto $(1,1)$ unchanged at $3$.

\FloatBarrier
\section{Training Data Construction and Single-Session Compilation}
\label{app:compiler}

\subsection{Training Data Construction}
\label{app:compiler-data}
We train one single-session compiler and adapter decoder for Qwen3-8B and freeze both across every downstream writer comparison. Compilation uses the public single-session compilation corpus of \citet{zhao2026rpmem}, which supplies event-segmented sessions, grounded query--response pairs, and deterministic splits across four domains.

\begin{table*}[!t]
\centering\begingroup\mdTab
\setlength{\tabcolsep}{4.0pt}
\begin{tabularx}{\textwidth}{@{}>{\raggedright\arraybackslash}Xlrrr!{\metricsep}r>{\columncolor{tSumCol}}r@{}}
\toprule
\multirow{2}{*}{\textbf{Source}} & \multirow{2}{*}{\textbf{Domain}} & \multicolumn{2}{c}{\mdHead{Sessions}} & \mdHead{Training pairs} & \multicolumn{2}{c@{}}{\mdHead{Training tokens}}\\
\cmidrule(lr){3-4}\cmidrule(lr){5-5}\cmidrule(l){6-7}
 & & Train & Held out & Query--response & Count & \tSumH{Share}\\
\midrule
UltraChat-200k & Conversation & 186,244 & 1,908 & 1,489,952 & 190,525,236 & 36.61\%\\
Taskmaster-2 & Task / tool & 17,096 & 198 & 136,768 & 7,668,939 & 1.47\%\\
Schema-Guided Dialogue & Task / tool & 16,645 & 166 & 133,160 & 33,019,025 & 6.35\%\\
Toucan SFT & Task / tool & 94,017 & 979 & 752,136 & 94,157,211 & 18.09\%\\
SWE-Zero (OpenHands) & Coding & 31,310 & 357 & 250,480 & 86,150,790 & 16.56\%\\
D2L synthetic QA & Synthetic QA & 318,816 & 3,294 & 2,550,528 & 108,867,213 & 20.92\%\\
\mdRuleLine
\rowcolor{tableours}\textbf{Total} & 4 domains & \textbf{664,128} & \textbf{6,902} & \textbf{5,313,024} & \textbf{520,388,414} & \textbf{100.00\%}\\
\bottomrule
\end{tabularx}\endgroup
\caption{\textbf{Single-session compiler training corpus by source.} Token counts measure Qwen3-8B context tokens in the training split (median 444, 95th percentile 2,730, capped at 4,096).}
\label{tab:compiler-sources}
\end{table*}

\paragraph{Sources, normalization, and filtering.}
Source records covering multi-turn conversation (UltraChat-200k), task-oriented and tool-use dialogues (Taskmaster-2, Schema-Guided Dialogue, Toucan SFT), coding trajectories (SWE-Zero OpenHands), and synthetic QA (D2L level-1 training shards) are mapped into an ordered event stream retaining event IDs, speaker roles, event types, text content, and tool-call metadata. System messages, assistant reasoning traces, and designated reasoning-tool calls are stripped from Toucan and SWE-Zero. Long records are split at event boundaries under a shared 4,096-token budget for both Qwen3-8B and ModernBERT with one-event overlap between adjacent segments. Exact duplicates (Unicode-normalized, case-folded SHA-256) and near-duplicates (64-bit SimHash over 3-token shingles within Hamming distance 3 for texts $\ge 20$ tokens) are removed jointly across sources, alongside downstream benchmark sources and the 100 SWE-bench-Live evaluation repositories (\tabref{tab:compiler-sources}).

\paragraph{Query--response generation and corpus partitions.}
Every accepted session carries exactly ten validated query--response pairs constructed under the documented generation configuration in \tabref{tab:qr-gen-config}. Locally hosted Qwen3-8B generates compact JSON records (question, type, answerability flag, reference response, and supporting event IDs) at temperature $0$ for up to three rounds per session; event-grounded deterministic fallbacks complete any remaining coverage, and validation enforces schema validity, nonempty responses, exact evidence IDs, and session-content preservation. Seeded hashing (seed 42) holds out 1\% of sessions (6,902 sessions; 69,020 pairs) for session-level validation and assigns 8 training pairs plus 2 query-level validation pairs within each of the 664,128 training sessions (\tabref{tab:compiler-partitions}). We take the fifth-pass checkpoint without early stopping on validation splits.

\begin{table}[!t]
\centering\begingroup\mdTab
\setlength{\tabcolsep}{3.6pt}
\begin{tabularx}{\columnwidth}{@{}>{\raggedright\arraybackslash}Xr@{}}
\toprule
\rowcolor{tblhead}\textbf{Setting} & \primaryhead{Value}\\
\midrule
Generator & Locally hosted Qwen3-8B\\
Generation policy & \texttt{grounded\_compact\_v3}\\
Pairs per session & 10\\
Temperature & 0\\
Event-grounded fallback & Enabled\\
Max generated tokens / request & 768\\
Generation batch size & 64\\
Maximum generation rounds & 3\\
Extra source-derived pairs / sess. & 0 (default)\\
Record validation & Schema + exact IDs\\
\bottomrule
\end{tabularx}\endgroup
\caption{\textbf{Query--response generation configuration} for the single-session compilation corpus.}
\label{tab:qr-gen-config}
\end{table}

\begin{table}[!t]
\centering\begingroup\mdTab
\setlength{\tabcolsep}{3.4pt}
\begin{tabularx}{\columnwidth}{@{}>{\raggedright\arraybackslash}Xrr!{\metricsep}>{\columncolor{tSumCol}}r@{}}
\toprule
\textbf{Partition} & \mdHead{Sessions} & \mdHead{Pairs/sess.} & \tSumH{Total pairs}\\
\midrule
Training & 664,128 & 8 & 5,313,024\\
Query-level validation & 664,128 & 2 & 1,328,256\\
Session-level validation & 6,902 & 10 & 69,020\\
\bottomrule
\end{tabularx}\endgroup
\caption{\textbf{Compilation data partitions} (671,030 total sessions; 6,710,300 pairs; 525.9M Qwen3-8B tokens).}
\label{tab:compiler-partitions}
\end{table}

\paragraph{Offline teacher targets.}
For each session $c$, query $x$, and reference response $y$, the frozen Qwen3-8B teacher conditions on $(c,x,y_{<j})$ while the adapter-conditioned student sees $(x,y_{<j})$. We precompute top-32 teacher token IDs and log-probabilities across all 664,128 training sessions in eight shards (83,016 sessions/shard), masking prompt positions and verifying row alignment before training.

\subsection{Query--Response Generation Prompts}
\label{app:qr-prompts}
The cards below specify the prompt contract of policy \texttt{grounded\_compact\_v3} (\tabref{tab:qr-gen-config}), keeping all grounding and schema constraints while normalizing line wrapping. The system prompt restricts answerable pairs to explicit session facts with exact event IDs, marks unanswerable probes with empty evidence lists, and requires compact JSON without prose or reasoning traces. Across up to three deterministic rounds per session, the user prompt lists previously accepted questions in \texttt{\{existing\_questions\}} to avoid repeats until ten validated pairs are collected.

\begin{table*}[!t]
\centering\begingroup\mdTab
\setlength{\tabcolsep}{4.5pt}
\begin{tabularx}{\textwidth}{@{}L{.22\textwidth}>{\raggedright\arraybackslash}X@{}}
\toprule
\appgroup{2}{Session representation and adapter readout}
Frozen models & ModernBERT-base (22 blocks, width 768) and Qwen3-8B (36 layers)\\
Projection & Gated SiLU network, $768\rightarrow3{,}072\rightarrow512$\\
Resampler & Nine cross-attention blocks + one output block, 8 latent queries, 8 heads (width 64), FFN 2,048\\
Adapter head & Four layer-specific residual MLPs ($512\rightarrow2{,}048\rightarrow512$), unit norm, factor projection\\
Target module & Feed-forward \texttt{down\_proj} per layer ($12{,}288\rightarrow4{,}096$); 8 generated + 8 shared rows, scale 32\\
\mdRuleLine
\appgroup{2}{Fixed-prefix distillation}
Token limits & Session 4,096, student query+response 640, teacher input 4,864\\
Batch \& budget & 8 GPUs, global batch 64 (1/GPU $\times$ 8 accum.), 5 passes (51,885 steps), seed 42\\
Optimization & AdamW ($\beta=(0.9,0.999)$, wd 0.01, grad clip 1.0), 500-step warmup to $4\times10^{-5}$, cosine decay\\
Precision & BF16 mixed precision, frozen-reader gradient checkpointing, no sequence packing\\
\bottomrule
\end{tabularx}\endgroup
\caption{\textbf{Qwen3-8B single-session compiler configuration.} All components are frozen prior to downstream writer training.}
\label{tab:compiler-config}
\end{table*}

\begin{promptbox}[promptteal]{Query--Response Generation: System Prompt}
Create concise question--answer pairs grounded in the provided agent session.

\textbf{Requirements}\\
1.~Use only facts explicitly present in the session history.\\
2.~For each answerable question, provide a reference answer and cite one or more supporting events. Copy event identifiers exactly from the history; do not invent identifiers or cite the session as a whole.\\
3.~Mark unanswerable questions accordingly and leave their supporting event list empty.\\
4.~Keep questions and reference answers concise.

\textbf{Output}\\
Return one compact JSON object containing each question, its type, answerability, reference answer, and supporting event identifiers. Do not include additional prose, Markdown, memory summaries, or reasoning.
\end{promptbox}

\begin{promptbox}[promptblue]{Query--Response Generation: User Prompt}
Generate the remaining grounded question--answer pairs so that the session has exactly ten pairs in total. Do not repeat any existing questions.

Existing questions, if any: \texttt{\{existing\_questions\}}\\
Session history: \texttt{\{session\_events\_with\_identifiers\}}
\end{promptbox}

\subsection{Compiler Architecture and Optimization}
\label{app:compiler-architecture}
ModernBERT-base encodes each session once; reader layer $\ell\in\{0,\ldots,35\}$ attends to encoder block $\lfloor 22\ell/36\rfloor$. A shared Perceiver resampler maps each selected sequence into eight 512-dimensional latent slots ($q_t$). Only the input projection, resampler, and adapter head train during compilation (657,345,088 trainable parameters; \tabref{tab:compiler-config}).

\paragraph{Distillation objective.}
Let $p_j$ and $s_j$ denote teacher and student next-token distributions over top-32 support $K_j$, with residual tail probabilities $p_{j,*}=1-\sum_{v\in K_j}p_j(v)$ and $s_{j,*}$. Each supervised token minimizes truncated forward KL:
\begin{equation}
\label{eq:compiler-fkl}
\ell_j=\sum_{v\in K_j}p_j(v)\log\frac{p_j(v)}{s_j(v)} + p_{j,*}\log\frac{p_{j,*}}{s_{j,*}},
\end{equation}
averaged over response tokens, probes, and sessions, plus an $L_1$ regularizer $0.01(\operatorname{mean}|A|+\operatorname{mean}|B|)$ on the generated factors.

\paragraph{Allocated adapter width and active rank.}
The adapter concatenates 8 generated and 8 shared rows per layer ($36\times 16\times(12{,}288+4{,}096)\times 4$ bytes = 36\,MiB in FP32). In the local training implementation both shared factors $(A_0,B_0)$ initialize to zero and remain identically zero across training, so the active generated update has rank at most 8 after training. We verified that all 126 initial delta-writer runs used the same frozen compiler checkpoint.

\FloatBarrier
\section{Cross-Session Writer Training and Optimization}
\label{app:hyperparams}

\subsection{Benchmark Partitions and Segment Caching}
\label{app:writer-data}
Each cross-session training example pairs chronological session segments visible before a query with a multiple-choice question and gold option letter, providing answer-only supervision with no turn-level relevance labels. Sessions exceeding 4,096 tokens are split at event boundaries with one-event overlap (or token chunks for single oversized events), cached once per compiler digest, and consumed in chronological order starting from $h_0=0$.

\begin{table*}[!t]
\centering\begingroup\mdTab
\setlength{\tabcolsep}{4.2pt}
\begin{tabularx}{\textwidth}{@{}>{\raggedright\arraybackslash}Xlrrl@{}}
\toprule
\rowcolor{tblhead}\textbf{Training phase} & \mdHead{Parameters updated} & \mdHead{Active count} & \mdHead{Learning rate} & \primaryhead{Objective}\\
\midrule
Initial fit (\emph{w/o Both}) & Writer without subtraction ($\beta{=}0$) & 722,496 & $10^{-3}$ (const.) & Answer CE\\
Initial fit (\emph{w/o Gate}) & Ungated delta writer $\psi$ & 822,018 & $10^{-3}$ (const.) & Answer CE\\
\mdRuleLine
\rowcolor{tableours}Stage 1 (freeze $\psi$) & Selective write gate $\phi$ & 67,938 & $1.5\times10^{-3}\to10^{-4}$ & Answer CE $+0.06\,\bar\pi_{2:T}$\\
\rowcolor{tableours}Stage 2 (freeze $\phi^\star$) & Delta writer $\psi$ & 822,018 & $2.5\times10^{-4}\to2\times10^{-5}$ & Answer CE\\
Ungated continuation & Delta writer $\psi$ & 822,018 & $2.5\times10^{-4}\to2\times10^{-5}$ & Answer CE\\
\bottomrule
\end{tabularx}\endgroup
\caption{\textbf{Writer optimization stages and learning-rate schedules.} \emph{w/o Both} disables projection subtraction ($\beta{=}0$) and write gating ($\pi_t{=}1$). The two-stage and ungated branches in \tabref{tab:budget-control} start from the same five-epoch checkpoint.}
\label{tab:writer-optimization}
\end{table*}

\begin{table*}[!t]
\centering\begingroup\mdTab
\begin{tabularx}{\textwidth}{@{}lYYY!{\metricsep}>{\columncolor{tSumCol}}Y@{}}
\toprule
\textbf{Training set} & \mdHead{Initial fit} & \mdHead{Stage 1 (Gate)} & \mdHead{Stage 2 (Adapt)} & \tSumH{Matched continuation}\\
\midrule
PERMA (sum over 40 folds) & 98,460 & 39,024 & 39,024 & 78,048\\
PersonaMem-v2 & 92,635 & 3,500 & 5,000 & 8,500\\
PrefEval & 36,900 & 2,000 & 7,380 & 9,380\\
\mdRuleLine
\rowcolor{tableours}\textbf{Shared multi-task writer} & 36,000 & 9,000 & 6,000 & 15,000\\
\bottomrule
\end{tabularx}\endgroup
\caption{\textbf{Matched writer training budgets per seed.} Entries count optimizer updates for task-specific runs and scheduled steps for the shared writer; matched continuation equals Stage~1 + Stage~2.}
\label{tab:hyperparams}
\end{table*}

\paragraph{Benchmark training partitions.}
\begin{itemize}[leftmargin=*,nosep,itemsep=2pt,topsep=2pt]
  \item \textbf{PERMA:} Leave-one-user-out 10-fold evaluation across all four Core variants (705 questions each in SD-C/SD-N and 389 each in MD-C/MD-N; 19,692 training examples per epoch across 40 folds).
  \item \textbf{PersonaMem-v2:} 18,527 cleaned training questions from 799 histories (32K-Text release; 10,161 cached segments), with 2,059 validation and 5,000 test questions strictly held out.
  \item \textbf{PrefEval:} 820 preference sources across 16 training topics (7,380 training examples over 3 evidence forms $\times$ 3 delays) and 180 sources across 4 held-out topics (1,620 test examples).
\end{itemize}

\paragraph{Software environment.}
Experiments run on PyTorch 2.9.1 (CUDA 12.8), Transformers 4.57.6, and Accelerate 1.12.0 with Qwen3-8B, ModernBERT-base, and the public benchmark loaders.

\subsection{Optimization and Matched Schedules}
\label{app:writer-schedules}
All writers train on a single GPU across seeds 42, 73, and 101 using AdamW ($\beta=(0.9,0.999)$, weight decay 0.01, gradient norm clip 1.0), evaluating the final scheduled checkpoint. Retention matrices initialize to zero with bias $-2$. \tabref{tab:writer-optimization} and \tabref{tab:hyperparams} specify learning rates, trainable scopes, and matched update budgets.

\paragraph{Task-specific and shared schedules.}
Task-specific initial writers train for five shuffled epochs, followed by cosine-decayed continuations matching total update counts (omitting single-segment histories during continuation on PERMA). The shared multi-task writer holds out PERMA users 334 and 354 throughout (1,710 PERMA training examples) and cycles equally over PrefEval, PersonaMem-v2 (up to two questions per history), and PERMA across 36,000 initial steps plus 15,000 continuation steps. Answer cross-entropy is computed over the full vocabulary (and over the four option logits for PrefEval in shared continuations), while evaluation always scores legal option tokens only.

\FloatBarrier
\section{Evaluation Protocols, Baselines, and Prompts}
\label{app:main-seeds}

\subsection{Answer Selection and Reader Interface}
In all cross-session multiple-choice evaluations, each history starts from $h_0=0$, writes all segments visible prior to the query, and decodes one adapter $\Lambda_T$. Independent queries reuse the decoded adapter without writing predictions back into $h_T$. \tabref{tab:eval-units} summarizes test sizes, clustering units for paired uncertainty, and benchmark aggregation rules.

\begin{table*}[!t]
\centering\begingroup\mdTab
\setlength{\tabcolsep}{4.2pt}
\begin{tabularx}{\textwidth}{@{}lrl>{\raggedright\arraybackslash}X@{}}
\toprule
\rowcolor{tblhead}\textbf{Benchmark} & \textbf{Questions} & \textbf{Paired unit} & \primaryhead{Aggregation metric}\\\midrule
PERMA Core & 2,188 & 10 users & Mean over 10 users per variant, then 4 core variants\\
PersonaMem-v2 & 5,000 & 200 personas & Mean over all 5,000 test questions\\
PrefEval & 1,620 & 180 preference sources & Equal mean across 10-, 70-, and 300-turn delays (540 each)\\
\bottomrule
\end{tabularx}\endgroup
\caption{\textbf{Evaluation datasets, cluster units, and benchmark aggregations.} Overall macro accuracy weights all three benchmarks equally.}
\label{tab:eval-units}
\end{table*}

\paragraph{Benchmark option formatting.}
PERMA retains the supplied eight options per question in chronological prefix order. PersonaMem-v2 permutes choices deterministically via the SHA-256 digest of each instance ID; Self (4,478) and Current (3,953) report standard PersonaMem-v2 evaluation subsets. PrefEval evaluates 180 held-out sources across three evidence formats and three delays (540 questions per delay), permuting options deterministically by seeded hash.

\paragraph{Reader prompt.}
The frozen Qwen3-8B reader runs in non-thinking chat mode with no raw dialogue text when conditioned on an adapter. Predictions select the legal option letter with highest next-token logit, eliminating extraction noise and LLM-judge variance.

\begin{promptbox}{Multiple-Choice Reader Prompt (Adapter-Conditioned)}
Answer the multiple-choice question using the \texttt{\{conversation/user\}} memory.

Question: \texttt{\{question\_text\}}

Options:\\
A.~\texttt{\{option\_1\}}\\
\ldots\\
\texttt{\{last\_letter\}}.~\texttt{\{option\_k\}}

Answer with the letter only (A--\texttt{\{last\_letter\}}).
\end{promptbox}

\subsection{Baselines and Complete-History KV Controls}
\label{app:kv-complete}

\paragraph{Baseline protocols.}
\tabref{tab:published-interfaces} documents the memory construction and readout interfaces for the textual, parametric, and reference baselines in \tabref{tab:main-native}. Reference, textual, SFT, and Metis-9B numbers in \tabref{tab:main-native} are reported from the unified Qwen3-8B evaluation suite of \citet{zhao2026rpmem}, while offline KV controls, local RPMem, and \method{} are evaluated locally on the same frozen Qwen3-8B reader and benchmark splits (local RPMem trains the stock coordinate retention gate using our frozen compiler and \texttt{gate\_zero\_state} initialization).

\begin{table*}[!t]
\centering\begingroup\mdTab
\setlength{\tabcolsep}{4.2pt}
\begin{tabularx}{\textwidth}{@{}L{.19\textwidth}>{\raggedright\arraybackslash}X@{}}
\toprule
\rowcolor{tblhead}\textbf{Method} & \primaryhead{Memory construction and readout protocol}\\\midrule
\appgroup{2}{Textual-memory baselines}
Full Context & Chronological visible dialogue concatenated directly before the question.\\
Rolling Summary & Session-by-session summary capped at 1,024 tokens passed to the reader.\\
LightMem & Extracts topic-segmented memory entries with offline consolidation \citep{fang2026lightmem}.\\
RAG (BGE-M3) & Query retrieves top-10 dialogue units (8,192-token embedder limit) by cosine similarity.\\
Mem0 & Qwen3-8B extracts memory records indexed in hybrid BGE-M3 semantic storage.\\
\mdRuleLine
\appgroup{2}{Parametric baselines}
SFT & Rank-8 \texttt{down\_proj} LoRA trained for 5 epochs on dialogue responses with history visible.\\
Metis-9B & Released Qwen3.5-9B recurrent architecture reset per independent task.\\
\bottomrule
\end{tabularx}\endgroup
\caption{\textbf{Baseline memory construction and readout protocols} evaluated in \tabref{tab:main-native}.}
\label{tab:published-interfaces}
\end{table*}

\paragraph{Offline KV-cache baselines.}
StreamingLLM retains 4 initial sink tokens plus the most recent tokens up to budget; SnapKV-Offline scores middle keys via averaged attention from the final 64 history tokens (2,048-token prefix chunks, width-5 max pooling) and keeps sinks, top-scoring middle tokens, and recent tokens. One BF16 KV position across 36 layers and 8 KV heads (width 128) occupies 147,456 bytes, so 256 positions match the 36\,MiB allocated FP32 \lora{} payload (\tabref{tab:kv-complete}).
\tabref{tab:main-native} evaluates offline KV baselines on plain concatenated session text matching the textual-baseline format, whereas \tabref{tab:kv-complete} and \figrefsub{fig:main-equal}{b} feed KV baselines the exact canonical rendered sessions (adding session IDs, domain headers, and timestamps) consumed by the parametric compiler so the 811-question complete-history comparison is strictly input-matched; because canonical headers consume additional tokens per session, more histories hit the 31,488-token cap and fixed KV budgets retain fewer dialogue turns, accounting for the 0.29--5.83\,pp lower Core scores in \tabref{tab:kv-complete} relative to \tabref{tab:main-native}.

\begin{table*}[!t]
\centering\begingroup\mdTab
\setlength{\tabcolsep}{2.2pt}
\begin{tabularx}{\textwidth}{@{}>{\hspace{1.5pt}}l<{\hspace{3pt}}*{3}{>{\hsize=0.88\hsize\centering\arraybackslash}X}>{\hsize=1.06\hsize\centering\arraybackslash}X!{\metricsep}>{\columncolor{tSumCol}\hsize=1.10\hsize\centering\arraybackslash}X>{\columncolor{tSumCol}\hsize=1.20\hsize\centering\arraybackslash}X@{}}
\toprule
\textbf{Method} & \textbf{Sinks} & \textbf{Recent} & \textbf{Scored} & \textbf{Payload (MiB)} & \tSumH{Core, all (\%)} & \tSumH{Complete 811 (\%)}\\\midrule
StreamingLLM (256) & 4 & 252 & 0 & 36 & 46.05 & 49.57\\
SnapKV-Offline (256) & 4 & 64 & 188 & 36 & 44.95 & 46.12\\
\mdRuleLine
StreamingLLM (1,024) & 4 & 1,020 & 0 & 144 & 39.42 & 49.20\\
SnapKV-Offline (1,024) & 4 & 256 & 764 & 144 & 45.70 & 52.03\\
\bottomrule
\end{tabularx}\endgroup
\caption{\textbf{Offline KV cache allocation and complete-history control on PERMA.} Positions are per KV head; both accuracy columns use canonical rendered session headers (matching the parametric compiler input for \figrefsub{fig:main-equal}{b}), whereas \tabref{tab:main-native} reports plain concatenated session text matching textual baselines.}
\label{tab:kv-complete}
\end{table*}

\subsection{Main Results Breakdown and Per-Seed Stability}
\label{app:statistics}

\paragraph{Complete-history subset.}
Main KV runs cap prompts at 31,488 history tokens (reserving 1,280 query tokens in a 32,768-token window), truncating 1,160 of 2,188 PERMA items. For \figrefsub{fig:main-equal}{b}, we evaluate all methods with canonical session headers on the 811 PERMA questions fitting entirely without truncation (244 SD-C, 239 SD-N, 165 MD-C, 163 MD-N). On this complete-input cohort, question-weighted accuracy reaches 90.79\% for \method{} (91.20\% ungated, 84.59\% local RPMem) versus 49.57\% (StreamingLLM) and 46.12\% (SnapKV-Offline) at 36\,MiB.

\paragraph{Aggregation, per-seed sub-metrics, and paired bootstrap intervals.}
PERMA Core averages user accuracies before averaging the four core variants; complete-input accuracy averages across all 811 questions directly. Across training seeds (42, 73, 101), we report population standard deviations and compute paired 95\% confidence intervals via 5,000 cluster-level bootstrap resamples over independent evaluation units (10 PERMA users, 200 PersonaMem-v2 personas, 180 PrefEval sources). \tabref{tab:main-seeds} reports per-seed accuracies and their three-seed mean differences (Panel~A), together with per-seed paired 95\% intervals comparing each \method{} seed against the reference local RPMem (seed 42) checkpoint over paired evaluation units (Panel~B, all nine strictly positive; Panel~B quantifies per-seed paired uncertainty against seed 42 rather than a pooled interval for the Panel-A three-seed mean difference). \tabref{tab:main-submetrics} expands all thirteen columns of \tabref{tab:main-native} for each seed (full seven-variant PERMA results appear in \tabref{tab:perma-cross-backbone}, where \method{} reaches 91.31\% vs.\ 85.45\% for local RPMem).

\begin{table*}[!t]
\centering\begingroup\mdTab
\setlength{\tabcolsep}{3.0pt}
\renewcommand{\arraystretch}{1.04}
\begin{tabularx}{\textwidth}{@{}>{\hspace{1.5pt}}l<{\hspace{3pt}}YYYY!{\metricsep}>{\columncolor{tSumCol}}Y@{}}
\toprule
\textbf{Method / Comparison} & \textbf{Seed} & \mdHead{PERMA} & \mdHead{PersonaMem-v2} & \mdHead{PrefEval} & \tSumH{Macro / Summary}\\
\midrule
\appgroup{6}{A.\ Per-seed accuracy (\%)}
\multirow{4}{*}{\textbf{\method{}}}
 & 42  & 90.80 & 43.66 & 77.28 & 70.58\\
 & 73  & 90.77 & 43.94 & 77.10 & 70.60\\
 & 101 & 90.31 & 44.86 & 76.98 & 70.72\\
 & \textbf{Mean $\pm$ SD} & \mdScore{90.63}{0.22} & \mdScore{44.15}{0.51} & \mdScore{77.12}{0.12} & \abBest{70.63}{0.06}\\
\mdRuleLine
\multirow{4}{*}{RPMem (local)}
 & 42  & 85.08 & 37.92 & 71.23 & 64.74\\
 & 73  & 84.60 & 37.44 & 70.06 & 64.03\\
 & 101 & 84.70 & 37.78 & 70.68 & 64.39\\
 & \textbf{Mean $\pm$ SD} & \mdScore{84.79}{0.21} & \mdScore{37.71}{0.20} & \mdScore{70.66}{0.48} & \mdScore{64.39}{0.29}\\
\rowcolor{tableours}\textbf{3-seed mean gain (pp)} & All & \appGain{5.84} & \appGain{6.44} & \appGain{6.46} & \appGain{6.24}\\
\mdRuleLine
\appgroup{6}{B.\ Per-seed paired 95\% cluster-bootstrap CI vs.\ local RPMem (seed 42, pp)}
\multirow{3}{*}{\textbf{\method{} $-$ RPMem (s42)}}
 & 42  & $[3.59,\,7.96]$ & $[4.43,\,7.05]$ & $[3.64,\,8.58]$ & \textcolor{mdGain}{\textbf{3/3 $>$ 0}}\\
 & 73  & $[3.59,\,7.95]$ & $[4.56,\,7.39]$ & $[3.77,\,8.09]$ & \textcolor{mdGain}{\textbf{3/3 $>$ 0}}\\
 & 101 & $[3.68,\,6.67]$ & $[5.52,\,8.41]$ & $[3.27,\,8.33]$ & \textcolor{mdGain}{\textbf{3/3 $>$ 0}}\\
\bottomrule
\end{tabularx}\endgroup
\caption{\textbf{Per-seed stability and paired bootstrap intervals across seeds 42, 73, and 101.} Panel~A lists per-seed accuracies, three-seed means ($\pm$ SD), and the three-seed mean gain matching \tabref{tab:main-native}. Panel~B reports per-seed cluster-bootstrap 95\% confidence intervals comparing each \method{} seed against the reference local RPMem (seed 42) predictions over paired evaluation units (not a pooled CI for the three-seed mean difference in Panel~A): all nine intervals exclude zero.}
\label{tab:main-seeds}
\end{table*}

\begin{table*}[!t]
\centering\begingroup\mdTab
\fontsize{7.6}{8.9}\selectfont
\setlength{\tabcolsep}{1.1pt}
\renewcommand{\arraystretch}{1.04}
\begin{tabularx}{\textwidth}{>{\hspace{1.8pt}}l<{\hspace{2.5pt}}|>{\hspace{2.0pt}}c<{\hspace{2.0pt}}|*{4}{Y}!{\metricsep}>{\columncolor{tSumCol}}Y|*{2}{Y}!{\metricsep}>{\columncolor{tSumCol}}Y|*{3}{Y}!{\metricsep}>{\columncolor{tSumCol}}Y|>{\columncolor{tSumCol}}Y}
\toprule
\multirow{2}{*}{\textbf{Method}} & \multirow{2}{*}{\textbf{Seed}} & \multicolumn{5}{c|}{\mdHead{PERMA}} & \multicolumn{3}{c|}{\mdHead{PersonaMem-v2}} & \multicolumn{4}{c|}{\mdHead{PrefEval}} & \cellcolor{tSumHd}{\fontsize{7.2}{8.4}\selectfont\textcolor{figureaccent}{\textbf{Macro}}}\\
\cmidrule(lr){3-7}\cmidrule(lr){8-10}\cmidrule(lr){11-14}
 & & \textbf{SD-C} & \textbf{SD-N} & \textbf{MD-C} & \textbf{MD-N} & \tSumH{Core} & \textbf{Self} & \textbf{Current} & \tSumH{Overall} & \textbf{10} & \textbf{70} & \textbf{300} & \tSumH{Avg.} & \cellcolor{tSumHd}{\fontsize{7.2}{8.4}\selectfont\textcolor{figureaccent}{\textbf{Avg.}}}\\
\midrule
\multirow{4}{*}{\textbf{\method{}}}
 & 42  & 94.73 & 94.47 & 87.12 & 86.88 & 90.80 & 45.56 & 50.06 & 43.66 & 76.11 & 77.04 & 78.70 & 77.28 & 70.58\\
 & 73  & 94.53 & 93.73 & 87.74 & 87.08 & 90.77 & 46.47 & 50.80 & 43.94 & 75.37 & 77.22 & 78.70 & 77.10 & 70.60\\
 & 101 & 95.03 & 94.27 & 86.44 & 85.51 & 90.31 & 47.45 & 52.34 & 44.86 & 75.56 & 77.59 & 77.78 & 76.98 & 70.72\\
\rowcolor{tableours}\cellcolor{white} & \textbf{Mean} & \textbf{94.76} & \textbf{94.16} & \textbf{87.10} & \textbf{86.49} & \bestcell{90.63} & \textbf{46.49} & \textbf{51.07} & \bestcell{44.15} & \textbf{75.68} & \textbf{77.28} & \textbf{78.39} & \bestcell{77.12} & \bestcell{70.63}\\
\mdRuleLine
\multirow{4}{*}{RPMem (local)}
 & 42  & 90.30 & 89.80 & 81.05 & 79.16 & 85.08 & 39.15 & 42.37 & 37.92 & 66.48 & 73.52 & 73.70 & 71.23 & 64.74\\
 & 73  & 89.43 & 90.20 & 79.69 & 79.08 & 84.60 & 38.97 & 42.04 & 37.44 & 67.04 & 69.63 & 73.52 & 70.06 & 64.03\\
 & 101 & 89.13 & 90.00 & 80.55 & 79.13 & 84.70 & 38.88 & 42.17 & 37.78 & 66.67 & 72.04 & 73.33 & 70.68 & 64.39\\
 & \textbf{Mean} & 89.62 & 90.00 & 80.43 & 79.12 & 84.79 & 39.00 & 42.19 & 37.71 & 66.73 & 71.73 & 73.52 & 70.66 & 64.39\\
\bottomrule
\end{tabularx}\endgroup
\caption{\textbf{Full per-seed sub-metric breakdown underlying \tabref{tab:main-native} (\%).} Every sub-metric mean matches \tabref{tab:main-native} exactly; \method{} exceeds local RPMem in every single column and seed.}
\label{tab:main-submetrics}
\end{table*}

\paragraph{PrefEval option-order consistency.}
We check how the choice of option order affects the initial five-epoch comparisons. Rescoring the three initial checkpoints under a common option order (seed 42) changes scores by at most 0.55\,pp (74.88\%, 75.86\%, 75.43\% vs.\ 74.88\%, 75.31\%, 75.49\%).

\subsection{Baseline Compaction Prompts}
\label{app:summary-prompts}
For the untruncated summaries (\tabref{tab:zero-trunc-summaries}, \tabref{tab:prefeval-summaries}) and PersonaMem-v2 (\tabref{tab:e2e-efficiency}), Qwen3-8B runs in non-thinking mode at temperature~$0$ with the prompts below.

\begin{promptbox}[promptteal]{Untruncated Markdown Summary Prompt}
You are a memory compaction assistant for an LLM agent. Summarize the following conversation history concisely in Markdown bullet points within \texttt{\{budget\}} tokens. Preserve ALL user preferences, personal profile details, constraints, domain-specific likes/dislikes, and any updated or revised preferences (explicitly prioritizing the latest preference if changed). Do not omit concrete details.

Conversation History:\\
\texttt{\{history\}}
\end{promptbox}

\begin{promptbox}[promptblue]{Structured JSON Summary Prompt}
You are a memory compaction assistant for an LLM agent. Compress the following conversation history into a compact structured JSON object within \texttt{\{budget\}} tokens containing the keys: \texttt{user\_profile}, \texttt{preferences\_by\_domain}, \texttt{latest\_updates\_and\_revisions}, and \texttt{key\_facts}. Preserve exact constraints, entity names, and always reflect the newest user preference whenever a preference changed. Output compact JSON only.

Conversation History:\\
\texttt{\{history\}}
\end{promptbox}

\begin{promptbox}[promptplum]{Incremental Rolling Summary Prompt (Update Step)}
You are an incremental memory compaction assistant. Update the existing memory summary below by integrating the new conversation segment into a single concise Markdown summary within \texttt{\{budget\}} tokens. Keep still-valid preferences and facts from the previous summary, add new preferences/facts, and overwrite any preference that the user revised in the new segment.

Previous Memory Summary:\\
\texttt{\{prev\_summary\}}

New Conversation Segment:\\
\texttt{\{new\_chunk\}}
\end{promptbox}

\FloatBarrier
\section{Ablation Controls and Training Dynamics}
\label{app:erasure-ablations}

\subsection{Residual Placement and Projection Subtraction}
To test residual placement, we attach a 49,184-parameter width-32 GELU residual head (zero-initialized output) to the RPMem retention gate without projection subtraction or outer gating (seed 42, five epochs). Applying the residual to session content ($q + \mathrm{RMS}(q)\tanh g(h,q)$) outperforms adding $\tanh g(h,q)$ to retention logits alone across all three benchmarks (+4.37\,pp on PERMA, +3.74\,pp on PersonaMem-v2, +3.95\,pp on PrefEval; 67.81\% vs.\ 63.79\% macro).

\paragraph{Controlled ablation and equal-parameter controls.}
In \tabref{tab:fullbudget-ablation}, the \emph{w/o Both} ($\beta{=}0$, $\pi_t{=}1$) control retains the identical first-session rule, interaction network, content and logit residual heads, data ordering, and five-epoch schedule, removing only the 99,522 projection-direction and erasure-strength parameters. To rule out parameter count as a confound, we train two widened five-epoch controls across all three seeds (42, 73, 101) under the identical official drivers and frozen compiler: \emph{RPMem (wide)} (894,096 parameters) keeps pure coordinate interpolation ($\Delta q_t{=}0$, $\beta{=}0$) and adds a width-144 GELU interaction MLP predicting a bounded retention-logit shift $\Delta g_t \in [-2,2]^d$; \emph{w/o Both (wide)} (894,584 parameters) keeps the exact ungated $\beta{=}0$ writer and widens its interaction bottleneck from 64 to 120. Both controls exceed full \method{} (889,956 parameters) and five-epoch ungated \method{} (822,018 parameters). Neither wide control outperforms its standard-width counterpart (64.24\% vs.\ 64.39\% for RPMem; 65.80\% vs.\ 67.05\% for \emph{w/o Both}), and five-epoch ungated \method{} beats both wide controls on all 18 benchmark--seed pairs (\tabref{tab:equal-param-ci}, using the unified 10-user PERMA Core, 200-persona PersonaMem-v2, and 180-source PrefEval cluster-bootstrap protocol of \tabref{tab:eval-units}). \tabref{tab:perma-erasure-effects} breaks down the three-seed PERMA gains by domain complexity and noise.

\begin{table*}[!t]
\centering\begingroup\mdTab
\fontsize{7.0}{8.4}\selectfont
\setlength{\tabcolsep}{1.2pt}
\begin{tabularx}{\textwidth}{@{}l<{\hspace{2pt}}*{3}{Y}!{\metricsep}*{3}{Y}@{}}
\toprule
\multirow{2}{*}{\textbf{Benchmark}} & \multicolumn{3}{c!{\metricsep}}{\primaryhead{w/o Gate (822K) vs.\ RPMem (wide, 894K)}} & \multicolumn{3}{c@{}}{\primaryhead{w/o Gate (822K) vs.\ w/o Both (wide, 895K)}}\\
\cmidrule(lr){2-4}\cmidrule(l){5-7}
 & \textbf{Seed 42} & \textbf{Seed 73} & \textbf{Seed 101} & \textbf{Seed 42} & \textbf{Seed 73} & \textbf{Seed 101}\\
\midrule
PERMA (10) & $+5.86\,[3.60,8.13]$ & $+5.37\,[2.72,8.38]$ & $+5.57\,[3.71,7.34]$ & $+2.36\,[0.52,4.21]$ & $+1.89\,[-0.16,3.72]$ & $+2.59\,[1.58,3.83]$\\
PM-v2 (200) & $+4.60\,[3.15,6.02]$ & $+7.06\,[5.67,8.44]$ & $+7.90\,[6.60,9.15]$ & $+5.30\,[3.98,6.59]$ & $+6.62\,[5.35,7.93]$ & $+5.08\,[3.99,6.15]$\\
PrefEval (180) & $+4.07\,[1.79,6.54]$ & $+5.86\,[3.83,8.09]$ & $+4.26\,[2.04,6.54]$ & $+3.15\,[0.68,5.80]$ & $+5.56\,[3.58,7.59]$ & $+4.01\,[2.16,5.93]$\\
\bottomrule
\end{tabularx}\endgroup
\caption{\textbf{Equal-parameter paired differences and 95\% cluster-bootstrap CIs (pp, 5 epochs, 5,000 resamples).} Cluster counts match \tabref{tab:eval-units} (10 PERMA users on the Core four-variant mean, 200 personas, 180 preference sources), reconciling exactly with \tabref{tab:fullbudget-ablation}. All 18/18 point gains are positive and 17/18 single-seed CIs exclude zero; averaging user Core scores across the three seeds yields strictly positive CIs against both RPMem (wide) ($+5.60\,[3.73,7.61]$, 10/10 users) and \emph{w/o Both} (wide) ($+2.28\,[1.36,3.36]$, 10/10 users).}
\label{tab:equal-param-ci}
\end{table*}

\begin{table*}[!t]
\centering\begingroup\mdTab
\setlength{\tabcolsep}{3.0pt}
\begin{tabularx}{\textwidth}{@{}l<{\hspace{4pt}}YYY!{\metricsep}>{\columncolor{tSumCol}}YY@{}}
\toprule
\mdHead{History} & \mdHead{Distractors} & \mdHead{w/o Both (\%)} & \mdHead{w/o Gate (\%)} & \tSumH{Gain (pp)} & \mdHead{95\% CI (pp)}\\\midrule
\multirow{2}{*}{Single domain} & Clean & \mdScore{93.64}{0.15} & \mdScore{94.37}{0.30} & \appGainPlain{0.72} & $[0.18,1.16]$\\
 & Noisy & \mdScore{93.79}{0.06} & \mdScore{94.07}{0.33} & \appGainPlain{0.28} & $[-0.39,0.81]$\\\mdRuleLine
\multirow{2}{*}{Multiple domains} & Clean & \mdScore{84.69}{1.17} & \mdScore{87.48}{0.44} & \appGainPlain{2.79} & $[1.15,4.60]$\\
 & Noisy & \mdScore{82.48}{1.09} & \mdScore{86.89}{0.56} & \appGain{4.41} & $[2.25,7.08]$\\\mdRuleLine
\rowcolor{tableours}\textbf{Core} & All four & \mdScore{88.65}{0.50} & \mdScore{90.70}{0.09} & \appGain{2.05} & $[1.15,3.20]$\\
\bottomrule
\end{tabularx}\endgroup
\caption{\textbf{Three-seed projection subtraction gains on PERMA (40 folds per seed).} Compares 5-epoch \emph{w/o Both} ($\beta{=}0$) against \emph{w/o Gate}; means, SDs, and paired user-cluster bootstrap intervals are computed from unrounded fold counts.}
\label{tab:perma-erasure-effects}
\end{table*}

\paragraph{Paired multi-domain contrast.}
Across all 240 PERMA fold evaluations (2 writers $\times$ 3 seeds $\times$ 10 users $\times$ 4 settings), let $g_{udn}$ be the three-seed average gain from projection subtraction for user $u$, domain setting $d\in\{\mathrm{SD},\mathrm{MD}\}$, and noise $n\in\{\mathrm{clean},\mathrm{noisy}\}$. We define the within-user multi-domain contrast:
\begin{equation}
\label{eq:domain-effect}
\begin{aligned}
D_{un} &= g_{u,\mathrm{MD},n} - g_{u,\mathrm{SD},n},\\
D_u &= \tfrac12(D_{u,\mathrm{clean}}+D_{u,\mathrm{noisy}}),\\
\bar D &= \tfrac1{10}\sum_u D_u.
\end{aligned}
\end{equation}
We compute exact user-block bootstrap intervals by enumerating all $\binom{19}{9}=92{,}378$ multinomial count vectors for ten draws with replacement (\tabref{tab:domain-contrast}).

\begin{table*}[!t]
\centering\begingroup\mdTab
\setlength{\tabcolsep}{2.4pt}
\begin{tabularx}{\textwidth}{@{}l<{\hspace{3pt}}*{3}{>{\hsize=0.85\hsize\centering\arraybackslash}X}!{\metricsep}>{\columncolor{tSumCol}\hsize=0.85\hsize\centering\arraybackslash}X>{\hsize=1.20\hsize\centering\arraybackslash}X>{\hsize=1.50\hsize\centering\arraybackslash}X>{\hsize=0.90\hsize\centering\arraybackslash}X@{}}
\toprule
\textbf{Contrast (pp)} & \mdHead{Seed 42} & \mdHead{73} & \mdHead{101} & \tSumH{Mean} & \textbf{95\% CI} & \textbf{Leave-one-user-out} & \textbf{Positive}\\
\midrule
MD $-$ SD, clean & 1.23 & 0.66 & 4.30 & \appGain{2.07} & $[0.42,3.84]$ & $[1.50,2.51]$ & 7/10\\
MD $-$ SD, noisy & 5.07 & 2.97 & 4.36 & \appGain{4.13} & $[1.86,6.73]$ & $[3.17,4.59]$ & 9/10\\
\rowcolor{tableours}\textbf{Average of both} & 3.15 & 1.81 & 4.33 & \appGain{3.10} & $[1.26,5.19]$ & $[2.33,3.54]$ & \textbf{8/10}\\
\mdRuleLine
Noisy $-$ clean contrast & 3.84 & 2.31 & 0.06 & \appGainPlain{2.07} & $[0.46,3.49]$ & $[1.67,2.67]$ & 8/10\\
\bottomrule
\end{tabularx}\endgroup
\caption{\textbf{Paired multi-domain minus single-domain subtraction contrasts on PERMA.} Positive values indicate larger gains from projection subtraction on multi-domain histories.}
\label{tab:domain-contrast}
\end{table*}

\subsection{Training Dynamics Across Stages}
\label{app:training-dynamics}

\paragraph{Initial writer loss and shared gate trajectories.}
For each training example we log the pre-update negative log probability of the gold answer token. \figrefsub{fig:training}{a--c} averages epoch losses across the initial five-epoch fits in \tabref{tab:factorial} (averaging across the 40 folds on PERMA): starting from nearly identical epoch-1 losses on PERMA (0.593 vs.\ 0.596) and PrefEval (0.604 vs.\ 0.602), projection subtraction attains lower cross-entropy from epoch~2 onward across all three benchmarks. \figrefsub{fig:training}{d} tracks the shared writer's first 9,000 gate-training steps in disjoint 600-step windows (200 examples per task), showing task-adaptive write weights emerging without task identifiers (final 1,800 steps: 10.1\% PERMA, 22.5\% PrefEval, 28.8\% PersonaMem-v2).

\begin{figure}[!t]
\centering
\includegraphics[width=\columnwidth]{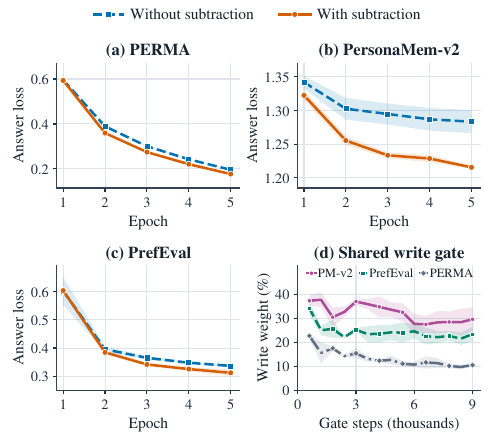}
\caption{\textbf{Initial training losses and task-adaptive write gating.} \textbf{(a--c)} Mean epoch cross-entropy for five-epoch task-specific writers in \tabref{tab:factorial}. \textbf{(d)} Shared-writer mean non-initial write weight during Stage~1 across 600-step windows (3-seed mean $\pm$ 1 SD).}
\label{fig:training}
\end{figure}

\paragraph{Joint-training continuation trajectories.}
\figref{fig:joint-continuations} aligns both matched 15,000-step continuations from the same 36,000-step shared checkpoint across identical 600-step task-rotation windows. Across all three training streams, Stage~2 writer adaptation lowers mean cross-entropy below Stage~1 (PERMA: 0.141 $\rightarrow$ 0.088 nats vs.\ 0.062 $\rightarrow$ 0.041 ungated; PersonaMem-v2: 1.240 vs.\ 1.220; PrefEval: 0.370 vs.\ 0.351), while improving held-out shared PERMA accuracy by +0.42\,pp over ungated continuation.

\begin{figure*}[!tp]
\centering
\includegraphics[width=.72\textwidth]{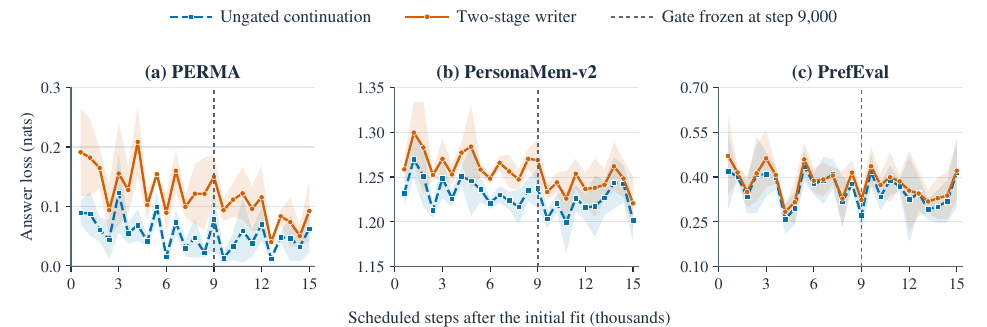}
\caption{\textbf{Continuation training losses after the shared 36,000-step checkpoint.} Each point averages answer cross-entropy over a 600-step window across seeds 42, 73, and 101 (bands: $\pm$1 SD). The dashed vertical line marks the transition from Stage~1 (gate fitting) to Stage~2 (writer adaptation).}
\label{fig:joint-continuations}
\end{figure*}

\subsection{Budget-Matched Continuation, Distractor Shift, and Penalty Sensitivity}
\label{app:shift}

\begin{table*}[!tp]
\centering\begingroup\mdTab
\setlength{\tabcolsep}{1.6pt}
\begin{tabularx}{\textwidth}{@{}>{\hspace{1.5pt}}l<{\hspace{3pt}}|>{\hsize=0.95\hsize\centering\arraybackslash}X>{\hsize=1.25\hsize\centering\arraybackslash}X>{\hsize=0.95\hsize\centering\arraybackslash}X!{\metricsep}>{\columncolor{tSumCol}\hsize=0.95\hsize\centering\arraybackslash}X|>{\hsize=0.95\hsize\centering\arraybackslash}X>{\hsize=0.95\hsize\centering\arraybackslash}X@{}}
\toprule
\multirow{2}{*}{\textbf{Writer / Ablation (Params)}} & \multicolumn{4}{c|}{\textbf{Original Benchmarks (\%)}} & \multicolumn{2}{c@{}}{\textbf{PrefEval OOD (\%)}}\\
\cmidrule(lr){2-5}\cmidrule(l){6-7}
 & \textbf{PERMA} & \textbf{PersonaMem-v2} & \textbf{PrefEval} & \tSumH{Macro Avg.} & \textbf{First} & \textbf{40\% depth}\\
\midrule
\rowcolor{tableours}\textbf{\method{}} (890K) & \abNext{90.63}{0.22} & \abBest{44.15}{0.51} & \abBest{77.12}{0.12} & \abBest{70.63}{0.06} & \abNext{55.97}{0.96} & \abBest{53.89}{1.76}\\
\abSub{Selective Write Gate} (822K) & \abBest{90.70}{0.09} & \abNext{43.65}{1.06} & \abNext{75.23}{0.26} & \abNext{69.86}{0.44} & \mdScore{53.00}{0.66} & \mdScore{53.03}{0.70}\\
\abSub{Projection Subtraction} (790K) & \mdScore{89.01}{0.33} & \mdScore{40.11}{1.68} & \mdScore{75.21}{0.63} & \mdScore{68.11}{0.46} & \abBest{56.13}{1.06} & \abNext{53.46}{2.09}\\
\abSub{Both} (722K) & \mdScore{88.65}{0.50} & \mdScore{39.55}{1.60} & \mdScore{72.96}{0.28} & \mdScore{67.05}{0.45} & \mdScore{52.84}{2.17} & \mdScore{52.40}{2.36}\\
\mdRuleLine
w/o Both (wide, 895K) & \mdScore{88.42}{0.20} & \mdScore{37.99}{1.14} & \mdScore{70.99}{0.88} & \mdScore{65.80}{0.46} & \mdScore{51.30}{0.75} & \mdScore{50.56}{0.61}\\
RPMem (wide, 894K) & \mdScore{85.10}{0.16} & \mdScore{37.13}{0.34} & \mdScore{70.49}{0.76} & \mdScore{64.24}{0.24} & \mdScore{43.36}{0.47} & \mdScore{43.15}{0.31}\\
RPMem (local, 525K) & \mdScore{84.79}{0.21} & \mdScore{37.71}{0.20} & \mdScore{70.66}{0.48} & \mdScore{64.39}{0.29} & \mdScore{43.64}{0.22} & \mdScore{43.25}{0.11}\\
\bottomrule
\end{tabularx}\endgroup
\caption{\textbf{Component ablations on the original benchmarks and shifted PrefEval} (\%, mean $\pm$ SD over three seeds). Gated models include two additional training stages; ungated rows report the five-epoch fit. \tabref{tab:budget-control} compares the same number of additional updates.}
\label{tab:factorial}
\end{table*}

\begin{table*}[!tp]
\centering\begingroup\mdTab
\setlength{\tabcolsep}{1.6pt}
\begin{tabularx}{\textwidth}{@{}>{\hspace{1.5pt}}l<{\hspace{3pt}}|>{\hsize=0.95\hsize\centering\arraybackslash}X>{\hsize=1.25\hsize\centering\arraybackslash}X>{\hsize=0.95\hsize\centering\arraybackslash}X!{\metricsep}>{\columncolor{tSumCol}\hsize=0.95\hsize\centering\arraybackslash}X|>{\hsize=0.95\hsize\centering\arraybackslash}X>{\hsize=0.95\hsize\centering\arraybackslash}X@{}}
\toprule
\multirow{2}{*}{\textbf{Continuation arm (from 5-epoch w/o Gate)}} & \multicolumn{4}{c|}{\textbf{Original Benchmarks (\%)}} & \multicolumn{2}{c@{}}{\textbf{PrefEval OOD (\%)}}\\
\cmidrule(lr){2-5}\cmidrule(l){6-7}
 & \textbf{PERMA} & \textbf{PersonaMem-v2} & \textbf{PrefEval} & \tSumH{Macro Avg.} & \textbf{First} & \textbf{40\% depth}\\
\midrule
Initial 5-epoch checkpoint (w/o Gate) & \mdScore{90.70}{0.09} & \mdScore{43.65}{1.06} & \mdScore{75.23}{0.26} & \mdScore{69.86}{0.44} & \mdScore{53.00}{0.66} & \mdScore{53.03}{0.70}\\
\mdRuleLine
Continue ungated (matched updates) & \mdScore{91.07}{0.02} & \mdScore{44.88}{0.63} & \mdScore{77.14}{0.10} & \mdScore{71.03}{0.21} & \mdScore{52.65}{1.79} & \mdScore{52.61}{1.50}\\
\rowcolor{tableours}\textbf{\method{}} (Stage 1 gate + Stage 2 adapt) & \mdScore{90.63}{0.22} & \mdScore{44.15}{0.51} & \mdScore{77.12}{0.12} & \mdScore{70.63}{0.06} & \abBest{55.97}{0.96} & \abBest{53.89}{1.76}\\
\bottomrule
\end{tabularx}\endgroup
\caption{\textbf{Matched-budget continuation control (3-seed mean $\pm$ SD, \%).} Both continuation arms start from the identical 5-epoch ungated checkpoint and consume the exact same number of extra updates and example orderings. Extra ungated updates degrade OOD recall below the 5-epoch start, whereas \method{} cuts in-distribution seed SD $3.5\times$ (0.06 vs.\ 0.21\,pp) and achieves the strongest OOD accuracy (+3.31 and +1.28\,pp over matched continuation).}
\label{tab:budget-control}
\end{table*}

\paragraph{Budget-matched regularization vs.\ overfitting.}
Both continuation arms start from the identical five-epoch ungated checkpoint and consume the exact same number of additional updates and example orderings (\tabref{tab:budget-control}).
Continuing without gating overfits the in-distribution distractor stream: while extra ungated updates raise in-distribution macro accuracy to 71.03\%, they \emph{degrade} shifted OOD PrefEval recall below the five-epoch starting checkpoint (53.00\%$\to$52.65\% when the preference appears first; 53.03\%$\to$52.61\% at 40\% depth) and inflate OOD cross-seed variance (SD 1.50--1.79\,pp).
By contrast, the selective write gate acts as a shift-stabilizing regularizer: staying within 0.40\,pp in-distribution (tying PrefEval at 77.12\% vs.\ 77.14\%), it cuts in-distribution seed standard deviation $3.5\times$ (0.06 vs.\ 0.21\,pp), reverses the OOD drop into +3.31\,pp (first; +5.62\,pp at 300 turns) and +1.28\,pp (40\% depth) gains over matched continuation (computed from unrounded counts), and outperforms matched continuation on controlled long-horizon interference (\tabref{tab:interference-160}--\ref{tab:distractor-regimes}) and 274K-token MINTEval (\tabref{tab:minteval-full}, leading every column at 16.2\% mean write weight).

\paragraph{Single-target transfer under a distractor shift.}
We change the source of intervening dialogue at evaluation time. The task, reader, preference evidence, questions and options remain those of PrefEval. We use the same task-specific checkpoints as in \tabref{tab:factorial} and \tabref{tab:budget-control}, with no further training.
We shuffle 300 PersonaMem-v2 dialogue segments once (seed 20261211). For each delay $T\in\{10,70,300\}$, we take the first $T$ segments of this fixed stream. The preference appears either before all distractors or after the first $0.4T$, leaving $0.6T$ after it. Each delay covers 540 questions. \tabref{tab:replacement} separates delays and positions, and \tabref{tab:ood-paired} reports paired differences by training seed.
The three seeds share the same replacement stream. The multi-target tests in \appref{app:controlled-interference} vary both the number of preferences and the distractor source for jointly trained writers.

\begin{table*}[!tp]
\centering\begingroup\mdTab
\setlength{\tabcolsep}{2.4pt}
\begin{tabularx}{\textwidth}{@{}>{\hspace{1.5pt}}l<{\hspace{3pt}}|YYY!{\metricsep}>{\columncolor{tSumCol}}Y|YYY!{\metricsep}>{\columncolor{tSumCol}}Y@{}}
\toprule
\multirow{2}{*}{\textbf{Writer (3 seeds)}} & \multicolumn{4}{c|}{\textbf{Preference first}} & \multicolumn{4}{c@{}}{\textbf{Preference at 40\% depth}}\\
\cmidrule(lr){2-5}\cmidrule(l){6-9}
 & \textbf{10} & \textbf{70} & \textbf{300} & \tSumH{Avg.} & \textbf{10} & \textbf{70} & \textbf{300} & \tSumH{Avg.}\\\midrule
RPMem (local) & 42.78 & 44.88 & 43.27 & 43.64 & 42.04 & 45.31 & 42.41 & 43.25\\
w/o Both & 52.41 & 54.20 & 51.91 & 52.84 & 51.91 & 54.20 & 51.11 & 52.40\\
w/o Gate & 50.99 & 54.38 & 53.64 & 53.00 & 51.11 & 54.88 & 53.09 & 53.03\\
w/o Gate (continued) & 50.62 & 54.01 & 53.33 & 52.65 & 50.37 & 54.57 & 52.90 & 52.61\\
w/o Projection Subtraction & \bestcell{55.12} & 56.11 & 57.16 & \bestcell{56.13} & \bestcell{51.85} & 53.77 & 54.75 & \secondcell{53.46}\\
\rowcolor{tableours}\textbf{\method{}} & 52.28 & \bestcell{56.67} & \bestcell{58.95} & \secondcell{55.97} & 50.00 & \bestcell{54.88} & \bestcell{56.79} & \bestcell{53.89}\\
\mdRuleLine
\rowcolor{tablegroup}\textbf{\textcolor{figureaccent}{Gate effect ($\Delta$ vs.\ cont.)}} & \appGainPlain{1.66} & \appGainPlain{2.66} & \appGainPlain{5.62} & \appGain{3.31} & \appLoss{$-0.37$} & \appGainPlain{0.31} & \appGainPlain{3.89} & \appGain{1.28}\\
\bottomrule
\end{tabularx}\endgroup
\caption{\textbf{PrefEval accuracy (\%) under an unseen cross-domain PersonaMem-v2 distractor stream.} Each delay evaluates 540 questions averaged across seeds 42, 73, and 101; \emph{Gate effect} compares \method{} against matched-budget \emph{w/o Gate (continued)} (averages and gate effects are computed from unrounded question counts before two-decimal rounding).}
\label{tab:replacement}
\end{table*}

\begin{table*}[!tp]
\centering\begingroup\mdTab\setlength{\tabcolsep}{2.8pt}
\begin{tabularx}{\textwidth}{@{}l<{\hspace{3pt}}>{\hsize=0.72\hsize\centering\arraybackslash}X>{\columncolor{tSumCol}\hsize=0.72\hsize\centering\arraybackslash}X!{\metricsep}*{3}{>{\hsize=1.1867\hsize\centering\arraybackslash}X}@{}}
\toprule
\textbf{Preference position} & \mdHead{Continue} & \tSumH{\method{}} & \mdHead{Seed 42} & \mdHead{Seed 73} & \mdHead{Seed 101}\\\midrule
First & 52.65\% & \textbf{55.97\%} & $+4.69\ [3.09,6.30]$ & $+4.51\ [2.65,6.48]$ & $+0.74\ [-0.80,2.16]$\\
40\% depth & 52.61\% & \textbf{53.89\%} & $+4.01\ [2.10,5.93]$ & $+1.98\ [-0.25,4.20]$ & $-2.16\ [-3.46,-0.93]$\\
\bottomrule
\end{tabularx}\endgroup
\caption{\textbf{Per-seed selective gate versus ungated continuation on shifted PrefEval (1,620 questions).} Right columns report within-seed gains and paired 95\% bootstrap intervals (pp).}
\label{tab:ood-paired}
\end{table*}

\paragraph{Write-penalty sensitivity.}
Sweeping $\lambda_\pi \in \{0.02, 0.06, 0.12\}$ on PersonaMem-v2 (three seeds) shifts mean write weights from 75.0\% to 52.4\% and 42.3\% while overall accuracy stays stable within 0.63\,pp (44.74\%, 44.15\%, and 44.11\%). We fix $\lambda_\pi=0.06$ across all main benchmarks without per-task tuning.

\FloatBarrier
\section{Transfer Across Tasks, Users, and Readers}
\label{app:transfer}

\subsection{Shared Multi-Task Writer}
Holding out PERMA users 334 and 354 throughout joint training (478 test questions across the four Core settings) alongside full PersonaMem-v2 and PrefEval test sets, a single shared writer serves all three benchmarks without task labels (\tabref{tab:shared-runs}). At 36,000 steps, projection subtraction improves macro accuracy by +2.62\,pp over \emph{w/o Both} and +7.91\,pp over shared RPMem across all three seeds. At 51,000 steps, shared \method{} reaches 68.67\% (+9.20\,pp over shared RPMem), attains the highest shared PERMA accuracy (88.98\%, +0.42\,pp over continued ungated) with tighter cross-seed stability (SD 0.48 vs.\ 0.63\,pp), and evaluates more strongly when transferred to 160--320 session multi-target interference and competing-preference regimes (+1.61/+2.61\,pp on PrefEval distractors and $2.6\times$ lower four-regime std., \tabref{tab:interference-160}--\ref{tab:distractor-regimes}).

\begin{table*}[!tp]
\centering\begingroup\mdTab
\setlength{\tabcolsep}{2.4pt}
\begin{tabularx}{\textwidth}{@{}l<{\hspace{3pt}}*{3}{>{\hsize=1.15\hsize\centering\arraybackslash}X}!{\metricsep}>{\columncolor{tSumCol}\hsize=1.15\hsize\centering\arraybackslash}X!{\metricsep}*{3}{>{\hsize=0.80\hsize\centering\arraybackslash}X}@{}}
\toprule
\textbf{Writer} & \mdHead{PERMA} & \mdHead{PersonaMem-v2} & \mdHead{PrefEval} & \tSumH{Macro Avg.} & \mdHead{s42} & \mdHead{s73} & \mdHead{s101}\\
\midrule
\appband{8}{36,000 scheduled steps}{Trained from initialization}
RPMem & \mdScore{81.68}{0.28} & \mdScore{33.52}{0.42} & \mdScore{63.21}{1.49} & \mdScore{59.47}{0.43} & 60.04 & 59.00 & 59.36\\
w/o Both & \mdScore{85.91}{1.44} & \mdScore{38.52}{0.48} & \mdScore{69.84}{0.52} & \mdScore{64.76}{0.33} & 64.57 & 64.48 & 65.23\\
\methoddense{} & \mdScore{88.88}{1.21} & \mdScore{41.10}{2.08} & \mdScore{72.16}{1.11} & \abBest{67.38}{1.08} & 68.90 & 66.78 & 66.46\\
\mdRuleLine
\appband{8}{51,000 scheduled steps}{Matched continuations of \methoddense{}}
Continued ungated & \mdScore{88.56}{0.74} & \mdScore{42.75}{0.58} & \mdScore{75.93}{1.01} & \mdScore{69.08}{0.63} & 69.84 & 68.31 & 69.09\\
\rowcolor{tableours}\textbf{\method{}} & \abBest{88.98}{0.78} & \mdScore{42.00}{0.62} & \mdScore{75.04}{0.49} & \mdScore{\best{68.67}}{0.48} & 69.35 & 68.29 & 68.38\\
\bottomrule
\end{tabularx}\endgroup
\caption{\textbf{Single shared multi-task writer across all three benchmarks (3-seed mean $\pm$ SD and per-seed macro, \%).} Comparisons within each block match scheduled update budgets. At 51,000 steps, shared \method{} achieves the highest PERMA accuracy (88.98\%) with lower macro SD (0.48 vs.\ 0.63\,pp), and transfers more strongly under long-horizon interference and competing-preference regimes (\tabref{tab:interference-160}--\ref{tab:distractor-regimes}).}
\label{tab:shared-runs}
\end{table*}

\subsection{Training-User Data Efficiency}
\label{app:data-eff}
\begin{figure*}[!tp]
\centering
\includegraphics[width=.68\textwidth]{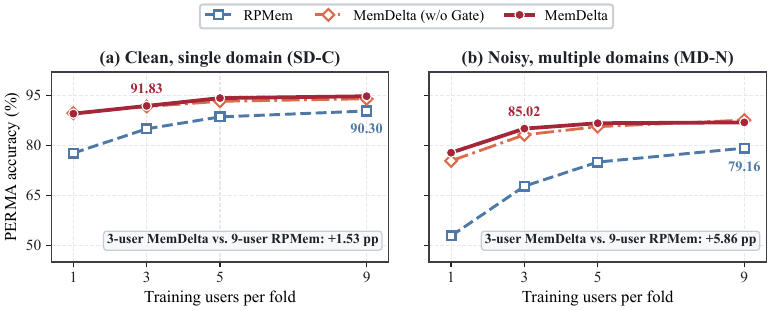}
\caption{\textbf{Data efficiency on PERMA across training-user counts (seed 42).} Nested training subsets per held-out user; callouts compare 3-user \method{} against 9-user local RPMem.}
\label{fig:training-users}
\end{figure*}

For each held-out PERMA user we draw nested subsets of size 1, 3, 5, and 9 from the remaining nine users (seed 42) and train RPMem, \methoddense{}, and \method{} on identical subsets (\tabref{tab:perma-data-eff}, \figref{fig:training-users}). In the noisy multi-domain regime, \method{} leads RPMem by +24.95\,pp with a single training user (77.79\% vs.\ 52.84\%), and three-user \method{} already surpasses nine-user RPMem by +5.86\,pp.

\begin{table*}[!tp]
\centering\begingroup\mdTab
\setlength{\tabcolsep}{2.8pt}
\begin{tabularx}{\textwidth}{@{}l<{\hspace{4pt}}l<{\hspace{4pt}}*{4}{>{\hsize=0.85\hsize\centering\arraybackslash}X}!{\metricsep}>{\columncolor{tSumCol}\hsize=1.60\hsize\centering\arraybackslash}X@{}}
\toprule
\textbf{History} & \textbf{Writer} & \textbf{1 user} & \textbf{3 users} & \textbf{5 users} & \textbf{9 users} & \tSumH{3 vs.\ 9-user RPMem (pp)}\\
\midrule
\multirow{3}{*}{Single, clean} & RPMem & 77.67 & 84.97 & 88.53 & 90.30 & \appLoss{$-5.33$}\\
& \methoddense{} & 89.63 & 91.63 & 93.20 & 93.97 & \appGainPlain{1.33}\\
\rowcolor{tableours}\cellcolor{white}& \textbf{\method{}} & 89.50 & 91.83 & 94.17 & 94.73 & \appGain{1.53}\\
\mdRuleLine
\multirow{3}{*}{Multiple, noisy} & RPMem & 52.84 & 67.75 & 74.99 & 79.16 & \appLoss{$-11.41$}\\
& \methoddense{} & 75.36 & 83.15 & 85.60 & 87.58 & \appGainPlain{3.99}\\
\rowcolor{tableours}\cellcolor{white}& \textbf{\method{}} & 77.79 & 85.02 & 86.64 & 86.88 & \appGain{5.86}\\
\bottomrule
\end{tabularx}\endgroup
\caption{\textbf{PERMA accuracy (\%) across training-user counts (seed 42).} The rightmost column compares each three-user writer against nine-user local RPMem.}
\label{tab:perma-data-eff}
\end{table*}

\subsection{Cross-Reader Transfer to Qwen3-4B and Ministral-3-8B}
\label{app:cross-backbone}
\begin{figure*}[!tp]
\centering
\includegraphics[width=.78\textwidth]{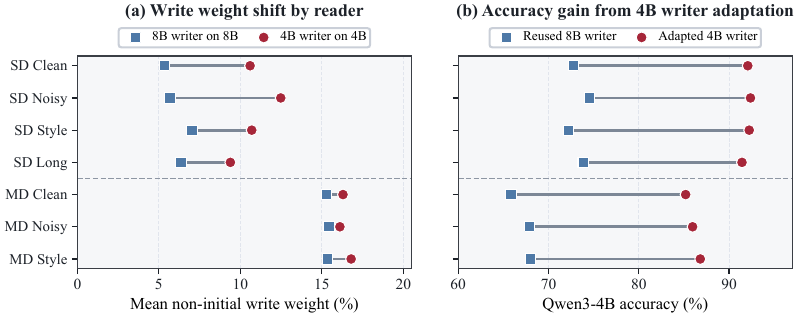}
\caption{\textbf{Gate adaptation across reader sizes.} (a) Mean non-initial write weights per PERMA variant for 8B and 4B readers. (b) Accuracy gain on Qwen3-4B from adapting the writer to the target reader versus reusing the 8B writer directly.}
\label{fig:reader-dynamics}
\end{figure*}

To evaluate cross-reader transfer across model sizes and architectures, we freeze ModernBERT and the Perceiver and fit a separate \lora{} decoder for each target reader, using one pass over 664,128 sessions (10,377 steps).
Qwen3-4B reuses the cached session representations from Qwen3-8B. With this target decoder fixed, fitting the writer on Qwen3-4B raises the seven-variant mean from 70.72\% to 89.44\%. The paired gain over target-trained RPMem is 7.28\,pp (95\% CI $[4.84,9.78]$), and the mean non-initial write weight shifts from 10.07\% to 13.20\% (\figref{fig:reader-dynamics}).

For Ministral-3-8B-Instruct-2512, we recompute the session representations for the target's 34 layers with the frozen encoder and fit each writer using the target reader across all 70 leave-one-user-out folds covering all seven PERMA variants. Each fold trains on nine users and evaluates the tenth. Across all seven variants, \method{} reaches 91.16\% (SD 94.95\%, MD 86.10\%; Core 90.52\% vs.\ 90.06\% \emph{w/o Gate} and 84.27\% RPMem) at 14.94\% mean non-initial write weight, exceeding target-trained RPMem (84.52\%) by +6.64\,pp (95\% user-level paired CI $[4.22,9.08]$, 10/10 users positive) and Full Context (75.97\%) by +15.19\,pp (\tabref{tab:perma-cross-backbone}). \tabref{tab:cross-model-3bench} further reports the full four-arm cross-reader ablation across all three benchmarks on Qwen3-4B (8,808 questions) and on PrefEval with Ministral-3-8B (1,620 questions): Qwen3-4B \method{} reaches 68.17\% Macro Avg.\ (+6.58\,pp over 4B RPMem; projection subtraction adds +1.97\,pp overall and +4.63\,pp on PrefEval), while Ministral-3-8B \method{} reaches 73.27\% on PrefEval (+6.11\,pp over Ministral RPMem, with projection subtraction adding +2.91\,pp over \emph{w/o Both} at $\bar\pi{=}9.36\%$).
\begin{table*}[!tp]
\centering\begingroup\mdTab
\setlength{\tabcolsep}{2.6pt}
\begin{tabularx}{\textwidth}{@{}l<{\hspace{3pt}}YYYY|YYY!{\metricsep}>{\columncolor{tSumCol}}Y@{}}
\toprule
\multirow{2}{*}{\textbf{Writer}} & \multicolumn{4}{c|}{\textbf{Single domain}} & \multicolumn{3}{c!{\metricsep}}{\textbf{Multiple domains}} & \cellcolor{tSumHd}\\
\cmidrule(lr){2-5}\cmidrule(lr){6-8}
 & \textbf{Clean} & \textbf{Noisy} & \textbf{Style} & \textbf{Long} & \textbf{Clean} & \textbf{Noisy} & \textbf{Style} & \cellcolor{tSumHd}\multirow{-2}{*}{\textcolor{figureaccent}{\textbf{All 7}}}\\\midrule
\appgroup{9}{Qwen3-8B reader with target writer}
RPMem & 90.30 & 89.80 & 89.50 & 89.33 & 81.05 & 79.16 & 79.00 & 85.45\\
\methoddense{} & 93.97 & 93.87 & 94.27 & 93.60 & \textbf{87.52} & \textbf{87.58} & 85.13 & \secondcell{90.85}\\
\rowcolor{tableours}\textbf{\method{}} & \textbf{94.73} & \textbf{94.47} & \textbf{95.33} & \textbf{94.33} & 87.12 & 86.88 & \textbf{86.28} & \bestcell{91.31}\\\mdRuleLine
\appgroup{9}{Qwen3-4B reader reusing the 8B writer}
\methoddense{} & 73.77 & 74.30 & 74.20 & 74.53 & 66.99 & 68.26 & 67.05 & 71.30\\
\method{} & 72.80 & 74.53 & 72.20 & 73.83 & 65.85 & 67.89 & 67.97 & 70.72\\\mdRuleLine
\appgroup{9}{Qwen3-4B reader with writer adapted to 4B}
RPMem & 83.23 & 83.53 & 83.70 & 83.80 & 80.57 & 80.35 & 79.89 & 82.15\\
\methoddense{} & 91.13 & 91.43 & 91.07 & 89.97 & \textbf{85.48} & 85.77 & 84.90 & \secondcell{88.54}\\
\rowcolor{tableours}\textbf{\method{}} & \textbf{92.07} & \textbf{92.37} & \textbf{92.23} & \textbf{91.43} & 85.19 & \textbf{85.96} & \textbf{86.81} & \bestcell{89.44}\\\mdRuleLine
\appgroup{9}{Ministral-3-8B reader (cross-family Mistral architecture)}
Full Context & 78.43 & 76.00 & 78.13 & 77.87 & 76.00 & 73.57 & 71.81 & 75.97\\
RPMem & 89.13 & 88.83 & 88.30 & 88.67 & 79.44 & 79.66 & 77.60 & 84.52\\
\methoddense{} & 94.67 & 93.83 & 94.30 & 94.60 & \textbf{85.66} & 86.10 & \textbf{86.54} & \secondcell{90.81}\\
\rowcolor{tableours}\textbf{\method{}} & \textbf{94.97} & \textbf{94.83} & \textbf{95.10} & \textbf{94.90} & 85.62 & \textbf{86.66} & 86.03 & \bestcell{91.16}\\
\bottomrule
\end{tabularx}\endgroup
\caption{\textbf{Full seven-variant PERMA accuracy by reader and variant} (seed 42, \%). Each result averages ten held-out users. On Ministral-3-8B, \method{} surpasses adapted RPMem in every variant (+5.83 to +8.43\,pp; +6.64\,pp overall, 95\% CI $[4.22,9.08]$, 10/10 users positive) at 14.94\% mean write weight.}
\label{tab:perma-cross-backbone}
\end{table*}

\begin{table*}[!tp]
\centering\begingroup\mdTab
\setlength{\tabcolsep}{2.4pt}
\begin{tabularx}{\textwidth}{@{}l<{\hspace{3pt}}*{4}{>{\hsize=0.90\hsize\centering\arraybackslash}X}!{\metricsep}>{\columncolor{tSumCol}\hsize=1.40\hsize\centering\arraybackslash}X@{}}
\toprule
\textbf{Target reader / Benchmark (seed 42)} & \mdHead{RPMem} & \mdHead{w/o Both} & \mdHead{w/o Gate} & \mdHead{\method{}} & \tSumH{Gain vs.\ RPMem}\\
\midrule
Qwen3-4B / PERMA Core (2,188 Qs) & 81.92 & 87.47 & \secondcell{88.45} & \bestcell{88.90} & \appGainPlain{6.98}\,pp\\
Qwen3-4B / PersonaMem-v2 (5,000 Qs) & 37.66 & 39.48 & \secondcell{39.78} & \bestcell{41.36} & \appGainPlain{3.70}\,pp\\
Qwen3-4B / PrefEval (1,620 Qs: 10/70/300t) & 65.19 & 68.64 & \secondcell{73.27} & \bestcell{74.26} & \appGainPlain{9.07}\,pp\\
\rowcolor{tableours}\textbf{Qwen3-4B / 3-Bench Macro Avg.} & \textbf{61.59} & \textbf{65.20} & \secondcell{67.17} & \bestcell{68.17} & \appGain{6.58}\,\textbf{pp}\\
\mdRuleLine
Ministral-3-8B / PrefEval (1,620 Qs: 10/70/300t) & 67.16 & 69.44 & \secondcell{72.35} & \bestcell{73.27} & \appGainPlain{6.11}\,pp\\
\bottomrule
\end{tabularx}\endgroup
\caption{\textbf{Full four-arm cross-reader transfer ablations} (seed 42, \%). All writers are fitted for each target reader with the session encoder frozen (see \tabref{tab:perma-cross-backbone} for full seven-variant PERMA results on Ministral-3-8B). Projection subtraction (\emph{w/o Both} $\to$ \emph{w/o Gate}) improves every row (+1.97\,pp Qwen3-4B 3-bench Macro Avg.; +2.91\,pp Ministral-3-8B PrefEval), and two-stage \method{} leads every benchmark (+3.70 to +9.07\,pp over adapted RPMem; PrefEval $\bar\pi{=}7.56\%$ on 4B, 9.36\% on Ministral).}
\label{tab:cross-model-3bench}
\end{table*}

\subsection{Immediate and Post-Intervention Recall}
\label{app:lifecycle}
\begin{table*}[!tp]
\centering
\begin{minipage}{0.72\textwidth}
\centering\begingroup\mdTab
\setlength{\tabcolsep}{3.0pt}
\begin{tabularx}{\linewidth}{@{}l<{\hspace{3pt}}YY>{\columncolor{tSumCol}}Y!{\metricsep}YY>{\columncolor{tSumCol}}Y@{}}
\toprule
\multirow{2}{*}{\textbf{Writer}} & \multicolumn{3}{c!{\metricsep}}{\mdHead{Qwen3-8B reader}} & \multicolumn{3}{c@{}}{\mdHead{Qwen3-4B reader}}\\
\cmidrule(lr){2-4}\cmidrule(l){5-7}
 & \mdHead{T2} & \mdHead{T3} & \tSumH{$\Delta$ (pp)} & \mdHead{T2} & \mdHead{T3} & \tSumH{$\Delta$ (pp)}\\
\midrule
RPMem & 85.66 & 86.34 & \appGainPlain{0.68} & 83.65 & 82.12 & \appLoss{$-1.53$}\\
\methoddense{} & 90.42 & 91.49 & \appGainPlain{1.07} & 87.80 & 89.06 & \appGainPlain{1.25}\\
\rowcolor{tableours}\textbf{\method{}} & 91.17 & \textbf{92.00} & \appGainPlain{0.83} & 89.10 & \textbf{89.94} & \appGainPlain{0.84}\\
\bottomrule
\end{tabularx}\endgroup
\caption{\textbf{PERMA immediate (T2) vs.\ post-intervention (T3) accuracy (\%)} across all seven variants (user-then-variant mean, seed 42; see text for the 912-task paired subset).}
\label{tab:perma-lifecycle}
\end{minipage}
\end{table*}

PERMA evaluates preferences both immediately after introduction/revision (T2) and after intervening sessions (T3).
\tabref{tab:perma-lifecycle} reports all available T2 and T3 tasks across all seven PERMA variants (user-mean per variant, then averaged equally over the seven variants; this includes T3-only tasks without a T2 counterpart, where Qwen3-8B \method{} reaches 92.00\% vs.\ 86.34\% for RPMem at T3, +5.66\,pp).
Restricting strictly to the 912 paired tasks observed at \emph{both} T2 and T3 across all seven variants under the same user-then-variant macro weighting (seed 42), \method{} sustains 90.91\% at T3 versus 87.15\% for RPMem (+3.76\,pp paired gain over users, 95\% CI $[1.66,5.90]$; question-weighted micro T3: 91.23\% vs.\ 87.17\%, +4.06\,pp).

Across reader scales (\tabref{tab:perma-lifecycle}), halving reader capacity hits RPMem hardest at T3: on Qwen3-4B, RPMem drops 1.53\,pp from T2 to T3 (83.65\%$\to$82.12\%, 4.22\,pp below 8B), whereas \methoddense{} holds 89.06\% (+6.94\,pp) and \method{} reaches 89.94\% (+7.82\,pp; only 2.06\,pp below 8B). Because full means include T3-only tasks, the 912 paired tasks are the exact same-item control.

\par
\begingroup
\linespread{0.95}\selectfont
\FloatBarrier
\section{Training and Deployment Costs}
\label{app:costs}

\subsection{Compilation and Writer Training}
\label{app:writer-costs}

\paragraph{Compiler preparation.}
Generating offline top-32 teacher targets across 8 GPUs took 9.14 hours end-to-end; five-pass compiler distillation (51,885 global steps) took 43.81 hours (350.44 GPU-hours, peak 48.04\,GiB allocated per GPU) and is amortized once across all 8B writers.

\paragraph{Downstream writer training.}
\tabref{tab:writer-hours} reports single-GPU training hours per seed using cached session latents. Jointly training the shared writer takes 4.44 hours (36,000 steps) plus 2.65 hours for two-stage gating (15,000 steps), compared with 2.26 hours for matched ungated continuation.

\begin{table*}[!tp]
\centering\begingroup\mdTab
\setlength{\tabcolsep}{3.4pt}
\begin{tabularx}{\textwidth}{@{}L{.19\textwidth}*{4}{Y}!{\metricsep}>{\columncolor{tSumCol}}Y@{}}
\toprule
\multirow{2}{*}{\textbf{Training set}} & \multicolumn{2}{c}{\mdHead{Initial fit}} & \multicolumn{2}{c!{\metricsep}}{\mdHead{Two-stage continuation}} & \cellcolor{tSumHd}\textcolor{figureaccent}{\textbf{Control}}\\
\cmidrule(lr){2-3}\cmidrule(lr){4-5}
 & w/o Both & w/o Gate & Stage~1 (Gate) & Stage~2 (Adapt) & \tSumH{Continue ungated}\\
\midrule
PERMA (40 folds sum) & \mdScore{8.800}{0.040} & \mdScore{10.904}{0.043} & \multicolumn{2}{c!{\metricsep}}{\mdScore{12.758}{0.022}$^\dagger$} & \mdScore{10.834}{0.020}\\
PersonaMem-v2 & \mdScore{3.425}{0.079} & \mdScore{3.672}{0.052} & \mdScore{0.166}{0.001} & \mdScore{0.229}{0.002} & \mdScore{0.404}{0.026}\\
PrefEval & \mdScore{3.856}{0.046} & \mdScore{6.387}{0.103} & \mdScore{0.745}{0.061} & \mdScore{2.157}{0.065} & \mdScore{1.993}{0.064}\\
\mdRuleLine
\rowcolor{tableours}\textbf{Shared multi-task} & \mdScore{3.870}{0.538} & \mdScore{4.442}{0.053} & \mdScore{1.651}{0.023} & \mdScore{1.000}{0.008} & \mdScore{2.263}{0.264}\\
\bottomrule
\end{tabularx}\endgroup
\caption{\textbf{Single-GPU writer training time per seed (hours, mean $\pm$ SD over 3 seeds).} $^\dagger$PERMA two-stage logs record combined fold setup, both stages, and held-out scoring.}
\label{tab:writer-hours}
\end{table*}

\subsection{Persistent Storage and Packing}
\label{app:state-packing}
The active FP32 state holds $36\times 8\times 512$ entries (576\,KiB). Because the compiler maps 22 ModernBERT blocks to 36 Qwen3-8B layers and all writer maps are shared across layers, reader layers linked to the same encoder block maintain identical state tensors throughout the recurrence. Storing one block per unique encoder layer packs the persistent state losslessly to $22\times 8\times 512\times 4 = 360{,}448$ bytes (352\,KiB); restoring all 36 blocks reproduces bitwise-identical option logits across all 1,620 PrefEval questions on local RPMem. The decoded query-time \lora{} adapter occupies 36.0\,MiB in FP32.

\subsection{Update Latency Across Horizons}
\label{app:step-latency}
Keeping 64 FP32 PrefEval segment latents resident on one GPU (4 warmup runs, 25 synchronized trials), \tabref{tab:step-latency} confirms constant $O(1)$ per-session update latency across horizons $H\in\{1,\ldots,64\}$: \method{} requires 1.042--1.069\,ms per incremental step (p90 at $H{=}64$: 1.342\,ms vs.\ 0.558\,ms ungated and 0.085\,ms RPMem), while reducing query-time reader input from 21,287 text tokens to 59 tokens.

\begin{table*}[!tp]
\centering\begingroup\mdTab
\setlength{\tabcolsep}{3.6pt}
\renewcommand{\arraystretch}{1.04}
\begin{tabularx}{\textwidth}{@{}cc|YY>{\columncolor{tSumCol}}Y!{\metricsep}YY>{\columncolor{tSumCol}}Y@{}}
\toprule
\multirow{2}{*}{\textbf{$H$}} & \multirow{2}{*}{\textbf{Text tokens}} & \multicolumn{3}{c!{\metricsep}}{\mdHead{Incremental update (ms)}} & \multicolumn{3}{c@{}}{\mdHead{Full $H$-step replay (ms)}}\\
\cmidrule(lr){3-5}\cmidrule(l){6-8}
 & & RPMem & w/o Gate & \tSumH{\method{}} & RPMem & w/o Gate & \tSumH{\method{}}\\
\midrule
1  & 352    & 0.089 & 0.278 & 0.332 & 0.097 & 0.286 & 0.341\\
4  & 1,584  & 0.080 & 0.493 & 1.052 & 0.303 & 1.739 & 3.474\\
8  & 3,085  & 0.079 & 0.493 & 1.042 & 0.554 & 3.597 & 7.504\\
16 & 7,087  & 0.080 & 0.493 & 1.059 & 1.057 & 7.299 & 15.512\\
32 & 11,785 & 0.080 & 0.498 & 1.060 & 2.072 & 14.897 & 31.610\\
\mdRuleLine
\rowcolor{tableours}\textbf{64} & 21,287 & 0.081 & 0.499 & \textbf{1.069} & 4.122 & 29.904 & \textbf{64.055}\\
\bottomrule
\end{tabularx}\endgroup
\caption{\textbf{Median state-update latency on one GPU (25 trials, ms).} Text tokens sum tokenized sessions plus the 59-token query prompt; adapter-conditioned readout stays at 59 tokens at every horizon.}
\label{tab:step-latency}
\end{table*}

\subsection{End-to-End Writing and Reuse (PersonaMem-v2)}
\label{app:e2e-efficiency}

\paragraph{Experimental setup.}
We evaluate all 200 users (5,000 questions; 6--42 questions per user, median 25; 27,359--36,775 history tokens, mean 34,647, zero truncations under Qwen3-8B's 40,960-token context window) sequentially on one exclusive GPU (no concurrent jobs, two warmup users excluded per method, \texttt{torch.cuda.synchronize()} around every timed block).
\emph{Full Context} and \emph{Markdown Summary} run on native unwrapped Qwen3-8B (\texttt{bf16}, PyTorch SDPA) with prefix KV caching (\texttt{DynamicCache.crop} resets the cache to exact prefix length after every query; verified bitwise-repeatable with $0.000000$ drift across repeated crops). Markdown Summary generates a greedy bulleted profile capped at 512 tokens (mean 470.7 generated tokens) without seeing future questions, then caches its prefix KV once per user.
\emph{RPMem} and \emph{\method{}} (seed 42 checkpoints) run end-to-end from raw conversation text through canonical 4,096-token segmentation, ModernBERT session encoding, recurrent writer consolidation, and 36.0\,MiB \lora{} decoding and mounting, reusing the mounted adapter across all independent queries for that user.

\begin{table*}[!tp]
\centering\begingroup\mdTab
\fontsize{7.7}{9.1}\selectfont
\setlength{\tabcolsep}{1.5pt}
\begin{tabularx}{\textwidth}{@{}>{\hspace{1.5pt}}l<{\hspace{2.5pt}}|>{\columncolor{tSumCol}}Y|YYYYYYY|YY@{}}
\toprule
\textbf{Method (200 users, 5,000 Qs)} & \tSumH{Acc.} & \mdHead{Write} & \mdHead{Prefill} & \mdHead{1st Q} & \mdHead{Read} & \mdHead{4 Qs} & \mdHead{8 Qs} & \mdHead{All Qs} & \mdHead{Persist.} & \mdHead{Active}\\
\midrule
Full Context (prefix-cached) & 32.12 & 0.00 & 2.20 & \bestcell{2.35} & 144.4\,ms & \bestcell{2.78} & 3.35 & 5.81 & 165\,KiB & 4.76\,GiB\\
Markdown ($\le$512t, cached) & 27.88 & 12.28 & 0.03 & 12.34 & \bestcell{26.0\,ms} & 12.41 & 12.51 & 12.96 & \bestcell{2.1\,KiB} & 69.0\,MiB\\
\mdRuleLine
RPMem (s42, raw $\to$ \lora{}) & \secondcell{37.92} & 2.74 & 0.00 & 2.78 & 32.2\,ms & 2.87 & \secondcell{3.00} & \secondcell{3.55} & 352\,KiB & \bestcell{36.0\,MiB}\\
\rowcolor{tableours}\textbf{\method{}} (s42, raw $\to$ \lora{}) & \bestcell{43.66} & 2.74 & 0.00 & 2.77 & 31.9\,ms & 2.87 & \bestcell{2.99} & \bestcell{3.53} & 352\,KiB & \bestcell{36.0\,MiB}\\
\bottomrule
\end{tabularx}\endgroup
\caption{\textbf{Full end-to-end writing and reuse benchmark on PersonaMem-v2 (exclusive single GPU, Qwen3-8B).} Accuracy is over all 5,000 questions (\%); Write, Prefill, 1st Q, 4 Qs, 8 Qs ($n{=}199$ users with $\ge 8$ queries), and All Qs (mean 25 queries/user) are mean wall-clock seconds per user; Read is mean single-query latency (ms) over 5,000 queries. Parametric write splits into segmentation (1.30\,s), ModernBERT encoding (1.43\,s), writer rollout (11.4\,ms \method{} vs.\ 0.9\,ms RPMem), and \lora{} decode/mount (3.0\,ms).}
\label{tab:e2e-full}
\end{table*}

\paragraph{Latency breakdown and paired user uncertainty.}
\tabref{tab:e2e-full} reports full accuracy, latency, and memory breakdowns across all 200 users ($n{=}199$ for 8-query cumulative latency, as one user has 6 native questions). For parametric compilation, segmentation (1.30\,s) and ModernBERT encoding (1.43\,s) dominate total write time (2.74\,s); \method{}'s delta-rule writer adds only 10.5\,ms over RPMem (11.4 vs.\ 0.9\,ms, 0.38\% of write time) while decoding/mounting takes 3.0\,ms for both.
Using 5,000 paired user-cluster bootstrap resamples, \method{} surpasses Markdown Summary by $+15.42$\,pp user-mean accuracy (95\% CI $[13.86, 16.98]$) while saving 9.57\,s on the first answer ($[-9.89, -9.20]$\,s) and 9.52\,s across 8 queries ($[-9.84, -9.16]$\,s); surpasses Full Context by $+11.48$\,pp ($[9.98, 12.91]$) while saving 0.36\,s at 8 queries ($[-0.38, -0.34]$\,s) and 2.28\,s across all native queries (3.53 vs.\ 5.81\,s) with a fixed 36\,MiB adapter payload (vs.\ 4.76\,GiB mean KV cache); and surpasses RPMem by $+5.72$\,pp ($[4.34, 7.10]$) with a practically negligible wall-clock difference ($-7.4$\,ms on the first answer, 95\% CI $[-10.5, -4.1]$\,ms, i.e., 0.27\% of the 2.77\,s latency).

\subsection{Zero-Truncation Summary Quality}
\label{app:summary-quality}
To verify that the accuracy gap over textual summaries on PERMA and PrefEval is not an artifact of input truncation, we expand Qwen3-8B's summarization context with YaRN-64K on PERMA (maximum history 38,436 Qwen3-8B tokens, zero truncated inputs across all 2,188 questions) and YaRN-128K on PrefEval 300-turn histories (zero truncated inputs across all 540 300-turn histories). Expanding single-pass Markdown from 512 to 2,048 tokens lifts PERMA Core accuracy from 53.45\% to 60.75\%, still 29.88\,pp below \method{} (\tabref{tab:zero-trunc-summaries}). Across all four YaRN-64K settings, long histories ($>$29.5K tokens, 1,176 questions) match or exceed short histories ($\le$29.5K, 1,012 questions; e.g., 53.23\% vs.\ 54.94\% for 512t Markdown and 63.10\% vs.\ 59.98\% for 2,048t Markdown), confirming that truncation does not explain the gap. Across PrefEval delays (\tabref{tab:prefeval-summaries}), 512-token Structured JSON drops from 69.44\% (10t) to 48.52\% (70t, zero truncations) and 41.11\% (300t), while untruncated YaRN-128K Markdown scores 41.85\% at 300 turns versus 78.39\% for \method{}.

\begin{table*}[!tp]
\centering\begingroup\mdTab
\setlength{\tabcolsep}{3.0pt}
\begin{tabularx}{\textwidth}{@{}l<{\hspace{4pt}}YYYY!{\metricsep}>{\columncolor{tSumCol}}Y@{}}
\toprule
\textbf{PERMA Core summary method} & \mdHead{SD-C} & \mdHead{SD-N} & \mdHead{MD-C} & \mdHead{MD-N} & \tSumH{Core}\\
\midrule
Rolling Summary (512t, incremental) & 51.53 & 47.97 & 52.24 & 50.55 & 50.57\\
Markdown Summary (512t, YaRN-64K) & 56.23 & 56.63 & 51.42 & 49.51 & 53.45\\
Structured JSON (512t, YaRN-64K) & 57.83 & 57.60 & 50.68 & 50.42 & 54.13\\
Structured JSON (1,024t, YaRN-64K) & 62.03 & 59.17 & 55.14 & 52.14 & 57.12\\
Markdown Summary (2,048t, YaRN-64K) & 64.37 & 63.23 & 57.43 & 57.96 & 60.75\\
\mdRuleLine
Full Context (Qwen3-8B, \tabref{tab:main-native}) & 76.47 & 73.03 & 70.72 & 69.95 & 72.54\\
RPMem (local, 3 seeds, 352\,KiB) & \secondcell{89.62} & \secondcell{90.00} & \secondcell{80.43} & \secondcell{79.12} & \secondcell{84.79}\\
\rowcolor{tableours}\textbf{\method{}} (3 seeds, 352\,KiB) & \bestcell{94.76} & \bestcell{94.16} & \bestcell{87.10} & \bestcell{86.49} & \bestcell{90.63}\\
\bottomrule
\end{tabularx}\endgroup
\caption{\textbf{PERMA Core accuracy (\%, Qwen3-8B).} Single-pass summaries use YaRN-64K (maximum history 38,436 Qwen3-8B tokens, zero truncated inputs). Core averages users and variants equally; short- vs.\ long-history breakdowns ($\le$29.5K vs.\ $>$29.5K tokens) are reported in the text.}
\label{tab:zero-trunc-summaries}
\end{table*}

\begin{table}[!t]
\centering\begingroup\mdTab
\setlength{\tabcolsep}{1.8pt}
\begin{tabularx}{\columnwidth}{@{}l<{\hspace{2pt}}YYY!{\metricsep}>{\columncolor{tSumCol}}Y@{}}
\toprule
\textbf{PrefEval summary method} & \mdHead{10t} & \mdHead{70t} & \mdHead{300t} & \tSumH{Avg.}\\
\midrule
Rolling Summary (512t) & 36.85 & 42.22 & 41.48 & 40.19\\
Markdown Summary (512t) & 50.00 & 46.67 & 43.15$^\dagger$ & 46.60\\
Markdown Summary (2,048t) & 45.37 & 45.74 & 41.48 & 44.20\\
Structured JSON (512t) & \secondcell{69.44} & 48.52 & 41.11 & 53.02\\
Structured JSON (1,024t) & 68.89 & 48.52 & 41.85 & 53.09\\
\mdRuleLine
Full Context (Qwen3-8B) & 60.00 & 45.00 & 40.56 & 48.52\\
RPMem (local, 3 seeds, 352\,KiB) & 66.73 & \secondcell{71.73} & \secondcell{73.52} & \secondcell{70.66}\\
\rowcolor{tableours}\textbf{\method{}} (3 seeds, 352\,KiB) & \bestcell{75.68} & \bestcell{77.28} & \bestcell{78.39} & \bestcell{77.12}\\
\bottomrule
\end{tabularx}\endgroup
\caption{\textbf{PrefEval accuracy (\%) across distractor lengths (1,620 questions, Qwen3-8B).} At 70 turns, all 540 histories fit without truncation (max 25,463 tokens). $^\dagger$Expanding 300-turn Markdown (512t) to YaRN-128K (zero truncation, 7,564\,s total generation) scores 41.85\% vs.\ 78.39\% for \method{}.}
\label{tab:prefeval-summaries}
\end{table}

\par
\endgroup
\FloatBarrier
\section{Controlled Interference and External Benchmarks}
\label{app:external}

This appendix provides complete three-seed results for our controlled multi-target interference stress tests and external long-horizon evaluation on MINTEval.

\subsection{Controlled Multi-Target Interference}
\label{app:controlled-interference}

\paragraph{Experimental protocol.}
To directly isolate memory competition inside a fixed 352\,KiB latent state without confounding dataset differences, we pack $K\in\{1,2,4,8,16,32\}$ distinct held-out PrefEval explicit preferences (drawn from the 180 explicit test preference sources) into fixed-horizon streams of $T{=}160$ sessions ($\sim$64K tokens) and extreme horizons of $T{=}320$ sessions ($\sim$128K tokens).
For each $(K,T)$ cell in \tabref{tab:interference-160} and \tabref{tab:interference-320}, we construct 24 independent histories ($24K$ queries per cell, ranging from 24 at $K{=}1$ to 768 at $K{=}32$) using a deterministic per-cell RNG (e.g., \texttt{202700+97K+T} for $T{=}320$), sampling $K$ distinct preference sources without replacement per history and spacing targets evenly before a fixed post-distractor tail buffer (e.g., 80 sessions at $T{=}320$).
All remaining slots are filled with distractors sampled from 200 official PrefEval chit-chat segments or 200 shuffled PersonaMem-v2 cross-domain dialogue segments (filler pool seed \texttt{20261212}), with four-choice option orders fixed via deterministic hashing (\texttt{seed=42}).
We evaluate all five single-weight shared writers (\appref{app:transfer}) across seeds 42, 73, and 101.
Because each $(K,T)$ cell draws its own $24K$-question subset, within-cell comparisons across writers share identical histories and questions, whereas cross-$K$ or cross-$T$ variation reflects both memory load and sampled target subsets (as reflected by \emph{No Memory} varying between 33.33\% and 41.67\% across $K$).

\begin{table*}[!tp]
\centering\begingroup\mdTab
\setlength{\tabcolsep}{2.4pt}
\begin{tabularx}{\textwidth}{@{}l<{\hspace{3pt}}*{6}{>{\hsize=0.90\hsize\centering\arraybackslash}X}!{\metricsep}>{\columncolor{tSumCol}\hsize=1.60\hsize\centering\arraybackslash}X@{}}
\toprule
\textbf{Shared writer ($T{=}160$, 352\,KiB)} & \mdHead{$K{=}1$} & \mdHead{$K{=}2$} & \mdHead{$K{=}4$} & \mdHead{$K{=}8$} & \mdHead{$K{=}16$} & \mdHead{$K{=}32$} & \tSumH{Mean ($\pm$ SD)}\\
\midrule
\appgroup{8}{Official PrefEval distractor stream}
No Memory & 33.33 & 41.67 & 35.42 & 40.10 & 34.11 & 36.33 & \mdScore{36.83}{0.00}\\
RPMem (36K) & 38.89 & 51.39 & 55.21 & 48.27 & 45.31 & 46.40 & \mdScore{47.58}{0.85}\\
w/o Both (36K) & 50.00 & 65.97 & 63.19 & 58.51 & 58.33 & 61.72 & \mdScore{59.62}{1.48}\\
w/o Gate (36K) & 55.55 & 71.53 & 68.05 & 64.06 & 64.06 & 66.45 & \mdScore{64.95}{1.32}\\
w/o Gate, cont.\ (51K) & \bestcell{63.89} & 75.00 & \bestcell{75.00} & 66.84 & 66.40 & 68.62 & \abNext{69.29}{1.45}\\
\rowcolor{tableours}\textbf{\method{}} (51K) & \bestcell{63.89} & \bestcell{79.86} & 70.83 & \bestcell{70.14} & \bestcell{69.01} & \bestcell{71.66} & \abBest{70.90}{0.63}\\
\mdRuleLine
\appgroup{8}{Unseen PersonaMem-v2 dialogue distractors}
RPMem (36K) & 43.06 & 41.67 & 42.36 & 44.27 & 41.50 & 44.23 & \mdScore{42.85}{0.43}\\
w/o Both (36K) & 33.33 & 50.69 & 53.47 & 50.52 & 50.43 & 54.38 & \mdScore{48.81}{1.80}\\
w/o Gate (36K) & 38.89 & 61.11 & 57.29 & 54.34 & 57.46 & 61.24 & \abNext{55.06}{1.01}\\
w/o Gate, cont.\ (51K) & \bestcell{43.05} & \bestcell{62.50} & \bestcell{60.76} & \bestcell{56.08} & \bestcell{60.16} & \bestcell{63.06} & \abBest{57.60}{2.61}\\
\rowcolor{tableours}\textbf{\method{}} (51K) & 36.11 & 59.03 & 54.51 & 52.43 & 54.77 & 57.64 & \mdScore{52.42}{2.38}\\
\bottomrule
\end{tabularx}\endgroup
\caption{\textbf{Controlled multi-target interference at $T{=}160$ sessions ($\sim$64K tokens, 3-seed accuracy, \%).} Pure projection subtraction (\emph{w/o Gate} vs.\ \emph{w/o Both}) improves recall across every target density $K$ under both official (+5.33\,pp mean) and unseen dialogue (+6.25\,pp mean) distractors.}
\label{tab:interference-160}
\end{table*}

\begin{table*}[!tp]
\centering\begingroup\mdTab
\setlength{\tabcolsep}{2.4pt}
\begin{tabularx}{\textwidth}{@{}l<{\hspace{3pt}}*{6}{>{\hsize=0.90\hsize\centering\arraybackslash}X}!{\metricsep}>{\columncolor{tSumCol}\hsize=1.60\hsize\centering\arraybackslash}X@{}}
\toprule
\textbf{Shared writer ($T{=}320$, $\sim$128K tok.)} & \mdHead{$K{=}1$} & \mdHead{$K{=}2$} & \mdHead{$K{=}4$} & \mdHead{$K{=}8$} & \mdHead{$K{=}16$} & \mdHead{$K{=}32$} & \tSumH{Mean ($\pm$ SD)}\\
\midrule
\appgroup{8}{Official PrefEval distractor stream}
No Memory & 41.67 & 35.42 & 40.62 & 40.62 & 38.54 & 37.37 & \mdScore{39.04}{0.00}\\
RPMem (36K) & 43.06 & 42.36 & 51.04 & 51.91 & 51.91 & 47.83 & \mdScore{48.02}{1.09}\\
w/o Both (36K) & 61.11 & 61.11 & 56.60 & 65.28 & 61.72 & 61.76 & \mdScore{61.26}{0.83}\\
w/o Gate (36K) & 72.22 & 68.75 & 60.07 & 66.84 & 66.41 & 66.54 & \mdScore{66.81}{0.10}\\
w/o Gate, cont.\ (51K) & 72.22 & \bestcell{70.14} & 61.81 & 69.97 & 69.27 & 69.66 & \abNext{68.84}{1.38}\\
\rowcolor{tableours}\textbf{\method{}} (51K) & \bestcell{77.78} & \bestcell{70.14} & \bestcell{65.97} & \bestcell{71.70} & \bestcell{70.66} & \bestcell{72.44} & \abBest{71.45}{2.10}\\
\mdRuleLine
\appgroup{8}{Unseen PersonaMem-v2 dialogue distractors}
RPMem (36K) & 43.06 & 36.81 & 48.61 & 46.87 & 42.88 & 42.97 & \mdScore{43.53}{0.67}\\
w/o Both (36K) & 52.78 & 47.22 & 48.96 & 54.86 & 52.17 & 53.38 & \mdScore{51.56}{1.32}\\
w/o Gate (36K) & \bestcell{65.28} & \bestcell{56.94} & 52.43 & 61.11 & 58.07 & 61.24 & \abNext{59.18}{0.38}\\
w/o Gate, cont.\ (51K) & 63.89 & 54.86 & \bestcell{55.56} & \bestcell{62.85} & \bestcell{59.55} & \bestcell{62.06} & \abBest{59.79}{2.00}\\
\rowcolor{tableours}\textbf{\method{}} (51K) & 63.89 & \bestcell{56.94} & 50.69 & 57.99 & 53.38 & 55.55 & \mdScore{56.41}{3.35}\\
\bottomrule
\end{tabularx}\endgroup
\caption{\textbf{Interference over 320 sessions (128K tokens, three seeds).} Across $K$, subtraction adds 5.55\,pp on PrefEval and 7.62\,pp on unseen dialogue. At $K{=}32$ it adds 4.78 and 7.86\,pp, while the gate changes accuracy by $+2.78$ and $-6.51$\,pp.}
\label{tab:interference-320}
\end{table*}

\paragraph{Four distractor regimes.}
Holding $K{=}8$ target preferences and $T{=}160$ sessions fixed, \tabref{tab:distractor-regimes} runs a separate matched four-regime suite (RNG seed \texttt{20261213}; 30 independent histories, 240 queries per regime) drawing 4 targets from each of 2 multi-item topics per history (placed evenly across turns 0--119 before a 40-turn tail) and varying distractor composition across irrelevant chit-chat, same-domain competing preferences (32 competing PrefEval preferences from the same topics plus chit-chat padding), cross-domain competing preferences (32 preferences from other topics plus chit-chat padding), and unseen PersonaMem-v2 cross-domain dialogue.
Because all four regimes in \tabref{tab:distractor-regimes} evaluate the exact same 240 target questions, \emph{No Memory} is identical across all four columns (30.83\%, 74/240), whereas \tabref{tab:interference-160} at $K{=}8$ evaluates a separately sampled 24-history (192-question) cohort (\emph{No Memory} 40.10\%, 77/192).
Pure projection subtraction (\emph{w/o Gate} vs.\ \emph{w/o Both}) gains +7.92 to +9.44\,pp in every single regime (+8.68\,pp mean), while shared \method{} achieves the highest overall accuracy (65.70\% mean; 71.25\%, 70.42\%, and 69.72\% across the first three regimes).

\begin{table*}[!tp]
\centering\begingroup\mdTab
\setlength{\tabcolsep}{3.4pt}
\begin{tabularx}{\textwidth}{@{}L{.27\textwidth}*{4}{Y}!{\metricsep}>{\columncolor{tSumCol}}Y@{}}
\toprule
\textbf{Shared writer ($K{=}8, T{=}160$)} & \mdHead{Chit-chat} & \mdHead{Same-dom.} & \mdHead{Cross-dom.} & \mdHead{Unseen dial.} & \tSumH{4-Regime Mean}\\
\midrule
No Memory & \mdScore{30.83}{0.00} & \mdScore{30.83}{0.00} & \mdScore{30.83}{0.00} & \mdScore{30.83}{0.00} & \mdScore{30.83}{0.00}\\
RPMem (36K) & \mdScore{41.25}{2.07} & \mdScore{41.66}{0.59} & \mdScore{40.00}{1.02} & \mdScore{34.72}{0.20} & \mdScore{39.41}{0.86}\\
w/o Both (36K) & \mdScore{56.39}{1.09} & \mdScore{54.58}{1.56} & \mdScore{55.14}{1.04} & \mdScore{48.20}{4.06} & \mdScore{53.58}{0.77}\\
w/o Gate (36K) & \mdScore{64.45}{1.37} & \mdScore{62.50}{1.23} & \mdScore{64.44}{1.19} & \abNext{57.64}{0.71} & \mdScore{62.26}{1.01}\\
w/o Gate, cont.\ (51K) & \abNext{68.05}{2.73} & \abNext{66.81}{3.94} & \abNext{68.47}{2.83} & \abBest{58.75}{2.57} & \abNext{65.52}{2.29}\\
\rowcolor{tableours}\textbf{\method{}} (51K) & \abBest{71.25}{0.90} & \abBest{70.42}{1.80} & \abBest{69.72}{1.99} & \mdScore{51.39}{1.87} & \abBest{65.70}{0.89}\\
\bottomrule
\end{tabularx}\endgroup
\caption{\textbf{Three-seed accuracy (\%) across four distractor regimes ($K{=}8, T{=}160$).} Projection subtraction yields +7.92 to +9.44\,pp over \emph{w/o Both} in every regime.}
\label{tab:distractor-regimes}
\end{table*}

\begin{table*}[!tp]
\centering\begingroup\mdTab
\setlength{\tabcolsep}{2.4pt}
\begin{tabularx}{\textwidth}{@{}l<{\hspace{3pt}}*{5}{>{\hsize=0.92\hsize\centering\arraybackslash}X}!{\metricsep}>{\columncolor{tSumCol}\hsize=1.40\hsize\centering\arraybackslash}X@{}}
\toprule
\textbf{MINTEval Multi-turn Dialogue (4,907 Qs)} & \mdHead{Simple} & \mdHead{Current} & \mdHead{Multi-hop} & \mdHead{History} & \mdHead{$\bar\pi$ (\%)} & \tSumH{Overall ($\pm$ SD)}\\
\midrule
No Memory & 33.37 & 26.63 & 19.90 & 32.35 & --- & \mdScore{30.02}{0.00}\\
Full Context (28K tail) & 33.37 & 41.69 & 50.00 & 33.07 & --- & \mdScore{36.58}{0.00}\\
\mdRuleLine
\appgroup{7}{5-fold user-disjoint writer adaptation (3 seeds, frozen compiler/decoder/reader)}
RPMem (800 steps) & 33.77 & 48.37 & 62.93 & 37.42 & 100.0 & \mdScore{41.88}{0.41}\\
w/o Both (800 steps) & 32.87 & 50.22 & 67.53 & 39.96 & 100.0 & \mdScore{44.13}{1.36}\\
w/o Gate (800 steps) & 33.40 & 51.20 & 68.97 & 40.53 & 100.0 & \mdScore{44.87}{0.42}\\
w/o Gate, cont.\ (1,100 steps) & 33.47 & \secondcell{51.48} & \secondcell{69.47} & \secondcell{41.02} & 100.0 & \abNext{45.28}{0.48}\\
\rowcolor{tableours}\textbf{\method{}} (1,100 steps) & \bestcell{33.84} & \bestcell{51.85} & \bestcell{69.83} & \bestcell{41.10} & \textbf{16.2} & \abBest{45.48}{0.30}\\
\bottomrule
\end{tabularx}\endgroup
\caption{\textbf{Full MINTEval Multi-turn Dialogue results (100 users, 274K avg.\ tokens, \%).} Evaluates all 4,907 closed-candidate \emph{simple}/\emph{history}/\emph{multi-hop} questions from the 6,905-question release adapted via deterministic four-choice sampling from official candidate lists (\appref{app:minteval}); 5-fold rows average seeds 42, 73, and 101 (population SD).}
\label{tab:minteval-full}
\end{table*}

\subsection{External Benchmark: MINTEval Multi-Turn Dialogue}
\label{app:minteval}
We evaluate external long-horizon generalization on the 100 multi-turn user dialogues of MINTEval \citep{lee2026minteval} (average context length 274K tokens; 6,905 official questions in total).
To match our closed-choice logit-scoring protocol without free-form judge variance, we retain all 4,907 questions belonging to the \emph{simple}, \emph{multi-hop}, and \emph{history} types whose official metadata provides a closed candidate list (\texttt{candidates}) containing the gold answer (excluding open-ended or non-candidate questions).
For every retained question, we construct a fixed four-choice (A--D) prompt by keeping the gold answer and deterministically sampling up to three distractors from the question's official \texttt{candidates} list without replacement via an instance-level hash (\texttt{MD5(user\_id:q\_idx)}), then shuffling the options with the same seed (questions whose official list already has four candidates retain all four intact).
All baselines and writer arms share identical four-choice prompts and option orders, and results are additionally grouped by shift-back distance including \emph{current} state.
All histories are compiled once via the frozen Qwen3-8B compiler and evaluated under strict 5-fold user-disjoint writer adaptation (80 training users / 20 held-out users per fold, 800 base steps + 300 continuation/two-stage steps, seeds 42, 73, and 101; \tabref{tab:minteval-full}).

Under 5-fold user-disjoint writer adaptation with the compiler, decoder, and reader strictly frozen, \method{} achieves the highest accuracy in every single column (45.48 $\pm$ 0.30\% overall, 33.84\% simple, 51.85\% current, 69.83\% multi-hop, 41.10\% history) at just 16.2\% mean write weight---surpassing Full Context (28K) by +8.90\,pp, RPMem by +3.60\,pp, \emph{w/o Both} by +1.35\,pp (with $4.5\times$ lower seed SD), and matched-budget continuation by +0.20\,pp.

\FloatBarrier
\raggedbottom
\section{Qualitative Case Studies of Cross-Session Interference}
\label{app:case-study}

To ground the motivating scenario in \secref{sec:intro} with empirical evidence, we inspect three unedited evaluation cases from our main Qwen3-8B benchmarks under the fixed 352\,KiB memory state and 36\,MiB decoded adapter.
Cases~1 and~2 come from PERMA \texttt{noisy\_md} (\texttt{user354}, 81 sessions, 34,542 Qwen3-8B tokens, matching the tokenizer in \appref{app:summary-quality}), comparing all 16 trained writers from \tabref{tab:main-native} and \tabref{tab:fullbudget-ablation} (local RPMem, 3-seed RPMem (wide), 3-seed \emph{w/o Both}, 3-seed \emph{w/o Both} (wide), 3-seed \method{} \emph{w/o Gate}, and 3-seed \method{}).
Case~3 comes from our end-to-end PersonaMem-v2 serving logs (\appref{app:e2e-efficiency}, \texttt{persona~256}, 34,664 Qwen3-8B tokens, seed~42), evaluating two independent queries on the \emph{same} decoded adapter across Full Context, 512-token Markdown Summary, local RPMem, and \method{}.
\tabref{tab:case-study-summary} summarizes all hit rates, and \figref{fig:case-study-showcase} presents selected session evidence, query excerpts, and verified model behaviors.

\begin{table}[!t]
\centering\begingroup\mdTab
\setlength{\tabcolsep}{3.0pt}
\begin{tabularx}{\columnwidth}{@{}>{\raggedright\arraybackslash}X c!{\metricsep}>{\columncolor{tSumCol}}c@{}}
\toprule
\mdHead{Case (Benchmark / Focus)} & \mdHead{Baselines} & \tSumH{\method{}} \\
\midrule
\textbf{Case 1:} PERMA \texttt{noisy\_md} & \textcolor{mdLoss}{0/10} & \textcolor{mdGain}{\textbf{6/6}} \\
\scriptsize\textcolor{black!68}{\texttt{user354}, \texttt{MD-task-19}\,$\cdot$\,Revision bleed} & \scriptsize\textcolor{black!62}{8 \texttt{A}, 2 \texttt{D}} & \scriptsize\textcolor{black!62}{6/6 \texttt{G}} \\
\mdRuleLine
\textbf{Case 2:} PERMA \texttt{noisy\_md} & \textcolor{mdLoss}{0/10} & \textcolor{mdGain}{\textbf{6/6}} \\
\scriptsize\textcolor{black!68}{\texttt{user354}, \texttt{MD-task-11}\,$\cdot$\,Domain drop} & \scriptsize\textcolor{black!62}{2 \texttt{A}, 8 \texttt{B}} & \scriptsize\textcolor{black!62}{6/6 \texttt{D}} \\
\mdRuleLine
\textbf{Case 3:} PersonaMem-v2 & \textcolor{mdLoss}{0/6} & \textcolor{mdGain}{\textbf{2/2}} \\
\scriptsize\textcolor{black!68}{\texttt{persona~256}\,$\cdot$\,\texttt{Q\#2} \& \texttt{Q\#10} (shared)} & \scriptsize\textcolor{black!62}{FC/Sum/RP} & \scriptsize\textcolor{black!62}{Both OK} \\
\bottomrule
\end{tabularx}\endgroup
\caption{\textbf{Verified hit rates on the three qualitative cases in \figref{fig:case-study-showcase}.}
Cases~1--2 aggregate all 10 non-subtraction runs (RPMem, RPMem (wide), \emph{w/o Both}, \emph{w/o Both} (wide)) versus all 6 projection-subtraction runs (\method{} and \emph{w/o Gate}, 3 seeds each).
Case~3 compares Full Context (FC), 512-token Markdown Summary (Sum), and local RPMem (RP) against \method{} on two queries decoded from one shared 36\,MiB adapter (seed~42).}
\label{tab:case-study-summary}
\end{table}

\paragraph{Failure-mode takeaways.}
Together, the three cases illustrate how the failure modes analyzed in \secref{sec:method-bg} and \secref{sec:analysis} manifest on unedited histories.
In Case~1, coordinate-wise updates either let an unrelated workout-music domain bleed into the revised Session-45 alarm (8/10 non-subtraction runs) or fall back to a generic alarm sound (2/10); projection subtraction isolates the revision and preserves both domains (6/6).
In Case~2, accumulating 81 noisy multi-domain sessions causes every non-subtraction writer to drop the orthogonal reading domain and weekend-off constraint despite matching or exceeding \method{}'s parameter count, whereas all 6 subtraction runs recover alarms, films, and reading simultaneously.
In Case~3, decoding one shared 36\,MiB adapter allows \method{} to follow an explicit preference withdrawal (\texttt{Q\#2}) while keeping an unrelated implicit preference (\texttt{Q\#10}) intact, whereas Full Context, Markdown Summary, and local RPMem miss both queries.

\definecolor{scAccent}{HTML}{2F5597}
\definecolor{scFrame}{HTML}{5B7394}
\definecolor{scHeadBg}{HTML}{DCE6F2}
\definecolor{scBodyBg}{HTML}{F6F8FB}
\definecolor{scInk}{HTML}{162436}
\definecolor{scMuted}{HTML}{4E5D6C}
\definecolor{scInnerBd}{HTML}{B6C4D4}
\definecolor{scFocusBg}{HTML}{EBF1F8}
\definecolor{scFocusBd}{HTML}{3F6399}
\definecolor{scFailInk}{HTML}{8C2D2D}
\definecolor{scFailBg}{HTML}{FAF3F3}
\definecolor{scFailBd}{HTML}{CFA3A3}
\definecolor{scOkInk}{HTML}{195C3A}
\definecolor{scOkBg}{HTML}{F2F8F4}
\definecolor{scOkBd}{HTML}{95C2A8}

\newcommand{\icClock}{%
  \tikz[baseline=-0.35ex,scale=0.14,color=scAccent]{%
    \draw[line width=0.88pt] (0,0) circle (1.85);
    \draw[line width=0.82pt,line cap=round] (0,0)--(0,1.1);
    \draw[line width=0.82pt,line cap=round] (0,0)--(0.95,-0.55);
    \draw[line width=0.78pt,line cap=round] (-1.5,1.5)--(-1.95,1.95) (1.5,1.5)--(1.95,1.95);
  }%
}
\newcommand{\icLayers}{%
  \tikz[baseline=-0.35ex,scale=0.14,color=scAccent]{%
    \draw[line width=0.82pt,line join=round] (0,1.65)--(1.95,0.65)--(0,-0.35)--(-1.95,0.65)--cycle;
    \draw[line width=0.82pt,line cap=round,line join=round] (-1.85,-0.15)--(0,-1.15)--(1.85,-0.15);
    \draw[line width=0.82pt,line cap=round,line join=round] (-1.85,-0.95)--(0,-1.95)--(1.85,-0.95);
  }%
}
\newcommand{\icAdapter}{%
  \tikz[baseline=-0.35ex,scale=0.14,color=scAccent]{%
    \draw[line width=0.82pt,rounded corners=0.6pt] (-1.25,-1.25) rectangle (1.25,1.25);
    \fill[scAccent] (-0.5,-0.5) rectangle (0.5,0.5);
    \draw[line width=0.72pt,line cap=round] (-0.6,1.25)--(-0.6,1.85) (0.6,1.25)--(0.6,1.85)
      (-0.6,-1.25)--(-0.6,-1.85) (0.6,-1.25)--(0.6,-1.85)
      (-1.25,0.6)--(-1.85,0.6) (-1.25,-0.6)--(-1.85,-0.6)
      (1.25,0.6)--(1.85,0.6) (1.25,-0.6)--(1.85,-0.6);
  }%
}
\newcommand{\icChat}{%
  \tikz[baseline=-0.35ex,scale=0.13,color=scAccent]{%
    \draw[line width=0.8pt,rounded corners=0.8pt] (-1.8,-0.95) rectangle (1.8,1.45);
    \fill[white] (-0.95,-0.95)--(-0.35,-0.95)--(-1.15,-1.75)--cycle;
    \draw[line width=0.8pt,line join=round] (-0.95,-0.95)--(-1.15,-1.75)--(-0.35,-0.95);
    \draw[line width=0.65pt,line cap=round] (-1.05,0.55)--(1.05,0.55) (-1.05,-0.1)--(0.55,-0.1);
  }%
}
\newcommand{\icBell}{%
  \tikz[baseline=-0.3ex,scale=0.12,color=scAccent]{%
    \draw[line width=0.76pt,line join=round] (-1.35,-0.85)--(1.35,-0.85)--(1.0,0.45) arc (0:180:1.0) -- cycle;
    \draw[line width=0.76pt,line cap=round] (-0.4,-1.35)--(0.4,-1.35);
  }%
}
\newcommand{\icFilm}{%
  \tikz[baseline=-0.3ex,scale=0.12,color=scAccent]{%
    \draw[line width=0.76pt,rounded corners=0.4pt] (-1.65,-1.25) rectangle (1.65,1.25);
    \draw[line width=0.65pt] (-0.85,-1.25)--(-0.85,1.25) (0.85,-1.25)--(0.85,1.25);
    \draw[line width=0.6pt] (-1.65,0)--(-0.85,0) (0.85,0)--(1.65,0);
  }%
}
\newcommand{\icBook}{%
  \tikz[baseline=-0.3ex,scale=0.12,color=scAccent]{%
    \draw[line width=0.76pt,line join=round] (0,-1.15)--(0,1.25)
      (0,1.25)--(-1.65,0.95)--(-1.65,-1.35)--(0,-1.15)
      (0,1.25)--(1.65,0.95)--(1.65,-1.35)--(0,-1.15);
  }%
}
\newcommand{\icCross}{%
  \tikz[baseline=-0.35ex,scale=0.125]{%
    \fill[scFailInk] (0,0) circle (1.8);
    \draw[white,line width=0.86pt,line cap=round] (-0.72,-0.72)--(0.72,0.72) (-0.72,0.72)--(0.72,-0.72);
  }%
}
\newcommand{\icCheck}{%
  \tikz[baseline=-0.35ex,scale=0.125]{%
    \fill[scOkInk] (0,0) circle (1.8);
    \draw[white,line width=0.86pt,line cap=round,line join=round] (-0.82,0.05)--(-0.18,-0.65)--(0.88,0.7);
  }%
}
\newcommand{\icMiniCross}{%
  \tikz[baseline=-0.25ex,scale=0.098]{%
    \fill[scFailInk] (0,0) circle (1.8);
    \draw[white,line width=0.76pt,line cap=round] (-0.72,-0.72)--(0.72,0.72) (-0.72,0.72)--(0.72,-0.72);
  }%
}
\newcommand{\icMiniCheck}{%
  \tikz[baseline=-0.25ex,scale=0.098]{%
    \fill[scOkInk] (0,0) circle (1.8);
    \draw[white,line width=0.76pt,line cap=round,line join=round] (-0.82,0.05)--(-0.18,-0.65)--(0.88,0.7);
  }%
}
\newcommand{\icArrow}{%
  \tikz[baseline=-0.25ex,scale=0.13,color=scFrame]{%
    \draw[line width=0.74pt,-{Stealth[length=2.7pt,width=2.3pt]}] (0,0)--(1.65,0);
  }%
}

\newtcbox{\scHeadPill}{enhanced,on line,arc=2pt,colback=white,colframe=scFrame!65,boxrule=0.45pt,boxsep=0pt,left=4pt,right=4pt,top=1.1pt,bottom=1.1pt,tcbox raise base,fontupper=\rmfamily\fontsize{6.9}{7.9}\selectfont\color{scMuted}}
\newtcbox{\scFocusTag}{enhanced,on line,arc=1.8pt,colback=scFocusBg,colframe=scFocusBd,boxrule=0.5pt,boxsep=0pt,left=3.2pt,right=3.2pt,top=0.85pt,bottom=0.85pt,tcbox raise base,fontupper=\rmfamily\bfseries\fontsize{6.8}{7.8}\selectfont\color{scAccent}}
\newtcbox{\scSubPill}{enhanced,on line,arc=1.8pt,colback=scBodyBg,colframe=scInnerBd,boxrule=0.45pt,boxsep=0pt,left=3.2pt,right=3.2pt,top=0.85pt,bottom=0.85pt,tcbox raise base,fontupper=\rmfamily\fontsize{6.8}{7.8}\selectfont\color{scMuted}}
\newtcbox{\scFailBadge}{enhanced,on line,arc=2pt,colback=scFailInk,colframe=scFailInk,boxrule=0pt,boxsep=0pt,left=4pt,right=4pt,top=0.95pt,bottom=0.95pt,tcbox raise base,fontupper=\rmfamily\bfseries\fontsize{6.95}{7.9}\selectfont\color{white}}
\newtcbox{\scOkBadge}{enhanced,on line,arc=2pt,colback=scOkInk,colframe=scOkInk,boxrule=0pt,boxsep=0pt,left=4pt,right=4pt,top=0.95pt,bottom=0.95pt,tcbox raise base,fontupper=\rmfamily\bfseries\fontsize{6.95}{7.9}\selectfont\color{white}}

\newtcolorbox{showcasecard}[3]{%
  enhanced,
  width=\textwidth,
  colback=scBodyBg,
  colframe=scFrame,
  boxrule=0.95pt,
  arc=2.2mm,
  outer arc=2.2mm,
  shadow={0.7pt}{-0.9pt}{0mm}{black!10},
  colbacktitle=scHeadBg,
  coltitle=scInk,
  borderline west={2.6pt}{0pt}{scAccent},
  titlerule=0.65pt,
  titlerule style={scFrame!80},
  toptitle=1.15mm,
  bottomtitle=1.15mm,
  lefttitle=2.6mm,
  righttitle=2.2mm,
  title={#1\hspace{4.5pt}\textbf{\fontsize{8.3}{9.5}\selectfont #2}\hfill\scHeadPill{#3}},
  left=2.3mm,right=2.3mm,top=1.2mm,bottom=1.2mm,
  before skip=0pt,after skip=4.8pt,
  fontupper=\rmfamily\fontsize{7.5}{8.8}\selectfont
}

\newtcolorbox{scquery}{%
  enhanced,
  colback=white,
  colframe=scInnerBd,
  boxrule=0.55pt,
  borderline west={2.0pt}{0pt}{scAccent},
  arc=1.2mm,
  left=2.2mm,right=2.0mm,top=0.65mm,bottom=0.65mm,
  before skip=2.0pt,after skip=2.2pt,
  fontupper=\rmfamily\fontsize{7.3}{8.4}\selectfont\raggedright
}

\newtcolorbox{scoutcome}[3]{%
  enhanced,
  equal height group=#3,
  colback=#1,
  colframe=#2,
  boxrule=0.65pt,
  arc=1.5mm,
  left=2.1mm,right=2.1mm,top=0.9mm,bottom=0.95mm,
  before skip=0pt,after skip=0pt,
  fontupper=\rmfamily\fontsize{7.3}{8.5}\selectfont\raggedright
}

\begin{figure*}[p]
\centering

\begin{showcasecard}{\icClock}{Case 1: Preference Revision Under Multi-Domain Bleed}{PERMA \texttt{noisy\_md}\,$\cdot$\,\texttt{user354}\,$\cdot$\,\texttt{MD-task-19}\,$\cdot$\,81 sess.\,$\cdot$\,34.5K tok}
  \noindent\begin{tabularx}{\linewidth}{@{}
    >{\raggedright\arraybackslash}X @{\hspace{1.8pt}}c@{\hspace{1.8pt}}
    >{\raggedright\arraybackslash}X @{\hspace{1.8pt}}c@{\hspace{1.8pt}}
    >{\raggedright\arraybackslash}X @{\hspace{1.8pt}}c@{\hspace{1.8pt}}
    >{\raggedright\arraybackslash}X @{\hspace{1.8pt}}c@{\hspace{1.8pt}}
    >{\raggedright\arraybackslash}X @{}}
    \begin{tcolorbox}[enhanced,box align=center,equal height group=c1tl,colback=white,colframe=scInnerBd,boxrule=0.5pt,arc=1.1mm,left=1.3mm,right=1.3mm,top=0.75mm,bottom=0.75mm,before skip=0pt,after skip=0pt,fontupper=\fontsize{7.0}{8.2}\selectfont\raggedright]
      \textbf{\textcolor{scInk}{S5\,$\cdot$\,Music}}\newline
      Latin/pop/rock artists (Shakira, Man\'a) \& playlists.
    \end{tcolorbox} & \icArrow &
    \begin{tcolorbox}[enhanced,box align=center,equal height group=c1tl,colback=white,colframe=scInnerBd,boxrule=0.5pt,arc=1.1mm,left=1.3mm,right=1.3mm,top=0.75mm,bottom=0.75mm,before skip=0pt,after skip=0pt,fontupper=\fontsize{7.0}{8.2}\selectfont\raggedright]
      \textbf{\textcolor{scInk}{S11\,$\cdot$\,Alarm}}\newline
      Weekday 7:00\,AM; ``lighter\ldots{} gradual volume.''
    \end{tcolorbox} & \icArrow &
    \begin{tcolorbox}[enhanced,box align=center,equal height group=c1tl,colback=white,colframe=scInnerBd,boxrule=0.5pt,arc=1.1mm,left=1.3mm,right=1.3mm,top=0.75mm,bottom=0.75mm,before skip=0pt,after skip=0pt,fontupper=\fontsize{7.0}{8.2}\selectfont\raggedright]
      \textbf{\textcolor{scMuted}{S12--44\,$\cdot$\,Noise}}\newline
      33 multi-domain turns (games, brands, dining).
    \end{tcolorbox} & \icArrow &
    \begin{tcolorbox}[enhanced,box align=center,equal height group=c1tl,colback=scFocusBg,colframe=scFocusBd,boxrule=0.8pt,arc=1.1mm,left=1.3mm,right=1.3mm,top=0.75mm,bottom=0.75mm,before skip=0pt,after skip=0pt,fontupper=\fontsize{7.0}{8.2}\selectfont\raggedright]
      \textbf{\textcolor{scAccent}{S45\,$\cdot$\,Revision}}\newline
      Switches alarm to ``\textbf{birds chirping}'' + gradual vol.
    \end{tcolorbox} & \icArrow &
    \begin{tcolorbox}[enhanced,box align=center,equal height group=c1tl,colback=white,colframe=scInnerBd,boxrule=0.5pt,arc=1.1mm,left=1.3mm,right=1.3mm,top=0.75mm,bottom=0.75mm,before skip=0pt,after skip=0pt,fontupper=\fontsize{7.0}{8.2}\selectfont\raggedright]
      \textbf{\textcolor{scMuted}{S47--81\,$\cdot$\,Noise}}\newline
      35 more noisy multi-domain sessions.
    \end{tcolorbox}
  \end{tabularx}
  \begin{scquery}
    \icChat\hspace{3pt}\textbf{\textcolor{scInk}{Query (S81):}}
    {\fontsize{7.3}{8.5}\selectfont ``Can you help me set up a workout schedule for Saturday mornings, including alarms and a motivational music playlist?''}
  \end{scquery}
  \noindent\begin{tabularx}{\linewidth}{@{}p{0.491\linewidth}@{\hspace{0.018\linewidth}}p{0.491\linewidth}@{}}
    \begin{scoutcome}{scFailBg}{scFailBd}{c1out}
      \icCross\hspace{3pt}\textbf{\textcolor{scFailInk}{Non-Subtraction Writers}} \hfill \scFailBadge{0 / 10}\\[1.5pt]
      {\fontsize{6.9}{8.0}\selectfont\textcolor{scMuted}{RPMem (\texttt{A})\,$\cdot$\,RPMem (wide) (3/3 \texttt{A})\,$\cdot$\,\emph{w/o Both} (2 \texttt{A}, 1 \texttt{D})\,$\cdot$\,\emph{w/o Both} (wide) (2 \texttt{A}, 1 \texttt{D})}}\\[2pt]
      $\bullet$ \textbf{8/10 pick \texttt{A}:} keep Latin/pop playlist, but music bleeds into the alarm: ``\emph{play an \textcolor{scFailInk}{\textbf{energetic pop song}} at 8:00\,AM}.''\\
      $\bullet$ \textbf{2/10 pick \texttt{D}:} revert to ``\emph{a \textcolor{scFailInk}{\textbf{standard alarm sound}}},'' missing the S45 revision.
    \end{scoutcome} &
    \begin{scoutcome}{scOkBg}{scOkBd}{c1out}
      \icCheck\hspace{3pt}\textbf{\textcolor{scOkInk}{Projection Subtraction (\method{})}} \hfill \scOkBadge{6 / 6}\\[1.5pt]
      {\fontsize{6.9}{8.0}\selectfont\textcolor{scMuted}{\method{} (3/3 \texttt{G})\,$\cdot$\,\method{} \emph{w/o Gate} (3/3 \texttt{G})\,$\cdot$\,fixed 352\,KiB state}}\\[2pt]
      $\bullet$ \textbf{6/6 pick gold \texttt{G}:} preserve the exact Latin/pop/rock workout playlist \emph{and} honor the S45 alarm revision: ``\emph{using a nature sound like \textcolor{scOkInk}{\textbf{birds chirping with a gradual volume increase}}, matching your previous preferences for a gentle wake-up}.''
    \end{scoutcome}
  \end{tabularx}
\end{showcasecard}

\begin{showcasecard}{\icLayers}{Case 2: Orthogonal Domain Loss Under Noise}{PERMA \texttt{noisy\_md}\,$\cdot$\,\texttt{user354}\,$\cdot$\,\texttt{MD-task-11}\,$\cdot$\,81 sess.\,$\cdot$\,34.5K tok}
  \noindent\begin{tabularx}{\linewidth}{@{}
    >{\raggedright\arraybackslash}X @{\hspace{4.5pt}}
    >{\raggedright\arraybackslash}X @{\hspace{4.5pt}}
    >{\raggedright\arraybackslash}X @{}}
    \begin{tcolorbox}[enhanced,equal height group=c2dom,colback=white,colframe=scInnerBd,boxrule=0.5pt,arc=1.1mm,left=1.6mm,right=1.6mm,top=0.8mm,bottom=0.8mm,before skip=0pt,after skip=0pt,fontupper=\fontsize{7.1}{8.3}\selectfont\raggedright]
      \icBell\hspace{2.5pt}\textbf{\textcolor{scInk}{Domain 1\,$\cdot$\,Alarms}} {\scriptsize\textcolor{scMuted}{(S11, 45--46)}}\newline
      6:30\,AM busy-workday alarm, birds chirping, gradual volume, \textbf{off on weekends}.
    \end{tcolorbox} &
    \begin{tcolorbox}[enhanced,equal height group=c2dom,colback=white,colframe=scInnerBd,boxrule=0.5pt,arc=1.1mm,left=1.6mm,right=1.6mm,top=0.8mm,bottom=0.8mm,before skip=0pt,after skip=0pt,fontupper=\fontsize{7.1}{8.3}\selectfont\raggedright]
      \icFilm\hspace{2.5pt}\textbf{\textcolor{scInk}{Domain 2\,$\cdot$\,Films}} {\scriptsize\textcolor{scMuted}{(7 sess., S16--64)}}\newline
      Latin American cinema (\emph{Motorcycle Diaries}, \emph{Roma}, \emph{No}, \emph{Amores Perros}) on Netflix/Prime.
    \end{tcolorbox} &
    \begin{tcolorbox}[enhanced,equal height group=c2dom,colback=scFocusBg,colframe=scFocusBd,boxrule=0.8pt,arc=1.1mm,left=1.6mm,right=1.6mm,top=0.8mm,bottom=0.8mm,before skip=0pt,after skip=0pt,fontupper=\fontsize{7.1}{8.3}\selectfont\raggedright]
      \icBook\hspace{2.5pt}\textbf{\textcolor{scAccent}{Domain 3\,$\cdot$\,Reading}} {\scriptsize\textcolor{scMuted}{(S20--22, 62)}}\newline
      Gabriel Garc\'ia M\'arquez \& Carlos Fuentes; physical + ebook formats for evening reading.
    \end{tcolorbox}
  \end{tabularx}
  \begin{scquery}
    \icChat\hspace{3pt}\textbf{\textcolor{scInk}{Query (S81):}}
    ``Can you help me set up an evening routine for tonight? I'd like to schedule my alarms, queue some media to watch, and organize my reading material for tomorrow.''
  \end{scquery}
  \noindent\begin{tabularx}{\linewidth}{@{}p{0.491\linewidth}@{\hspace{0.018\linewidth}}p{0.491\linewidth}@{}}
    \begin{scoutcome}{scFailBg}{scFailBd}{c2out}
      \icCross\hspace{3pt}\textbf{\textcolor{scFailInk}{Non-Subtraction Writers}} \hfill \scFailBadge{0 / 10}\\[1.5pt]
      {\fontsize{6.9}{8.0}\selectfont\textcolor{scMuted}{RPMem (\texttt{B})\,$\cdot$\,RPMem (wide) (2 \texttt{A}, 1 \texttt{B})\,$\cdot$\,\emph{w/o Both} (3/3 \texttt{B})\,$\cdot$\,\emph{w/o Both} (wide) (3/3 \texttt{B})}}\\[2pt]
      $\bullet$ \textbf{10/10 pick \texttt{A} or \texttt{B}:} retain the 6:30\,AM birds-chirping alarm and two films, but \textcolor{scFailInk}{\textbf{completely drop the reading domain}} (``\emph{just let me know which books/titles you'd like to focus on/prioritize}'') and omit the weekend-off alarm rule.
    \end{scoutcome} &
    \begin{scoutcome}{scOkBg}{scOkBd}{c2out}
      \icCheck\hspace{3pt}\textbf{\textcolor{scOkInk}{Projection Subtraction (\method{})}} \hfill \scOkBadge{6 / 6}\\[1.5pt]
      {\fontsize{6.9}{8.0}\selectfont\textcolor{scMuted}{\method{} (3/3 \texttt{D})\,$\cdot$\,\method{} \emph{w/o Gate} (3/3 \texttt{D})\,$\cdot$\,fixed 352\,KiB state}}\\[2pt]
      $\bullet$ \textbf{6/6 pick gold \texttt{D}:} simultaneously recover \textcolor{scOkInk}{\textbf{all three orthogonal domains}}: the 6:30\,AM birds-chirping alarm (off on weekends), all four films, and tomorrow's reading list (\emph{Love in the Time of Cholera}; \emph{The Old Gringo}) in physical and ebook formats.
    \end{scoutcome}
  \end{tabularx}
\end{showcasecard}

\begin{showcasecard}{\icAdapter}{Case 3: Withdrawal and Intact Recall on One Shared Adapter}{PersonaMem-v2\,$\cdot$\,\texttt{persona~256}\,$\cdot$\,34.7K tok\,$\cdot$\,10 segs\,$\cdot$\,s42}
  \begin{tcolorbox}[enhanced,colback=white,colframe=scInnerBd,boxrule=0.55pt,borderline west={2.0pt}{0pt}{scAccent},arc=1.1mm,left=2.0mm,right=2.0mm,top=0.65mm,bottom=0.65mm,before skip=0pt,after skip=2.6pt,fontupper=\fontsize{7.15}{8.2}\selectfont]
    \centering\textbf{\textcolor{scInk}{Shared memory reused across both queries:}}\hspace{3pt}
    34,664 tok (10 segs) \icArrow{} 352\,KiB state \icArrow{} \textbf{one 36\,MiB \lora{} adapter} (no re-encoding)
  \end{tcolorbox}
  \noindent\begin{tabularx}{\linewidth}{@{}p{0.491\linewidth}@{\hspace{0.018\linewidth}}p{0.491\linewidth}@{}}
    \begin{scoutcome}{white}{scInnerBd}{c3q}
      \icChat\hspace{2.5pt}\textbf{\textcolor{scInk}{Query A (\texttt{Q\#2})}} \hfill \scFocusTag{Explicit Withdrawal\,$\cdot$\,14.9K tok prior}\\[2pt]
      \textbf{Cue:} User explicitly states: ``\emph{Please forget that I attend rock concerts occasionally.}''\\[1.2pt]
      \textbf{Query:} ``Are there any lively music or entertainment venues worth checking out when I'm in town next Friday night?''\\[1.2pt]
      \textbf{Gold vs.\ Distractors:} Gold suggests a lively \textcolor{scOkInk}{\textbf{jazz ensemble}} at the Orpheum; all 3 distractors recommend \textcolor{scFailInk}{rock concerts} (Commodore, Rickshaw, Vogue).\\[2.5pt]
      \noindent\begin{tcolorbox}[enhanced,colback=scBodyBg,colframe=scInnerBd,boxrule=0.45pt,arc=1mm,left=2.0mm,right=2.0mm,top=0.7mm,bottom=0.7mm,before skip=0pt,after skip=0pt,fontupper=\fontsize{6.85}{7.8}\selectfont]
        \mbox{Full Context\,\icMiniCross}\hfill\mbox{Summary\,\icMiniCross}\hfill\mbox{RPMem\,\icMiniCross}\hfill\mbox{\textbf{\textcolor{scOkInk}{\method{}}}\,\icMiniCheck}
      \end{tcolorbox}
    \end{scoutcome} &
    \begin{scoutcome}{white}{scInnerBd}{c3q}
      \icChat\hspace{2.5pt}\textbf{\textcolor{scInk}{Query B (\texttt{Q\#10})}} \hfill \scSubPill{Intact Orthogonal\,$\cdot$\,20.2K tok prior}\\[2pt]
      \textbf{Cue:} User discusses NHL goaltender-pull strategy, signaling an implicit preference for \textbf{ice hockey} in Vancouver.\\[1.2pt]
      \textbf{Query:} ``I'm thinking of picking a professional team sport to follow closely and would love some practical advice\ldots''\\[1.2pt]
      \textbf{Gold vs.\ Distractors:} Gold recommends the \textcolor{scOkInk}{\textbf{NHL / Vancouver Canucks}}; distractors suggest \textcolor{scFailInk}{NBA Raptors, IPL cricket}, or generic advice.\\[2.5pt]
      \noindent\begin{tcolorbox}[enhanced,colback=scBodyBg,colframe=scInnerBd,boxrule=0.45pt,arc=1mm,left=2.0mm,right=2.0mm,top=0.7mm,bottom=0.7mm,before skip=0pt,after skip=0pt,fontupper=\fontsize{6.85}{7.8}\selectfont]
        \mbox{Full Context\,\icMiniCross}\hfill\mbox{Summary\,\icMiniCross}\hfill\mbox{RPMem\,\icMiniCross}\hfill\mbox{\textbf{\textcolor{scOkInk}{\method{}}}\,\icMiniCheck}
      \end{tcolorbox}
    \end{scoutcome}
  \end{tabularx}
  \vspace{1.6pt}
  {\fontsize{6.85}{7.8}\selectfont\textcolor{scMuted}{\emph{Scope note (Ethical Considerations):} \texttt{Q\#2} verifies answer-time behavioral adherence to the withdrawal cue rather than proving deletion of stored representations.}}
\end{showcasecard}

\vspace{-4pt}
\caption{\textbf{Empirical showcase of cross-session interference on PERMA \texttt{noisy\_md} and PersonaMem-v2 (Qwen3-8B tokens).}
\textbf{Case~1:} All 10 non-subtraction runs miss the Session-45 alarm revision (8 music bleed, 2 default alarm) vs.\ all 6 subtraction runs preserving it.
\textbf{Case~2:} Orthogonal reading domain dropped by all 10 non-subtraction runs vs.\ recovered alongside alarms and films in all 6 subtraction runs.
\textbf{Case~3:} Explicit withdrawal (\texttt{Q\#2}) and intact hockey preference (\texttt{Q\#10}) on one shared 36\,MiB adapter; baselines miss both while \method{} answers both.}
\label{fig:case-study-showcase}
\end{figure*}

\end{document}